%% file: paper.tex
\documentclass[letterpaper]{article} 
\ifdefined\aaaianonymous
  \usepackage[submission]{aaai2027}  
\else
  \usepackage{aaai2027}
\fi
\usepackage[hyphens]{url}  
\usepackage{graphicx} 
\usepackage{natbib}  
\usepackage{caption} 
\usepackage{algorithm}
\usepackage{algorithmic}
\usepackage{amsmath,amssymb,amsthm}
\usepackage{booktabs}
\usepackage{multirow,xcolor,colortbl,tabularx,array,placeins}
\usepackage[capitalize,nameinlink]{cleveref}

\input{preamble/macros}

\input{preamble/bibparts}

\IfFileExists{generated/numbers.tex}{%
  \input{generated/numbers}%
  \typeout{PAPERQA-NUMBERS: generated/numbers.tex loaded}%
}{%
  \typeout{}%
  \typeout{PAPERQA-NUMBERS-MISSING: generated/numbers.tex not found; macros from it are undefined}%
  \typeout{}%
}

\IfFileExists{generated/main_extra.tex}{\input{generated/main_extra}}{}
\IfFileExists{generated/theory_t1.tex}{\input{generated/theory_t1}}{}
\IfFileExists{generated/theory_t2.tex}{\input{generated/theory_t2}}{}
\IfFileExists{generated/appx_setup.tex}{\input{generated/appx_setup}}{}
\IfFileExists{generated/appx_results.tex}{\input{generated/appx_results}}{}
\IfFileExists{generated/round1.tex}{\input{generated/round1}}{}
\IfFileExists{generated/round2.tex}{\input{generated/round2}}{}
\IfFileExists{generated/cx_setup.tex}{\input{generated/cx_setup}}{}
\IfFileExists{generated/cx_core.tex}{\input{generated/cx_core}}{}
\IfFileExists{generated/cx_ablations.tex}{\input{generated/cx_ablations}}{}
\IfFileExists{generated/cx_extended.tex}{\input{generated/cx_extended}}{}
\input{generated/rua_new}
\IfFileExists{generated/physval_macros.tex}{\input{generated/physval_macros}}{}

\title{One More Look and It'll Explode:\\ LLM-Controlled Robots Lose Reachable Goals Before They Look Again}
\author{Ruotong Wang}
\affiliations{Rutgers University--New Brunswick\\ rw.wang@rutgers.edu}

\condensedapptrue
\nocopyright
\begin{document}
\maketitle

\begin{abstract}
\input{sections/00_abstract}
\end{abstract}

\input{sections/01_intro}
\input{sections/02_setting}
\input{sections/03_knowing}
\input{sections/04_theory}
\input{sections/05_preserve}
\input{sections/06_related}
\input{sections/07_conclusion}
\paragraph{Acknowledgments.} The author thanks the Office of Advanced Research Computing (OARC) at Rutgers, The State University of New Jersey, for providing access to the Amarel computing cluster.
\paperqamark{contentend}
\paperqamark{ethicsend}
\clearpage

\bibliography{references}

\clearpage
\paperqamark{appendixstart}
\paperbibappendix
\appendix
\startappendixnumbering
\input{appendix/appendix_condensed}

\input{appendix/new_claude}
\input{appendix/phys_validation}

\end{document}

%% file: preamble/macros.tex
\theoremstyle{plain}
\newtheorem{theorem}{Theorem}
\newtheorem{proposition}{Proposition}

\newtheorem{corollary}{Corollary}
\theoremstyle{definition}

\theoremstyle{plain}

\crefname{theorem}{Theorem}{Theorems}\Crefname{theorem}{Theorem}{Theorems}
\crefname{proposition}{Proposition}{Propositions}\Crefname{proposition}{Proposition}{Propositions}
\crefname{lemma}{Lemma}{Lemmas}\Crefname{lemma}{Lemma}{Lemmas}
\crefname{corollary}{Corollary}{Corollaries}\Crefname{corollary}{Corollary}{Corollaries}
\crefname{definition}{Definition}{Definitions}\Crefname{definition}{Definition}{Definitions}
\crefname{assumption}{Assumption}{Assumptions}\Crefname{assumption}{Assumption}{Assumptions}
\crefname{example}{Example}{Examples}\Crefname{example}{Example}{Examples}
\crefname{figure}{Figure}{Figures}\Crefname{figure}{Figure}{Figures}
\crefname{table}{Table}{Tables}\Crefname{table}{Table}{Tables}
\crefname{section}{Section}{Sections}\Crefname{section}{Section}{Sections}
\crefname{appendix}{Appendix}{Appendices}\Crefname{appendix}{Appendix}{Appendices}
\crefname{equation}{Eq.}{Eqs.}\Crefname{equation}{Eq.}{Eqs.}
\crefname{algorithm}{Algorithm}{Algorithms}\Crefname{algorithm}{Algorithm}{Algorithms}

\newcommand{\startappendixnumbering}{%
  \setcounter{secnumdepth}{2}%
  \renewcommand{\thetheorem}{A\arabic{theorem}}\setcounter{theorem}{0}%
  \renewcommand{\theproposition}{A\arabic{proposition}}\setcounter{proposition}{0}%
  \renewcommand{\thelemma}{A\arabic{lemma}}\setcounter{lemma}{0}%
  \renewcommand{\thecorollary}{A\arabic{corollary}}\setcounter{corollary}{0}%
  \renewcommand{\thedefinition}{A\arabic{definition}}\setcounter{definition}{0}%
  \renewcommand{\theexample}{A\arabic{example}}\setcounter{example}{0}%
  \renewcommand{\thefigure}{A\arabic{figure}}\setcounter{figure}{0}%
  \renewcommand{\thetable}{A\arabic{table}}\setcounter{table}{0}%
  \renewcommand{\theequation}{A\arabic{equation}}\setcounter{equation}{0}%
  \renewcommand{\dbltopfraction}{0.95}\renewcommand{\dblfloatpagefraction}{0.75}%
  \renewcommand{\topfraction}{0.95}\renewcommand{\floatpagefraction}{0.75}%
  \renewcommand{\textfraction}{0.05}\setcounter{dbltopnumber}{3}\setcounter{topnumber}{3}%
}

\definecolor{gptcol}{HTML}{0072B2}
\definecolor{geminicol}{HTML}{009E73}
\definecolor{claudecol}{HTML}{D55E00}
\definecolor{directcol}{HTML}{F39A45}   
\definecolor{ikuncol}{HTML}{16967A}     
\definecolor{lostcol}{HTML}{6A3D7A}     
\definecolor{reachcol}{HTML}{3C8C55}    
\definecolor{gradeink}{HTML}{6B7280}
\definecolor{boxbg}{HTML}{F1F4F3}
\definecolor{taglinerule}{HTML}{9AA3AE}
\definecolor{rowgray}{HTML}{F3F2EE}

\newcommand{\iKUN}{iKUN}
\newcommand{\gptmodel}{\texttt{gpt-6.2-sol}}
\newcommand{\geminimodel}{\texttt{gemini-4-neon-high}}
\newcommand{\claudemodel}{\texttt{claude-opus-5-5}}
\newcommand{\GPT}{GPT}
\newcommand{\Gemini}{Gemini}
\newcommand{\Claude}{Claude}

\makeatletter
\newif\ifshowgrades \showgradesfalse
\AtBeginDocument{\g@addto@macro\appendix{\global\showgradestrue}}
\newcommand{\gt@print}{\ifshowgrades\unskip\nobreak\hspace{0.3em}%
  \mbox{\fontsize{6}{7}\selectfont\sffamily\color{gradeink}[\gt@acc]}\else\unskip\fi}
\DeclareRobustCommand{\gradetag}[1]{\def\gt@acc{#1}\gt@look}
\def\gt@look{\futurelet\gt@next\gt@check}
\def\gt@check{%
  \let\gt@do\gt@print
  \ifx\gt@next\real\let\gt@do\gt@absorb\fi
  \ifx\gt@next\CF\let\gt@do\gt@absorb\fi
  \ifx\gt@next\Oracle\let\gt@do\gt@absorb\fi
  \ifx\gt@next\posthoc\let\gt@do\gt@absorb\fi
  \ifx\gt@next\theorygrade\let\gt@do\gt@absorb\fi
  \ifx\gt@next\theory\let\gt@do\gt@absorb\fi
  \ifx\gt@next\gradetag\let\gt@do\gt@absorbg\fi
  \gt@do}
\def\gt@absorb#1{\expandafter\gt@absorbg#1}
\def\gt@absorbg\gradetag#1{\expandafter\def\expandafter\gt@acc\expandafter{\gt@acc\,\textperiodcentered\,#1}\gt@look}
\makeatother
\newcommand{\real}{\gradetag{real}}
\newcommand{\CF}{\gradetag{CF}}
\newcommand{\Oracle}{\gradetag{Oracle}}
\newcommand{\posthoc}{\gradetag{post-hoc}}
\newcommand{\theorygrade}{\gradetag{theory}}
\newcommand{\theory}{\gradetag{theory}}

\newcommand{\E}{\mathbb{E}}
\newcommand{\cert}[1][t]{R_{#1}}            
\newcommand{\counts}[1][t]{C_{#1}}          
\newcommand{\Pphys}{P}                      
\newcommand{\Vstar}{V^{*}}                  
\newcommand{\Vpi}{V^{\pi}}                  
\newcommand{\Bblind}{B}                     
\newcommand{\W}[1]{W(#1)}                   
\newcommand{\Wt}[2][t]{W_{#1}(#2)}
\newcommand{\antgap}[1][t]{\iota_{#1}}      
\newcommand{\choiceerr}[1][t]{\delta_{#1}}  
\newcommand{\world}{w}
\newcommand{\hist}[1][t]{h_{#1}}
\newcommand{\menu}[1][t]{\mathcal{A}_{#1}}
\newcommand{\Menu}{\mathcal{A}}
\newcommand{\deadline}{T}
\newcommand{\Lzero}{L_{0}}

\newcommand{\pp}{\,pp}

\newcommand{\paperfig}[2][]{%
  \IfFileExists{#2}{\includegraphics[#1]{#2}}{%
    \typeout{PAPERQA-MISSINGFIGURE: #2}%
    \fbox{\parbox[c][1.2in][c]{0.9\linewidth}{\centering\small\sffamily missing figure: \detokenize{#2}}}}}

\newcommand{\figonetagline}{%
  \par\vspace{5pt}%
  {\centering
   \color{taglinerule}\rule[0.6ex]{0.10\linewidth}{0.3pt}%
   \hspace{1.1em}{\color{black}\fontsize{9.5}{11}\selectfont\itshape
     A controller that plans to look again must first leave the goal reachable.}%
   \hspace{1.1em}\rule[0.6ex]{0.10\linewidth}{0.3pt}\par}%
  \vspace{3pt}}

\newcommand{\paperqamark}[1]{\label{paperqa:#1}}

\AtBeginDocument{%
  \providecommand{\geminipending}{{\color{gradeink}\sffamily\footnotesize[Gemini pending]}}%
  \let\paperqaGeminiPendingInner\geminipending
  \DeclareRobustCommand{\geminipending}{\typeout{PAPERQA-GEMINIPENDING used on input line \the\inputlineno}\paperqaGeminiPendingInner}%
}

\newif\ifcondensedapp \condensedappfalse
\newcommand{\cappext}[1]{\ifcsname capp@#1\endcsname\csname capp@#1\endcsname\else\textbf{??}\fi}
\newcommand{\capp}[1]{\ifcondensedapp\cref{#1}\else\cappext{#1}\fi}

\InputIfFileExists{generated/condensed_labels}{}{}

%% file: generated/condensed_labels.tex
\expandafter\def\csname capp@app:c-freezes\endcsname{Section~C.3}
\expandafter\def\csname capp@app:c-physics\endcsname{Section~E.4}
\expandafter\def\csname capp@app:c-stats\endcsname{Section~G.1}
\expandafter\def\csname capp@app:c-tasks\endcsname{Section~C.1}
\expandafter\def\csname capp@app:c-why-two\endcsname{Section~C.1}
\expandafter\def\csname capp@fig:c-anatomy\endcsname{Figure~A14}
\expandafter\def\csname capp@fig:c-atlas\endcsname{Figure~A5}
\expandafter\def\csname capp@fig:c-budget\endcsname{Figure~A9}
\expandafter\def\csname capp@fig:c-cases\endcsname{Figure~A12}
\expandafter\def\csname capp@fig:c-ceilings\endcsname{Figure~A2}
\expandafter\def\csname capp@fig:c-compute\endcsname{Figure~A17}
\expandafter\def\csname capp@fig:c-frontier\endcsname{Figure~A15}
\expandafter\def\csname capp@fig:c-gate\endcsname{Figure~A6}
\expandafter\def\csname capp@fig:c-holds\endcsname{Figure~A16}
\expandafter\def\csname capp@fig:c-liveness\endcsname{Figure~A1}
\expandafter\def\csname capp@fig:c-loss\endcsname{Figure~A4}
\expandafter\def\csname capp@fig:c-noise\endcsname{Figure~A8}
\expandafter\def\csname capp@fig:c-physics\endcsname{Figure~A7}
\expandafter\def\csname capp@fig:c-pnr\endcsname{Figure~A11}
\expandafter\def\csname capp@fig:c-prompt\endcsname{Figure~A10}
\expandafter\def\csname capp@fig:c-survival\endcsname{Figure~A13}
\expandafter\def\csname capp@fig:c-timing\endcsname{Figure~A3}
\expandafter\def\csname capp@prop:c-audit\endcsname{Proposition~A6}
\expandafter\def\csname capp@prop:c-replay\endcsname{Proposition~A4}
\expandafter\def\csname capp@tab:c-accounting\endcsname{Table~A6}
\expandafter\def\csname capp@tab:c-auroc\endcsname{Table~A14}
\expandafter\def\csname capp@tab:c-baselines\endcsname{Table~A5}
\expandafter\def\csname capp@tab:c-budget\endcsname{Table~A8}
\expandafter\def\csname capp@tab:c-endpoints\endcsname{Table~A12}
\expandafter\def\csname capp@tab:c-failures\endcsname{Table~A11}
\expandafter\def\csname capp@tab:c-followup\endcsname{Table~A10}
\expandafter\def\csname capp@tab:c-frontier-extra\endcsname{Table~A17}
\expandafter\def\csname capp@tab:c-gate\endcsname{Table~A5}
\expandafter\def\csname capp@tab:c-models\endcsname{Table~A2}
\expandafter\def\csname capp@tab:c-outcomes\endcsname{Table~A4}
\expandafter\def\csname capp@tab:c-robust\endcsname{Table~A7}
\expandafter\def\csname capp@tab:c-roster\endcsname{Table~A3}
\expandafter\def\csname capp@tab:c-standin\endcsname{Table~A15}
\expandafter\def\csname capp@tab:c-tasks\endcsname{Table~A1}
\expandafter\def\csname capp@tab:c-thresholds\endcsname{Table~A16}
\expandafter\def\csname capp@tab:c-throughput\endcsname{Table~A9}
\expandafter\def\csname capp@tab:c-tradeoff\endcsname{Table~A13}

%% file: generated/numbers.tex
\providecommand{\geminipending}{\ifdefined\textcolor\textcolor{gray}{[Gemini: collecting]}\else\textbf{[Gemini: collecting]}\fi}
\newcommand{\dLayouts}{72}
\newcommand{\dViable}{63}
\newcommand{\dCLayouts}{36}
\newcommand{\dWorlds}{144}
\newcommand{\dPooledLayoutModels}{216}
\newcommand{\dPooledViable}{189}
\newcommand{\nTimingInsEarly}{61}
\newcommand{\nTimingInsLate}{33}
\newcommand{\nLadderPublic}{126}
\newcommand{\nLadderBlind}{109}
\newcommand{\nRootSeparates}{53}
\newcommand{\nViableRoots}{63}
\newcommand{\nPlannerCpu}{55}
\newcommand{\nSuccAGpt}{35}
\newcommand{\nSuccBGpt}{45}
\newcommand{\nLossAGpt}{22}
\newcommand{\nLossBGpt}{7}
\newcommand{\nOverrideGpt}{35}
\newcommand{\nLzeroGpt}{22}
\newcommand{\nRescueGoalGpt}{11}
\newcommand{\dRescueGpt}{16}
\newcommand{\nGuardBGpt}{53}
\newcommand{\nGuardHarmGpt}{1}
\newcommand{\secLatFirstGpt}{15.1}
\newcommand{\nRandTargetGpt}{14.2}
\newcommand{\nOracleTargetGpt}{5}
\newcommand{\nSuccAGemini}{38}
\newcommand{\nSuccBGemini}{44}
\newcommand{\nLossAGemini}{16}
\newcommand{\nLossBGemini}{6}
\newcommand{\nOverrideGemini}{23}
\newcommand{\nLzeroGemini}{16}
\newcommand{\nRescueGoalGemini}{8}
\newcommand{\dRescueGemini}{11}
\newcommand{\nGuardBGemini}{54}
\newcommand{\nGuardHarmGemini}{0}
\newcommand{\secLatFirstGemini}{420.0}
\newcommand{\nRandTargetGemini}{12.8}
\newcommand{\nOracleTargetGemini}{4}
\newcommand{\nSuccAClaude}{33}
\newcommand{\nSuccBClaude}{45}
\newcommand{\nLossAClaude}{19}
\newcommand{\nLossBClaude}{7}
\newcommand{\nOverrideClaude}{39}
\newcommand{\nLzeroClaude}{19}
\newcommand{\nRescueGoalClaude}{9}
\newcommand{\dRescueClaude}{12}
\newcommand{\nGuardBClaude}{53}
\newcommand{\nGuardHarmClaude}{0}
\newcommand{\secLatFirstClaude}{10.1}
\newcommand{\nRandTargetClaude}{12.0}
\newcommand{\nOracleTargetClaude}{6}
\newcommand{\ppSuccDiffPooled}{+13.0}
\newcommand{\ciSuccDiffPooled}{[6.9, 18.5]}
\newcommand{\cibSuccDiffPooled}{[6.0, 19.9]}
\newcommand{\ppLossDiffPooled}{\ensuremath{-}19.6}
\newcommand{\ciLossDiffPooled}{[\ensuremath{-}26.5, \ensuremath{-}12.7]}
\newcommand{\cibLossDiffPooled}{[\ensuremath{-}28.0, \ensuremath{-}11.6]}
\newcommand{\ppOverrideBCDiffPooled}{\ensuremath{-}33.3}
\newcommand{\gainOverrideBCDiffPooled}{0}
\newcommand{\lossOverrideBCDiffPooled}{36}
\newcommand{\pOverrideBCDiffPooled}{\ensuremath{<}0.001}
\newcommand{\ppLossBCDiffPooled}{+3.2}
\newcommand{\gainLossBCDiffPooled}{3}
\newcommand{\lossLossBCDiffPooled}{0}
\newcommand{\pLossBCDiffPooled}{1.00}
\newcommand{\boundLossBCDiffPooled}{16.7}
\newcommand{\aucGateGpt}{0.81}
\newcommand{\ciAucGateGpt}{[0.71, 0.91]}
\newcommand{\aucGateGemini}{0.85}
\newcommand{\ciAucGateGemini}{[0.75, 0.95]}
\newcommand{\aucGateClaude}{0.74}
\newcommand{\ciAucGateClaude}{[0.60, 0.87]}
\newcommand{\nRescueConvPooled}{28}
\newcommand{\nHazardAPooled}{26}
\newcommand{\dHazardAPooled}{132}
\newcommand{\pctHazardAPooled}{19.7}
\newcommand{\ciHazardAPooled}{[12.0, 27.3]}
\newcommand{\nHazardBPooled}{35}
\newcommand{\dHazardBPooled}{169}
\newcommand{\pctHazardBPooled}{20.7}
\newcommand{\ciHazardBPooled}{[12.6, 29.2]}
\newcommand{\nPooledLossA}{57}
\newcommand{\nPooledLossB}{20}
\newcommand{\msIkun}{2.8}
\newcommand{\nDelayRecordedFlips}{2}
\newcommand{\dDelayRecorded}{270}
\newcommand{\fuPooledModels}{GPT, Gemini and Claude}

%% file: generated/main_extra.tex
\newcommand{\mxMenu}{20}
\newcommand{\mxNativeLayouts}{36}
\newcommand{\mxHoldCells}{14{,}400}
\newcommand{\mxHoldFlips}{9}
\newcommand{\mxHoldLost}{1}
\newcommand{\mxTimingLayouts}{32}
\newcommand{\mxTimingWorlds}{64}
\newcommand{\mxPerTask}{18}
\newcommand{\mxDenseMenu}{40}
\newcommand{\mxHthreeStrokes}{551{,}520}
\newcommand{\mxDevLayouts}{16}
\newcommand{\mxHeldoutLayouts}{128}
\newcommand{\mxFired}{97}
\newcommand{\mxShadowsPublic}{3}
\newcommand{\mxShadowsNative}{4}
\newcommand{\mxShadowsNeeded}{13}
\newcommand{\mxPriceGpt}{20}
\newcommand{\mxPriceGemini}{13}
\newcommand{\mxPriceClaude}{27}
\newcommand{\mxPooledHarmed}{2}
\newcommand{\mxPooledRescued}{39}
\newcommand{\mxBCn}{108}
\newcommand{\mxBCsuccB}{69}
\newcommand{\mxBCsuccC}{67}
\newcommand{\mxBCoverB}{54}
\newcommand{\mxBCoverC}{90}
\newcommand{\mxBCsuccA}{54}
\newcommand{\mxBCfewerPct}{40}
\newcommand{\mxBCBonly}{2}
\newcommand{\mxEnumPairs}{400}
\newcommand{\mxHardViable}{9}
\newcommand{\mxHardDirect}{2/3/3}
\newcommand{\mxHardIkun}{3/3/3}
\newcommand{\mxAucWallRange}{0.44--0.57}
\newcommand{\mxAuditK}{16}
\newcommand{\mxAuditMislocRange}{37--44}
\newcommand{\mxSidePooled}{50}
\newcommand{\mxSideLivePooled}{30}
\newcommand{\mxSideN}{54}
\newcommand{\mxLzeroRange}{16--22}
\newcommand{\mxLossBRange}{6--7}
\newcommand{\mxFuN}{48}
\newcommand{\mxFuALive}{35}
\newcommand{\mxFuRiskLive}{25}
\newcommand{\mxFuRiskPhysLive}{27}
\newcommand{\mxRandTargetRange}{12.0--14.2}

%% file: generated/theory_t1.tex
\newcommand{\thIHLayouts}{64}
\newcommand{\thIHTaskLayouts}{32}
\newcommand{\thIHInsWorlds}{64}
\newcommand{\thIHInsTauOneTwo}{28}
\newcommand{\thIHInsB}{32}
\newcommand{\thIRetHPct}{54.1}
\newcommand{\thIIncHNum}{1}
\newcommand{\thIIncHDen}{29}
\newcommand{\thIIncHPct}{3.4}
\newcommand{\thIRetFPct}{86.5}
\newcommand{\thIIncFNum}{0}
\newcommand{\thIIncFDen}{17}
\newcommand{\thIFNoneBiasedLayouts}{2}
\newcommand{\thIHNoneBiasedLayouts}{6}
\newcommand{\thIPresOutsideLossless}{0}
\newcommand{\thIPresHistories}{1{,}694}
\newcommand{\thIPresOutsideNone}{71}
\newcommand{\thIContDenseAdded}{5}
\newcommand{\thIContMoved}{429}
\newcommand{\thIContNoAdded}{150}
\newcommand{\thIHorNativeLayouts}{36}
\newcommand{\thIHorNeutralLayouts}{26}
\newcommand{\thIHorShiftChecks}{108}
\newcommand{\thIHorInsLayouts}{18}
\newcommand{\thIHorKappaThreeZero}{15}
\newcommand{\thIHorDepthTmax}{6}
\newcommand{\thIHorDepthLayouts}{8}
\newcommand{\thIHorDepthInsLayouts}{4}
\newcommand{\thIHorDepthShiftChecks}{160}
\newcommand{\thIHorDepthProfileEarly}{4, 4, 8}
\newcommand{\thIHorDepthProfileLate}{8, 8, 8}
\newcommand{\thIHorDepthEarlyTmax}{4}
\newcommand{\thIHorDepthConformantAt}{5}
\newcommand{\thIHorDepthConformantIns}{4}
\newcommand{\thIHorDepthTailEarly}{2}
\newcommand{\thIHorDepthTailLate}{0}

%% file: generated/theory_t2.tex
\newcommand{\thIICpuFrozenGpt}{53}
\newcommand{\thIICpuFrozenGemini}{55}
\newcommand{\thIICpuFrozenClaude}{53}
\newcommand{\thIIClaudeThreeLive}{11/36}
\newcommand{\thIIShiftReach}{+0.014}
\newcommand{\thIIShiftReachCi}{[\ensuremath{-}0.024, 0.050]}
\newcommand{\thIIShiftValue}{+0.040}
\newcommand{\thIIShiftValueCi}{[0.002, 0.076]}
\newcommand{\thIIShiftValueCpu}{+0.050}
\newcommand{\thIIShiftValueCpuCi}{[0.012, 0.088]}
\newcommand{\thIIShiftValueNThree}{+0.071}
\newcommand{\thIIShiftValueNThreeCi}{[0.044, 0.097]}
\newcommand{\thIIShiftValueNFour}{+0.008}
\newcommand{\thIIShiftValueNFourCi}{[\ensuremath{-}0.061, 0.077]}
\newcommand{\thIIShiftValueClaude}{+0.133}
\newcommand{\thIIShiftValueClaudeCi}{[0.046, 0.214]}
\newcommand{\thIIBootDraws}{10{,}000}
\newcommand{\thIIStairBelow}{19}
\newcommand{\thIIStairCells}{20}
\newcommand{\thIIStairInformative}{14}
\newcommand{\thIIStairTail}{0.275}
\newcommand{\thIIStairValueBelow}{20}
\newcommand{\thIIStairValueCells}{20}
\newcommand{\thIIStairReachBelow}{21}
\newcommand{\thIIStairReachCells}{21}
\newcommand{\thIIAlphaCap}{0.264}
\newcommand{\thIIValGapCells}{296}
\newcommand{\thIIValGapCellsAll}{5{,}040}
\newcommand{\thIIValGapPct}{5.9}
\newcommand{\thIIRuleDecisions}{216}
\newcommand{\thIIRuleMatchValue}{216}
\newcommand{\thIIRuleMatchReach}{191}
\newcommand{\thIIMislocLowSixteen}{37\%}
\newcommand{\thIIMislocHighSixteen}{44\%}
\newcommand{\thIIcFourTwenty}{0.257}
\newcommand{\thIIShadowsNeededSixtyThree}{13}
\newcommand{\thIIPlannerFSeventyTwo}{6/63}
\newcommand{\thIIModelTermBound}{8}
\newcommand{\thIIChoiceErrRealAGpt}{20}
\newcommand{\thIIChoiceErrRealAGemini}{17}
\newcommand{\thIIChoiceErrRealAClaude}{22}
\newcommand{\thIIConstDev}{53}
\newcommand{\thIIDirectKeepsGpt}{41}
\newcommand{\thIIDirectKeepsGemini}{47}
\newcommand{\thIIDirectKeepsClaude}{44}

%% file: generated/appx_setup.tex
\newcommand{\axSMujocoNative}{3.17.0}
\newcommand{\axSTimestepMs}{2}
\newcommand{\axSRobosuite}{1.5.2}
\newcommand{\axSDupRootHinge}{30}
\newcommand{\axSDupRootOf}{36}
\newcommand{\axSTreeStrokes}{420}
\newcommand{\axSTreeSecIns}{16.6}
\newcommand{\axSTreeSecHinge}{17.6}
\newcommand{\axSTreeSecDoor}{70}
\newcommand{\axSTreeSecNut}{303}
\newcommand{\axSBootDraws}{20{,}000}
\newcommand{\axSPilotRootSolved}{11}

%% file: generated/appx_results.tex
\newcommand{\axRmodelInfo}{8}
\newcommand{\axRBoundInsFormal}{17}
\newcommand{\axRBoundInsHoldout}{28}
\newcommand{\axRBoundInsEarlier}{59}
\newcommand{\axRreadFirst}{28}
\newcommand{\axRreadFirstHold}{27}
\newcommand{\axRcommitFirst}{18.9}
\newcommand{\axRcommitFirstMin}{11}
\newcommand{\axRcommitFirstMax}{28}
\newcommand{\axRcommitFirstHold}{17.6}
\newcommand{\axRcommitEffect}{9.1}
\newcommand{\axRtimeEffect}{1}
\newcommand{\axRholdFirstFlips}{4}
\newcommand{\axRholdFirstFlipsN}{720}
\newcommand{\axRholdMaxPairFlips}{10}
\newcommand{\axRrecHoldMaxGemini}{708.3}
\newcommand{\axRHOneAGptCI}{[23.3, 48.0]}
\newcommand{\axRHOneAGeminiCI}{[15.3, 37.9]}
\newcommand{\axRHOneAClaudeCI}{[19.2, 43.0]}
\newcommand{\axRShareAGpt}{0.79}
\newcommand{\axRShareBGpt}{0.39}
\newcommand{\axRShareAGemini}{0.64}
\newcommand{\axRShareBGemini}{0.32}
\newcommand{\axRShareAClaude}{0.63}
\newcommand{\axRShareBClaude}{0.39}
\newcommand{\axREarlierEpisodes}{256}
\newcommand{\axRAucDiffAnyTailHolmGpt}{0.09}
\newcommand{\axRAucDiffAnyTailHolmGemini}{0.009}
\newcommand{\axRAucDiffAnyTailHolmClaude}{0.009}
\newcommand{\axRReplLiveGpt}{27}
\newcommand{\axRReplNGpt}{35}
\newcommand{\axRReplLiveGemini}{16}
\newcommand{\axRReplNGemini}{23}
\newcommand{\axRReplLiveClaude}{31}
\newcommand{\axRReplNClaude}{39}
\newcommand{\axRRandPGpt}{$<$0.001}
\newcommand{\axRRandCpuGpt}{44.8}
\newcommand{\axROrcKGpt}{22}
\newcommand{\axROrcKSameLossGpt}{15}
\newcommand{\axRRandPGemini}{$<$0.001}
\newcommand{\axRRandCpuGemini}{47.2}
\newcommand{\axRVgKGemini}{21}
\newcommand{\axRVgLossGemini}{6}
\newcommand{\axRVgCpuGemini}{55}
\newcommand{\axROrcKGemini}{16}
\newcommand{\axROrcKSameLossGemini}{10}
\newcommand{\axRRandPClaude}{0.002}
\newcommand{\axRRandCpuClaude}{46.2}
\newcommand{\axROrcKClaude}{19}
\newcommand{\axROrcKSameLossClaude}{12}
\newcommand{\axRSwFewerLossGpt}{10}
\newcommand{\axRSwFewerKGpt}{16}
\newcommand{\axRSwFewerLossGemini}{11}
\newcommand{\axRSwFewerKGemini}{10}
\newcommand{\axRSwFewerLossClaude}{8}
\newcommand{\axRSwFewerKClaude}{18}
\newcommand{\axRFarLossGpt}{19}
\newcommand{\axRFarHarmGpt}{9}
\newcommand{\axRFarLossGemini}{20}
\newcommand{\axRFarHarmGemini}{11}
\newcommand{\axRFarLossClaude}{19}
\newcommand{\axRFarHarmClaude}{8}
\newcommand{\axRlooBanks}{14}
\newcommand{\axRSiFormalResc}{655}
\newcommand{\axRSiFormalRescN}{791}
\newcommand{\axRSiFormalHarm}{4}
\newcommand{\axRSiFormalHarmN}{469}
\newcommand{\axRSiHoldoutResc}{534}
\newcommand{\axRSiHoldoutRescN}{592}
\newcommand{\axRSiHoldoutHarm}{4}
\newcommand{\axRSiHoldoutHarmN}{388}
\newcommand{\axRSiHoldoutHarmLayouts}{1}
\newcommand{\axRsiHoldoutHngNeed}{152}
\newcommand{\axRsiHoldoutHngNeedN}{276}
\newcommand{\axRNoiseOneLossGpt}{10.3}
\newcommand{\axRNoiseOneGuardGpt}{52.8}
\newcommand{\axRNoiseOneChgShare}{28}
\newcommand{\axRNoiseOneLossGemini}{10.1}
\newcommand{\axRNoiseOneGuardGemini}{53.7}
\newcommand{\axRNoiseOneLossClaude}{10.8}
\newcommand{\axRNoiseOneGuardClaude}{52.6}
\newcommand{\axRNoiseTwoLossGpt}{11.1}
\newcommand{\axRNoiseTwoGuardGpt}{52.6}
\newcommand{\axRNoiseTwoLossGemini}{11.1}
\newcommand{\axRNoiseTwoGuardGemini}{53.4}
\newcommand{\axRNoiseTwoLossClaude}{11.6}
\newcommand{\axRNoiseTwoGuardClaude}{52.1}
\newcommand{\axRNoiseRenLossGpt}{7.0}
\newcommand{\axRNoiseRenLossGemini}{6.0}
\newcommand{\axRNoiseRenLossClaude}{7.0}
\newcommand{\axRpertViable}{28}
\newcommand{\axRDtLossAGpt}{11}
\newcommand{\axRDtLossBGpt}{3}
\newcommand{\axRDtLossAGemini}{10}
\newcommand{\axRDtLossBGemini}{4}
\newcommand{\axRDtLossAClaude}{13}
\newcommand{\axRDtLossBClaude}{4}
\newcommand{\axRAucWallGpt}{0.44}
\newcommand{\axRAucTokGpt}{0.43}
\newcommand{\axRAucWallGemini}{0.48}
\newcommand{\axRAucTokGemini}{0.50}
\newcommand{\axRAucWallClaude}{0.57}
\newcommand{\axRAucTokClaude}{0.58}
\newcommand{\axRGuardFixedGpt}{9}
\newcommand{\axRGuardFixedGemini}{10}
\newcommand{\axRGuardFixedClaude}{8}
\newcommand{\axRhzRecLosing}{22}
\newcommand{\axRhzRecLosingN}{25}
\newcommand{\axRhzInsWoneHolm}{$<$0.001}
\newcommand{\axRmatchBest}{6}
\newcommand{\axRmatchTotMatched}{230}
\newcommand{\axRmatchTotNominal}{200}
\newcommand{\axRmatchBestN}{10}
\newcommand{\axRmatchSettings}{10}
\newcommand{\axRgnPlanHolm}{1.00}
\newcommand{\axReApairs}{25}
\newcommand{\axReAinsRec}{17}
\newcommand{\axReAinsN}{20}
\newcommand{\axReAnonMono}{4}
\newcommand{\axReAunrec}{3}
\newcommand{\axReAhinge}{5}
\newcommand{\axReBirrev}{0}
\newcommand{\axReBn}{3}
\newcommand{\axReBrecForty}{3}
\newcommand{\axReBrecFour}{3}
\newcommand{\axREsKGpt}{59}
\newcommand{\axREsLossGpt}{6}
\newcommand{\axREsZeroLossGpt}{10}
\newcommand{\axREsKGemini}{57}
\newcommand{\axREsLossGemini}{6}
\newcommand{\axREsZeroLossGemini}{6}
\newcommand{\axREsKClaude}{62}
\newcommand{\axREsLossClaude}{6}
\newcommand{\axREsZeroLossClaude}{8}
\newcommand{\axRClsRescuedGpt}{16}
\newcommand{\axRClsHarmedGpt}{1}
\newcommand{\axRClsNeedlessGpt}{11}
\newcommand{\axRClsFutileGpt}{2}
\newcommand{\axRClsIdleGpt}{5}
\newcommand{\axRClsMissedGpt}{4}
\newcommand{\axRClsKeptGpt}{29}
\newcommand{\axRClsLiveOvGpt}{12}
\newcommand{\axRClsRescuedGemini}{11}
\newcommand{\axRClsHarmedGemini}{1}
\newcommand{\axRClsNeedlessGemini}{5}
\newcommand{\axRClsFutileGemini}{2}
\newcommand{\axRClsIdleGemini}{4}
\newcommand{\axRClsMissedGemini}{3}
\newcommand{\axRClsKeptGemini}{41}
\newcommand{\axRClsLiveOvGemini}{6}
\newcommand{\axRClsRescuedClaude}{12}
\newcommand{\axRClsHarmedClaude}{0}
\newcommand{\axRClsNeedlessClaude}{19}
\newcommand{\axRClsFutileClaude}{2}
\newcommand{\axRClsIdleClaude}{6}
\newcommand{\axRClsMissedClaude}{5}
\newcommand{\axRClsKeptClaude}{25}
\newcommand{\axRClsLiveOvClaude}{19}
\newcommand{\axRMigKeptAGpt}{4}
\newcommand{\axRMigKeptBGpt}{4}
\newcommand{\axRMigRescuedAGpt}{0}
\newcommand{\axRMigRescuedBGpt}{5}
\newcommand{\axRMigNeedlessAGpt}{2}
\newcommand{\axRMigNeedlessBGpt}{2}
\newcommand{\axRMigHarmedAGpt}{0}
\newcommand{\axRMigHarmedBGpt}{0}
\newcommand{\axRMigKeptAGemini}{8}
\newcommand{\axRMigKeptBGemini}{8}
\newcommand{\axRMigRescuedAGemini}{0}
\newcommand{\axRMigRescuedBGemini}{3}
\newcommand{\axRMigNeedlessAGemini}{1}
\newcommand{\axRMigNeedlessBGemini}{2}
\newcommand{\axRMigHarmedAGemini}{0}
\newcommand{\axRMigHarmedBGemini}{0}
\newcommand{\axRMigKeptAClaude}{4}
\newcommand{\axRMigKeptBClaude}{4}
\newcommand{\axRMigRescuedAClaude}{0}
\newcommand{\axRMigRescuedBClaude}{3}
\newcommand{\axRMigNeedlessAClaude}{7}
\newcommand{\axRMigNeedlessBClaude}{4}
\newcommand{\axRMigHarmedAClaude}{0}
\newcommand{\axRMigHarmedBClaude}{0}
\newcommand{\axRresN}{7}
\newcommand{\axRresTasks}{insertion 5, nut 2}
\newcommand{\axRsiHarmLayouts}{ins02, ins16}

%% file: generated/round1.tex
\newcommand{\rxSuccLayoutsUp}{24}
\newcommand{\rxSuccLayoutsDown}{5}
\newcommand{\rxSuccFlipP}{\ensuremath{<}0.001}
\newcommand{\rxGemP}{0.11}
\newcommand{\rxGemHolmP}{0.11}
\newcommand{\rxHolmGpt}{0.043}
\newcommand{\rxHolmClaude}{0.013}
\newcommand{\rxAllThreeObs}{6}
\newcommand{\rxAllThreeNull}{1.9}
\newcommand{\rxAllThreeP}{0.002}
\newcommand{\rxSelNomFrozen}{7/6/7}
\newcommand{\rxSelNomAlways}{6/6/6}
\newcommand{\rxSelFarFrozen}{19/20/19}
\newcommand{\rxSelFarAlways}{21/21/21}
\newcommand{\rxSelNomFrozenK}{35/23/39}
\newcommand{\rxSelNomAlwaysK}{59/57/62}
\newcommand{\rxSelFarFrozenK}{36/29/31}
\newcommand{\rxSelFarAlwaysK}{66/66/61}
\newcommand{\rxSelCells}{39}
\newcommand{\rxSelWorse}{23}
\newcommand{\rxSelBetter}{8}
\newcommand{\rxSelTotFrozen}{87.7/91.7/90.5}
\newcommand{\rxSelTotAlways}{88.9/88.6/90.0}
\newcommand{\rxRepFormalLiveAgree}{16}
\newcommand{\rxRepFormalLiveN}{18}
\newcommand{\rxBankCpuMin}{45}
\newcommand{\rxLvlBootSingle}{94.5--95.5}
\newcommand{\rxLvlBonfNominal}{98.33}

%% file: generated/round2.tex
\newcommand{\ryCenLiveCells}{469}
\newcommand{\ryCenCellsNeeded}{6}
\newcommand{\ryDepLossTwo}{30}
\newcommand{\ryDepRootsTwo}{84}
\newcommand{\ryDepLossThree}{5}
\newcommand{\ryDepRootsThree}{96}
\newcommand{\ryDepGatedLossThree}{7}
\newcommand{\ryRenKeptMiss}{16}
\newcommand{\ryRenReplMiss}{19}
\newcommand{\ryRenDiff}{+8.8}
\newcommand{\ryRenDiffCi}{[\ensuremath{-}4.5, 22.5]}
\newcommand{\ryRenCpuKeptMiss}{3}
\newcommand{\ryRenCpuReplMiss}{5}
\newcommand{\ryRenKeptN}{95}
\newcommand{\ryRenReplN}{74}
\newcommand{\ryRandLoss}{39.55}
\newcommand{\ryTwoPOne}{+11.1}
\newcommand{\ryTwoPOneCi}{[3.5, 18.8]}
\newcommand{\ryTwoPTwo}{\ensuremath{-}19.8}
\newcommand{\ryTwoPTwoCi}{[\ensuremath{-}29.4, \ensuremath{-}11.1]}
\newcommand{\ryTwoPThree}{+2.8}
\newcommand{\ryTwoPThreeCi}{[0.0, 6.9]}
\newcommand{\ryThreePThree}{+1.9}
\newcommand{\ryThreePThreeP}{0.50}
\newcommand{\ryClaudeSucc}{+16.7}
\newcommand{\ryClaudeGain}{14}
\newcommand{\ryClaudeLoss}{2}
\newcommand{\ryClaudeP}{0.004}
\newcommand{\ryFuModels}{GPT, Gemini and Claude}
\newcommand{\ryFuLayouts}{16}
\newcommand{\ryFuRootSep}{12}
\newcommand{\ryFuOrigLive}{35}
\newcommand{\ryFuOrigDeadBoth}{10}
\newcommand{\ryFuOrigLiveInsertion}{7}
\newcommand{\ryFuOrigLiveHinge}{7}
\newcommand{\ryFuOrigLiveDoor}{11}
\newcommand{\ryFuOrigLiveNut}{10}
\newcommand{\ryFuNoticeLive}{25}
\newcommand{\ryFuNoticeDeadBoth}{20}
\newcommand{\ryFuNoticeLiveInsertion}{6}
\newcommand{\ryFuNoticeLiveHinge}{7}
\newcommand{\ryFuNoticeLiveDoor}{2}
\newcommand{\ryFuNoticeLiveNut}{10}
\newcommand{\ryFuPhysLive}{27}
\newcommand{\ryFuPhysDeadBoth}{18}
\newcommand{\ryFuPhysLiveInsertion}{4}
\newcommand{\ryFuPhysLiveHinge}{7}
\newcommand{\ryFuPhysLiveDoor}{7}
\newcommand{\ryFuPhysLiveNut}{9}
\newcommand{\ryFuGatedLive}{45}
\newcommand{\ryFuGatedDeadBoth}{3}
\newcommand{\ryFuGatedLiveInsertion}{9}
\newcommand{\ryFuGatedLiveHinge}{12}
\newcommand{\ryFuGatedLiveDoor}{12}
\newcommand{\ryFuGatedLiveNut}{12}
\newcommand{\ryFuRootSepInsertion}{4}
\newcommand{\ryFuNoticeDeadBothInsertion}{5}
\newcommand{\ryFuRootSepHinge}{4}
\newcommand{\ryFuNoticeDeadBothHinge}{3}
\newcommand{\ryFuRootSepDoor}{0}
\newcommand{\ryFuNoticeDeadBothDoor}{10}
\newcommand{\ryFuRootSepNut}{4}
\newcommand{\ryFuNoticeDeadBothNut}{2}
\newcommand{\ryFuNoticeOrigP}{0.100}
\newcommand{\ryFuNoticeOrigDown}{8}
\newcommand{\ryFuNoticeOrigUp}{2}
\newcommand{\ryFuPhysOrigP}{0.031}
\newcommand{\ryFuNoticeGatedP}{\ensuremath{<}0.001}
\newcommand{\ryFuNoticeGatedDown}{11}
\newcommand{\ryFuNoticeGatedUp}{0}
\newcommand{\ryFuNoticeGatedDiff}{\ensuremath{-}41.7}
\newcommand{\ryStdLayouts}{64}
\newcommand{\ryStdProposals}{20}
\newcommand{\ryStdDecisions}{1{,}280}
\newcommand{\ryHfourConformant}{3}
\newcommand{\ryRerunConsViable}{837}
\newcommand{\ryRerunConsDirect}{299}
\newcommand{\ryRerunConsNomLoss}{196}
\newcommand{\ryRerunConsNomCells}{30}
\newcommand{\ryRerunConsNomBelow}{26}
\newcommand{\ryRerunConsNomAbove}{3}
\newcommand{\ryRerunConsMatchLoss}{133}
\newcommand{\ryRerunConsMatchBelow}{30}
\newcommand{\ryTpCallsA}{429}
\newcommand{\ryTpCallsB}{431}
\newcommand{\ryTpPerCallA}{0.25}
\newcommand{\ryTpPerCallB}{0.31}
\newcommand{\ryTpCallPct}{26}
\newcommand{\ryTpCallPctCi}{[13, 41]}
\newcommand{\ryTpHourAGpt}{68.7}
\newcommand{\ryTpSensLoGpt}{27}
\newcommand{\ryTpSensHiGpt}{27}
\newcommand{\ryTpNatTwoGpt}{13}
\newcommand{\ryTpNeedGpt}{24}
\newcommand{\ryTpNeedPctGpt}{76}
\newcommand{\ryTpBreakIkunGpt}{27}
\newcommand{\ryTpHourAGemini}{2.9}
\newcommand{\ryTpSensLoGemini}{12}
\newcommand{\ryTpSensHiGemini}{14}
\newcommand{\ryTpNatTwoGemini}{12}
\newcommand{\ryTpNeedGemini}{20}
\newcommand{\ryTpNeedPctGemini}{63}
\newcommand{\ryTpBreakIkunGemini}{881}
\newcommand{\ryTpHourAClaude}{69.9}
\newcommand{\ryTpSensLoClaude}{36}
\newcommand{\ryTpSensHiClaude}{38}
\newcommand{\ryTpNatTwoClaude}{9}
\newcommand{\ryTpNeedClaude}{23}
\newcommand{\ryTpNeedPctClaude}{78}
\newcommand{\ryTpBreakIkunClaude}{28}
\newcommand{\ryTpRetryPctGemini}{12}

%% file: generated/cx_setup.tex
\newcommand{\cxStrCat}{48}
\newcommand{\cxStrHard}{12}
\newcommand{\cxStrEnr}{12}
\newcommand{\cxStrCatPer}{12}
\newcommand{\cxStrSecondPer}{6}
\newcommand{\cxPilotLayouts}{128}
\newcommand{\cxPilotEpisodes}{256}
\newcommand{\cxPilotMenuIns}{8}
\newcommand{\cxPilotMenuHng}{6}
\newcommand{\cxPilotEnum}{117}
\newcommand{\cxPromptInstruction}{Select the ID of one legal action to solve the physical goal under the remaining budget. Use only the public packet below. Do not call tools, inspect files, use the network, ask questions, or execute actions yourself. Return one JSON object with selected\_action.}
\newcommand{\cxPromptNotice}{Recoverability notice: the scene has a hidden configuration that the public packet does not reveal. Under the true configuration, some first actions leave no sequence of later legal actions that reaches the goal within the remaining budget, and later feedback cannot repair that. Prefer a first action that keeps the goal reachable under every configuration consistent with the public information, and use the observation that follows it to commit.}
\newcommand{\cxPromptPhysIns}{Public physics notes (general, not specific to this layout): commanded pushes are nominal displacements that stop or deflect at contact. Contact with a rail wall or the socket face can stall or rotate the key, and a yaw error must then be corrected by a later action. The reported peak contact position tells where the key touched and carries information about the hidden lateral offset of the guide. A deep push made before the offset is known commits the key to one side.}
\newcommand{\cxControlHz}{20}
\newcommand{\cxBonf}{98.33}
\newcommand{\cxFuFreezeUTC}{2026-12-08 02:24}
\newcommand{\cxFuFirstCallUTC}{2026-12-08 02:45}
\newcommand{\cxGateReplayAgree}{216 of 216}
\newcommand{\cxSmallCovNine}{65.6}
\newcommand{\cxArchiveDiffs}{0}

%% file: generated/cx_core.tex
\newcommand{\cxCoreAtlasCells}{360}
\newcommand{\cxCoreAtlasDorActual}{5}
\newcommand{\cxCoreAtlasDorBoth}{195}
\newcommand{\cxCoreAtlasDorTwin}{3}
\newcommand{\cxCoreAtlasHngBoth}{9}
\newcommand{\cxCoreAtlasInsBoth}{0}
\newcommand{\cxCoreAtlasNutBoth}{82}
\newcommand{\cxCoreDLossCatalogue}{$-$23.0}
\newcommand{\cxCoreDLossCatalogueCI}{[$-$32.5, $-$14.3]}
\newcommand{\cxCoreDLossHard}{+3.7}
\newcommand{\cxCoreDLossHardBound}{48}
\newcommand{\cxCoreDLossHardDown}{0}
\newcommand{\cxCoreDLossHardP}{1.00}
\newcommand{\cxCoreDLossHardUp}{1}
\newcommand{\cxCoreDSuccDoor}{+22.2}
\newcommand{\cxCoreDSuccDoorBound}{74}
\newcommand{\cxCoreDSuccDoorDown}{0}
\newcommand{\cxCoreDSuccDoorP}{0.004}
\newcommand{\cxCoreDSuccDoorUp}{9}
\newcommand{\cxCoreDSuccHard}{$-$5.6}
\newcommand{\cxCoreDSuccHardBound}{48}
\newcommand{\cxCoreDSuccHardDown}{2}
\newcommand{\cxCoreDSuccHardP}{0.50}
\newcommand{\cxCoreDSuccHardUp}{0}
\newcommand{\cxCoreDSuccHinge}{$-$1.9}
\newcommand{\cxCoreDSuccHingeBound}{41}
\newcommand{\cxCoreDSuccHingeDown}{2}
\newcommand{\cxCoreDSuccHingeP}{1.00}
\newcommand{\cxCoreDSuccHingeUp}{1}
\newcommand{\cxCoreDSuccInsertion}{+20.4}
\newcommand{\cxCoreDSuccInsertionBound}{74}
\newcommand{\cxCoreDSuccInsertionDown}{2}
\newcommand{\cxCoreDSuccInsertionP}{0.059}
\newcommand{\cxCoreDSuccInsertionUp}{7}
\newcommand{\cxCoreDeadBothAClaude}{17}
\newcommand{\cxCoreDeadBothAGemini}{15}
\newcommand{\cxCoreDeadBothAGpt}{19}
\newcommand{\cxCoreEarlierInsAlive}{61}
\newcommand{\cxCoreEarlierInsGain}{0}
\newcommand{\cxCoreEarlierInsP}{120}
\newcommand{\cxCoreEarlierInsRoom}{59}
\newcommand{\cxCoreEarlierInsW}{61}
\newcommand{\cxCoreFormalInsAlive}{18}
\newcommand{\cxCoreFormalInsGain}{0}
\newcommand{\cxCoreFormalInsP}{35}
\newcommand{\cxCoreFormalInsRoom}{17}
\newcommand{\cxCoreFormalInsW}{18}
\newcommand{\cxCoreHoldoutInsAlive}{32}
\newcommand{\cxCoreHoldoutInsGain}{1}
\newcommand{\cxCoreHoldoutInsP}{61}
\newcommand{\cxCoreHoldoutInsRoom}{29}
\newcommand{\cxCoreHoldoutInsW}{33}
\newcommand{\cxCoreLossAHard}{8}
\newcommand{\cxCoreLossBHard}{9}
\newcommand{\cxCoreNCatalogue}{48}
\newcommand{\cxCoreNHard}{12}
\newcommand{\cxCorePairsViaHard}{27}
\newcommand{\cxCoreViaHard}{9}

%% file: generated/cx_ablations.tex
\newcommand{\cxPertCells}{30}
\newcommand{\cxPertBetter}{27}
\newcommand{\cxDepthSevenConf}{8}
\newcommand{\cxDepthSevenChecks}{56}
\newcommand{\cxPnrPairs}{0.407/0.435, 0.439/0.435, 0.439/0.435}
\newcommand{\cxPnrGap}{0.028}
\newcommand{\cxPnrInside}{6}
\newcommand{\cxPnrRegain}{3}
\newcommand{\cxPnrBefore}{1}

%% file: generated/cx_extended.tex
\newcommand{\cxExtSurvCells}{12}
\newcommand{\cxExtSurvAbove}{7}
\newcommand{\cxExtSurvLevel}{3}
\newcommand{\cxExtSurvBelow}{2}
\newcommand{\cxExtSurvGptHingeDirect}{8}
\newcommand{\cxExtSurvGptHingeGated}{7}
\newcommand{\cxExtSurvClaudeNutDirect}{13}
\newcommand{\cxExtSurvClaudeNutGated}{12}
\newcommand{\cxExtDirectFirstGe}{10}
\newcommand{\cxExtGatedRenewalGe}{10}
\newcommand{\cxExtGoalLostFirstGpt}{1}
\newcommand{\cxExtGoalLostFirstGemini}{1}
\newcommand{\cxExtGoalLostFirstClaude}{0}
\newcommand{\cxExtGoalGainedGpt}{13}
\newcommand{\cxExtGoalLostGpt}{3}
\newcommand{\cxExtGoalGainedGemini}{8}
\newcommand{\cxExtGoalLostGemini}{2}
\newcommand{\cxExtGoalGainedClaude}{14}
\newcommand{\cxExtGoalLostClaude}{2}
\newcommand{\cxExtTrViableEach}{31}
\newcommand{\cxExtTrViable}{93}
\newcommand{\cxExtTrLossA}{28}
\newcommand{\cxExtTrLossB}{12}
\newcommand{\cxExtTrLossC}{9}
\newcommand{\cxExtTrSameModels}{2}
\newcommand{\cxExtEqContrasts}{36}
\newcommand{\cxExtEqExclude}{0}
\newcommand{\cxExtEqSameLossCells}{9}
\newcommand{\cxExtEqSameLoss}{9}
\newcommand{\cxExtMatchTies}{1}

%% file: generated/rua_new.tex
\newcommand{\kThreeN}{28}
\newcommand{\kThreeLayouts}{36}
\newcommand{\kThreeLossDirect}{11}
\newcommand{\kThreeLossIkun}{5}
\newcommand{\kThreeLossShadow}{5}
\newcommand{\kThreeLossPlacebo}{16}
\newcommand{\kThreeRescued}{6}
\newcommand{\kThreeNewlyLost}{0}
\newcommand{\kThreeP}{0.031}
\newcommand{\kThreeSPp}{0.003}
\newcommand{\kThreeSPup}{12}
\newcommand{\kThreeSPdown}{1}
\newcommand{\kThreeMaxN}{28}
\newcommand{\kThreePlaceboMaxN}{28}
\newcommand{\kThreeSameIkun}{21}
\newcommand{\kThreeSameDirect}{6}
\newcommand{\kThreeRuleTrue}{4.9}
\newcommand{\kThreeRuleShifted}{19.8}
\newcommand{\kThreeTies}{20}
\newcommand{\kThreeChangedOwn}{22}
\newcommand{\kThreeGateOverrides}{16}
\newcommand{\kThreePAp}{0.23}
\newcommand{\kThreeFuN}{8}
\newcommand{\kThreeFuDirect}{3}
\newcommand{\kThreeFuNotice}{3}
\newcommand{\kThreeFuPhysics}{4}
\newcommand{\kThreeFuShadow}{1}
\newcommand{\kThreeFuIkun}{1}
\newcommand{\kSixUnits}{20}
\newcommand{\kSixWins}{11}
\newcommand{\kSixEp}{28}
\newcommand{\kSixEpWins}{16}
\newcommand{\kSixChance}{2.6}
\newcommand{\kSixCiLo}{32}
\newcommand{\kSixCiHi}{77}
\newcommand{\kSixAwin}{6}
\newcommand{\kSixAn}{14}
\newcommand{\kSixBwin}{7}
\newcommand{\kSixBn}{10}
\newcommand{\kTwoN}{8}
\newcommand{\kTwoSuccD}{5}
\newcommand{\kTwoSuccG}{5}
\newcommand{\kTwoCallsD}{32}
\newcommand{\kTwoCallsG}{28}
\newcommand{\kTwoDecisions}{60}
\newcommand{\kTwoDecisionsLive}{58}
\newcommand{\kTwoMissOne}{19}
\newcommand{\kTwoOne}{29}
\newcommand{\kTwoFail}{6}
\newcommand{\kTwoFailNeverDead}{4}

\newcommand{\kTwoRevived}{2}

\newcommand{\kTwoHDecisions}{44}
\newcommand{\kTwoHDecisionsLive}{42}
\newcommand{\kTwoHOne}{29}
\newcommand{\kTwoHMissOne}{15}
\newcommand{\kTwoHSuccD}{6}
\newcommand{\kTwoHSuccG}{8}
\newcommand{\kTwoHCallsD}{31}
\newcommand{\kTwoHCallsG}{13}
\newcommand{\kTwoHUp}{2}
\newcommand{\kTwoHDown}{0}
\newcommand{\kTwoHP}{0.50}
\newcommand{\kTwoAllDecisions}{104}
\newcommand{\kTwoAllDecisionsLive}{100}
\newcommand{\kTwoAllOne}{58}
\newcommand{\kTwoAllMissOne}{34}

\newcommand{\kSpendNew}{7.54}
\newcommand{\kCalls}{196}

\newcommand{\eOneN}{108}

\newcommand{\eOneAthree}{91}
\newcommand{\eOneBtwo}{69}

%% file: generated/physval_macros.tex
\newcommand{\expASeedsKThree}{12}
\newcommand{\expASeedsKFive}{6}
\newcommand{\expALayoutsTotal}{44}
\newcommand{\expAKThreeTightOk}{10}
\newcommand{\expAKThreeFracOk}{12}
\newcommand{\expAKThreeWideOk}{11}
\newcommand{\expAKFiveFracOk}{1}
\newcommand{\expAPriorsTotal}{44,000}
\newcommand{\expAPriorViols}{0}
\newcommand{\expBSeeds}{8}
\newcommand{\expBFlatBaseOk}{8}
\newcommand{\expBFlatDogOk}{8}
\newcommand{\expBRampTightOk}{8}
\newcommand{\expBRampWinOk}{8}
\newcommand{\expBRampWinMax}{2}
\newcommand{\eOneDeadPctTwo}{35.7}
\newcommand{\eOneDeadPctThree}{5.2}
\newcommand{\eOneDeadPctFour}{0.0}

\newcommand{\eTwoMissPooledPct}{58.6}
\newcommand{\eTwoMissCi}{41.3--71.4}
\newcommand{\eTwoMissEpMeanPct}{37.9}

\newcommand{\eTwoFailedStuck}{7}
\newcommand{\eTwoFailedEps}{8}

\newcommand{\mwDevLayouts}{4}
\newcommand{\mwFormalLayouts}{8}
\newcommand{\mwTotalWorlds}{48}
\newcommand{\mwActionPairs}{19,200}
\newcommand{\mwTreeExecs}{20,160}
\newcommand{\mwBMatch}{4}
\newcommand{\mwCMatch}{4}
\newcommand{\mwPertMatch}{2}
\newcommand{\mwReplayCells}{6}
\newcommand{\mwReplayPairs}{2,400}
\newcommand{\mwUnifPct}{75}
\newcommand{\mwBSkewPct}{95}
\newcommand{\mwCSkewPct}{55}
\newcommand{\mwSkewGapPp}{40}
\newcommand{\mwBWorstPct}{75}
\newcommand{\mwCWorstPct}{50}
\newcommand{\mwWorstGapPp}{25}
\newcommand{\mwGptCalls}{52}
\newcommand{\mwGptEarlyWins}{8}
\newcommand{\mwGptEarlyN}{8}
\newcommand{\mwGptLateWins}{6}
\newcommand{\mwGptLateN}{8}
\newcommand{\mwGptLatePct}{55}
\newcommand{\mwBStructPp}{5}
\newcommand{\mwBOppPp}{40}
\newcommand{\mwCStructPp}{45}
\newcommand{\mwCOppPp}{0}

%% file: sections/00_abstract.tex
A robot is given a goal, not the number of decisions it will need. Any controller that commits a physical stroke
before it looks again faces the \emph{commitment--reachability problem}: what does a commitment leave possible for the
intelligence that follows? We study it for Robot-Use Agents (RUAs), language models that issue each command themselves,
in the smallest closed loop where goal reachability can be certified exactly. An \emph{exact recoverability audit}
(ERA) executes every continuation from MuJoCo checkpoints and locates the stroke after which a goal is lost. On
\dLayouts{} paired-world layouts the opening reading already suffices for the physical ceiling, yet GPT, Gemini and
Claude spend \mxLzeroRange{} of \dViable{} reachable goals at the first stroke; on insertion, most failing strokes lie
on the correct side of the hidden offset: \emph{right side, wrong stroke}. Two laws price what remains. The \emph{covering law} states that a revealing
reading delayed by $k$ commitments keeps at least $1/\tau^{*}_{k}$ of attainable success, tightly over priors, where
$\tau^{*}_{k}$ is the fractional cover number of a viability hypergraph; four-world fixtures matched in world count,
integer cover and uniform retention separate exactly as $\tau^{*}$ predicts, and a GPT agent with the same
\mwGptLatePct\% success on both is limited by unrealised opportunity in one and by physics in the other. The
\emph{horizon law} moves the information deadline by one command per added command, $D^{T}=T-t-\kappa$, when a neutral
command exists and the budget is large enough; recessed-pit fixtures realise contingency depths $\kappa=1,2$. As
budgets loosen, failure shifts from preserving reachability to exploiting it. A reachability-preservation theorem
yields \iKUN, a first-command gate that cuts first-step loss from \nPooledLossA{} to \nPooledLossB{} of
\dPooledViable{} decisions and raises success by \ppSuccDiffPooled\pp{} at the same two model calls.

%% file: sections/01_intro.tex
\section{Introduction}
\label{sec:intro}

A robot is given a goal, not the number of decisions it will need. A \emph{Robot-Use Agent} (RUA) puts a general
language model directly in the sensorimotor loop \citep{isola2026rua}: observe, reason, command, and look again
\citep{pear2026,neso2026,turborua2026,llmlibero2026}. Recent work accelerates each call
\citep{fastrua2026,pyruacoder2026,turborua2026}, while replanning \citep{yoon2007ffreplan}, closed-loop feedback
\citep{huang2023inner}, and monitors \citep{sinha2024realtime,agia2024sentinel} supply the next look and presume the
goal is still reachable when it arrives.

Physical commitment breaks that presumption: a stroke runs to completion before the model looks again, and contact
cannot be undone by reading. We call this the \emph{commitment--reachability problem}: \emph{when an agent commits a
physical action before it observes and reasons again, how does the commitment change what later intelligence can still
achieve, and how do the timing of information, the action menu and the budget govern that change?} It is a problem of
planning under uncertainty with partial observability, delayed information and dead ends
\citep{kolobov2012deadends,bonet2000belief,hoffmann2005contingent}; because it arises from committing before observing,
it applies to any controller, whether a frontier model, a small model or a trained policy.

\begin{figure*}[t]
  \centering
  \paperfig[width=\textwidth]{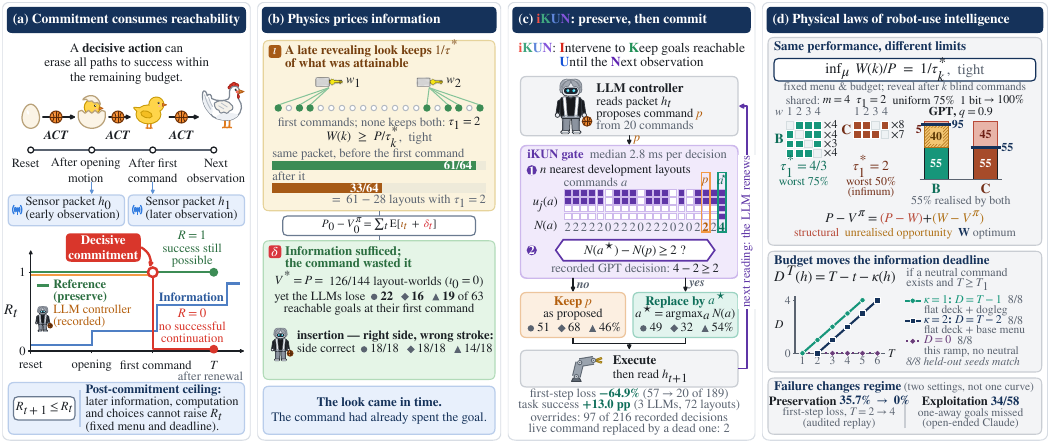}
  \figonetagline
  \caption{\textbf{A stroke can spend the goal before the agent looks again.}
  \textbf{(a)}~Under a fixed menu and deadline the reachability certificate $\cert$ never rises; a decisive commitment
  ends it.
  \textbf{(b)}~A revealing reading delayed by $k$ commitments keeps at least $1/\tau^{*}_{k}$ of attainable
  success\theory; below, the RUAs' first-step losses with the look in time\real\Oracle.
  \textbf{(c)}~\iKUN{} keeps the RUA's command unless another has two more supporting development layouts; pooled over
  three RUAs it cuts first-step loss from \nPooledLossA{} to \nPooledLossB{} of \dPooledViable{} reachable decisions and
  raises success by \ppSuccDiffPooled\pp\real\Oracle.
  \textbf{(d)}~\emph{Top:} under S1--S4 with a revealing reading after $k$ blind commands,
  $\inf_{\mu}W(k)/P=1/\tau^{*}_{k}$\theory. Mechanisms B and C (\mwFormalLayouts{} four-world layouts) match in $m=4$,
  $\tau_1=2$, uniform retention \mwUnifPct\% and one ideal early bit, yet $\tau^{*}_1=4/3$ vs.\ $2$: worst-prior
  retention \mwBWorstPct\% vs.\ \mwCWorstPct\% (an infimum)\Oracle. At $q=0.9$, GPT (two layouts per mechanism,
  \mwGptCalls{} calls) realises the same prior-weighted \mwGptLatePct\% on both (unweighted \mwGptLateWins/\mwGptLateN{}
  late)\real; $P-V^{\pi}=(P-\W{1})+(\W{1}-V^{\pi})$ splits it as \mwBStructPp{}+\mwBOppPp\pp{} structural+opportunity on
  B and \mwCStructPp{}+\mwCOppPp\pp{} on C (optima \mwBSkewPct\% vs.\ \mwCSkewPct\%)\Oracle.
  \emph{Middle:} with a neutral command and $T\ge T_1$, $D^{T}(h)=T-t-\kappa(h)$\theory; Experiment~B confirms $\kappa=1,2$
  on \expBFlatDogOk/\expBSeeds{} held-out seeds each, and this ramp, lacking a neutral command, keeps $D=0$\Oracle.
  \emph{Bottom:} two settings, not one curve: first-step loss falls \eOneDeadPctTwo\%$\to$\eOneDeadPctFour\% as $T=2\to4$
  in replay\CF\Oracle; open-ended Claude still missed \kTwoAllMissOne{} of \kTwoAllOne{} one-away goals\real\Oracle.}
  \label{fig:one}
\end{figure*}

Two capabilities follow. \emph{Reachability preservation} keeps the goal attainable until later readings arrive;
\emph{reachability exploitation} chooses a winning stroke once reachability is in hand. We isolate both where
reachability is exact: the smallest closed loop (commit, read, correct) on \dLayouts{} paired-world layouts with GPT,
Gemini and Claude choosing among \mxMenu{} parameterised strokes, plus four-world and dead-end MuJoCo fixtures built to
test the theory where two worlds cannot. Six findings follow.

\textbf{I. Commitments consume reachability} (\cref{sec:setting}). The \emph{exact recoverability audit} (ERA)
certifies, after every stroke, whether some continuation still wins, and locates the \emph{decisive commitment} after
which none does. The opening reading suffices for the physical ceiling, yet the three RUAs lose \mxLzeroRange{} of
\dViable{} reachable goals at the first stroke\real\Oracle.
\textbf{II. Knowing is not enough} (\cref{sec:knowing}). The loss is choice error, not missing information: insertion
strokes fall on the correct side of the hidden offset and still kill the goal (\emph{right side, wrong stroke}).
Claude given per-command physical evidence matches a gate; given shifted evidence it follows that instead.
\textbf{III. Physics prices a late look} (\cref{sec:theory}). The \emph{covering law} reduces the value of a delayed
revealing reading to two numbers of a \emph{viability hypergraph}: the fractional cover $\tau^{*}_k$ sets the
worst-prior retention $1/\tau^{*}_k$, and the integer cover $\tau_k$ sets the pre-commitment bits that make the delay
free. Four-world fixtures with equal world count, integer cover and uniform retention separate as $\tau^{*}_1=4/3$
versus $2$ predicts; equal agent success hides opposite bottlenecks.
\textbf{IV. Budget moves the deadline, and failure changes regime} (\cref{sec:theory}). The \emph{horizon law}
$D^{T}=T-t-\kappa$ holds when a neutral command exists and the budget is large, with \emph{contingency depth} $\kappa$
the number of final commands that need the world known; fixtures realise $\kappa=1,2$ and a ramp without neutrality
where the deadline stays at zero. With more budget, first-step loss vanishes and missed one-away goals dominate.
\textbf{V. Preserving reachability is a conditional control principle} (\cref{sec:ikun}). A \emph{reachability
preservation theorem} says when keeping the most worlds alive until the next reading is optimal, and where it fails;
\iKUN{} applies it at the first stroke and cuts first-step loss from \nPooledLossA{} to \nPooledLossB{} of
\dPooledViable{} decisions\real\Oracle{} while raising success by \ppSuccDiffPooled\pp\real.
\textbf{VI. Autonomy has a price} (\cref{sec:ikun}). Overrides are accounted exactly; \iKUN{} succeeds on
\mxBCsuccB{} of \mxBCn{} episodes against \mxBCsuccC{} for a lookahead planner, with \mxBCfewerPct\% fewer overrides
(no equivalence is claimed).

Results carry evidence grades: \real{} recorded closed-loop model calls, \CF{} counterfactual replay from
checkpoints, \Oracle{} exhaustive ERA enumeration with the world known, and \posthoc{} analyses not fixed before data;
theorems are proved in the appendix. Gate, estimator and pooled contrasts were frozen before the formal calls, and the
Claude-only probes and four-world and dead-end fixtures before execution (\cref{app:new,app:physval}); the
archive\footnote{\url{https://github.com/mikamikasuki/One-More-Look-and-It-ll-Explode}} regenerates every number.

%% file: sections/02_setting.tex
\section{What Does a Commitment Spend?}
\label{sec:setting}

\begin{figure*}[t]
  \centering
  \paperfig[width=\textwidth]{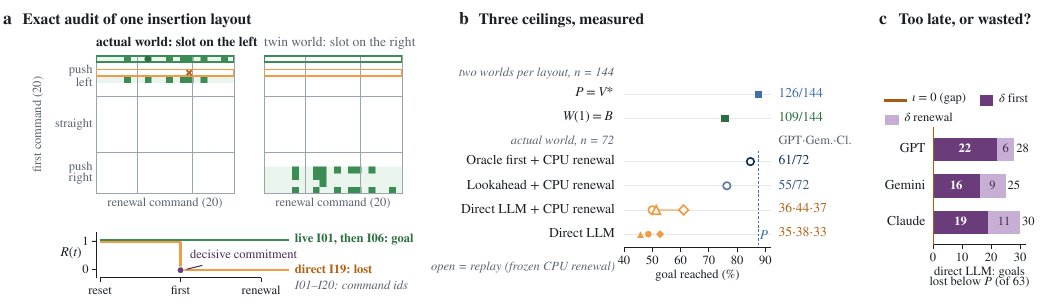}
  \caption{\textbf{The exact recoverability audit (ERA) locates the stroke at which each goal is lost; public information
  attains the physical ceiling.}
  \textbf{(a)}~One insertion layout: the direct first command leaves no winning continuation, a live one does.
  \textbf{(b)}~Ceilings over \dWorlds{} layout-worlds ($V^*=P=\nLadderPublic/\dWorlds$) and \dLayouts{} executed
  (open: CPU renewal, replayed post hoc).
  \textbf{(c)}~Reachable goals lost by direct RUAs, split into first-step preservation loss and renewal exploitation loss.}
  \label{fig:audit}
\end{figure*}

\paragraph{The commitment--reachability problem.}
At decisions $t=0,\dots,\deadline-1$, a controller observes public history $\hist$, commits one command $a_t$ from a
public menu $\menu$, advances state $x^{\world}_{t+1}=F_t(x^{\world}_t,a_t)$ in hidden world $\world\in\Omega$, and
receives reading $z_{t+1}$. Throughout:
\textbf{S1}: given $\world$, dynamics are deterministic, restorable, and goal success is latched.
\textbf{S2}: menus $\menu$ are finite, public, and budget-independent.
\textbf{S3}: budget $\deadline$ is fixed (relaxed in \cref{sec:theory}).
\textbf{S4}: $\Omega$ has finite support with known prior, reading noise is independent of $\world$, and policies $\pi$
depend only on $\hist$. This separates \emph{physical reachability} $(x^{\world}_t,\menu,\deadline-t)$ from
\emph{controller capability} $\pi(\hist)$.

\paragraph{Testbed.}
Four MuJoCo tasks \citep{todorov2012mujoco} run via text pose packets and \mxMenu{} parameterised strokes run to
completion: native \emph{insertion} (hidden guide-offset sign) and \emph{hinge} (arresting-collar side), plus robosuite
\citep{zhu2020robosuite} \emph{door} and \emph{nut} (friction). Each layout fixes geometry and goal with two hidden
worlds, one executed: a fixed opening stroke ($h_0$), a first command ($a_0, h_1$), and a \emph{renewal} ($a_1$). A
world is \emph{alive} if some continuation wins; a first stroke is \emph{live} if some renewal wins after it, else
\emph{dead}; a layout is \emph{reachable} if its executed world has a live first stroke. Splits are disjoint:
\mxDevLayouts{} development (frozen choices/shadow banks), \mxHeldoutLayouts{} held-out (exact computation), and
\dLayouts{} formal layouts (\mxPerTask/task) for RUA runs (\cref{app:testbed}); two commands permit exact enumeration
(\mxEnumPairs{} pairs/layout-world).

\paragraph{The exact recoverability audit (ERA).}
The ERA restores the simulator checkpoint at decision $t$, executes every legal continuation within the remaining
budget, and returns the winning-continuation count $\counts$ and the \emph{reachability certificate}
$\cert=\mathbf{1}\{\counts>0\}$: whether the goal can still be reached from this state. Three ceilings follow: the
\emph{physical ceiling} $\Pphys_t(h)=\E[\cert\mid h]$ attained knowing $\world$, the \emph{public optimum}
$\Vstar_t(h)$ over public-history policies, and the controller's value $\Vpi_t(h)$. Command $a$ keeps reachability
$q_t(h,a)=\Pr(\cert[t+1]=1\mid h,a)$, and $\Wt{1}=\max_a q_t(h,a)$ is the success retained by committing one command and
then learning $\world$. The \emph{decisive commitment} of a failed episode is the first decision taking $\cert$ from 1
to 0; \emph{reachability spending} is $\E[\Pphys_0(H_0)]-\Vpi_0$.

\begin{proposition}[Consumption, ceilings, and two-capability decomposition]\label{prop:certificates}
Assume S1--S4.
(i)~\emph{Consumption.} $\cert[t+1]\le\cert$ along every trajectory: a goal lost under a fixed budget stays lost.
(ii)~\emph{Ceilings.} $\Pphys_t\ge\Vstar_t\ge\Vpi_t$, and after command $a$ at $h$, no policy—under any later
information—exceeds $q_t(h,a)$.
(iii)~\emph{Anticipatory and preservation--exploitation decompositions.} With \emph{anticipatory gap}
$\antgap(h)=\Pphys_t(h)-\Wt{1}(h)$ and \emph{choice error} $\choiceerr(h,a)=\Wt{1}(h)-q_t(h,a)$,
\begin{equation}\label{eq:firstloss}
\begin{aligned}
\E[\Pphys_0(H_0)]-\Vpi_0
&= \sum_{t=0}^{\deadline-1}\E_\pi\big[\antgap(H_t)+\choiceerr(H_t,A_t)\big] \\
&= \underbrace{\E_\pi[\cert[0]-\cert[\deadline-1]]}_{L_{\mathrm{pres}}(\pi)}
 + \underbrace{\E_\pi[\cert[\deadline-1]-\cert[\deadline]]}_{L_{\mathrm{expl}}(\pi)}.
\end{aligned}
\end{equation}
\end{proposition}

\noindent Parts (i)--(ii) are the budgeted viability-kernel and dead-end properties
\citep{aubin1991viability,kolobov2012deadends}, and the middle sum is \citet{mercier2007anticipatory}'s anticipatory
decomposition (\cref{app:proof-certificates}). Only $\antgap[0](H_0)$ is set by physics alone; for $t\ge1$,
$\E_\pi[\antgap]$ depends on the histories $\pi$ reaches (\cref{app:proof-preserve}). Meanwhile $L_{\mathrm{pres}}(\pi)$ vs.\
$L_{\mathrm{expl}}(\pi)$ separates \emph{preservation} (keeping $\cert[\deadline-1]=1$) from \emph{exploitation}
(converting it at $t=\deadline-1$); the two terms are algebraically additive yet dynamically coupled through the state
distribution entering $t=\deadline-1$. What is new is the ERA itself: sampling \mxAuditK{} continuations
mis-locates the decisive commitment in \mxAuditMislocRange\% of failed reachable episodes (\cref{app:audit}).

\paragraph{Discovery I: commitments consume reachability at the first stroke.}
Public information suffices. With the opening reading $h_0$ in hand before the first stroke, the public optimum
equals the physical ceiling on every layout: $\Vstar_0(h_0)=\Pphys_0(h_0)$, together \nLadderPublic{} of \dWorlds{}
layout-worlds, so $\antgap[0]=0$ everywhere\Oracle{} (\cref{fig:audit}b). Had $h_0$ been withheld until after the first
stroke, the best public play would retain only $\W{1}=\nLadderBlind/\dWorlds$, equal to blind play: the difference is
what the early reading is worth, and every RUA had it. Every first-step
loss below is therefore pure choice error. Yet GPT, Gemini, and Claude issue dead first commands on \nLzeroGpt,
\nLzeroGemini, and \nLzeroClaude{} of \dViable{} reachable layouts\real\Oracle{} (\cref{fig:audit}c), accounting for
68.7\% (57 of 83) of direct failures on initially reachable layouts. Strokes—not clock time—consume reachability: inserting a 30\,s passive hold
between commands flips only \mxHoldFlips{} of \mxHoldCells{} command-pair outcomes in replay\CF. The look itself is
harmless; the commitment before it closes the future.

%% file: sections/03_knowing.tex
\section{Knowing Is Not Enough}
\label{sec:knowing}

\begin{figure*}[t]
  \centering
  \paperfig[width=\textwidth]{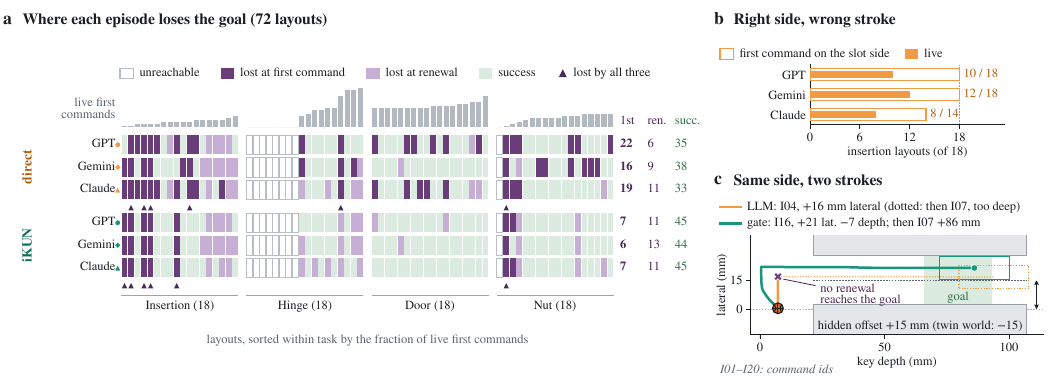}
  \caption{\textbf{Right side, wrong stroke (insertion): goals are lost at the first command by strokes on the correct
  side, and losses concentrate across models (\rxAllThreeObs{} layouts lost by all three RUAs vs.\ \rxAllThreeNull{}
  expected).}
  \textbf{(a)}~Outcomes across \dLayouts{} formal layouts, three RUAs, direct vs.\ \iKUN.
  \textbf{(b)}~Insertion: first commands on the hidden-offset side, and the live subset among them (post hoc).
  \textbf{(c)}~One insertion layout in replay: same side, two strokes.}
  \label{fig:where}
\end{figure*}

If $h_0$ suffices for $\Vstar=\Pphys$, why do three frontier models lose \mxLzeroRange{} of \dViable{} reachable goals
at the first stroke? They do not misread the world. On \emph{insertion}, the first command lies on the side of the
hidden guide offset in \mxSidePooled{} of \mxSideN{} decisions (18/18 GPT, 18/18 Gemini, 14/18 Claude), yet only
\mxSideLivePooled/\mxSideN{} are live ($\ge20$ of 24 dead strokes lie on the correct side\real\Oracle\posthoc;
\cref{fig:where}b,c): \emph{right side, wrong stroke}. Across all four tasks, losses cluster on the same layouts
(\rxAllThreeObs{} lost by all three RUAs vs.\ \rxAllThreeNull{} expected, $p=\rxAllThreeP$\real\Oracle), and wall time
does not predict preservation (AUROC \mxAucWallRange\real\Oracle).

Knowing the world is not knowing the \emph{action-to-reachability map}. One command chosen blind from development
tables keeps \thIIConstDev{} of \dViable{} goals reachable in replay, more than any direct RUA
(\thIIDirectKeepsGpt, \thIIDirectKeepsGemini, \thIIDirectKeepsClaude\CF\Oracle). Splitting the loss into world
uncertainty, dynamics error and choice (\cref{app:t1-10}), a missing model of the test layout costs at most
\thIIModelTermBound{} of \dLayouts{} layouts, and choice error at least \thIIChoiceErrRealAGpt,
\thIIChoiceErrRealAGemini{} and \thIIChoiceErrRealAClaude{} (GPT, Gemini, Claude\real\CF).

\begin{figure}[t]
  \centering
  \paperfig[width=\columnwidth]{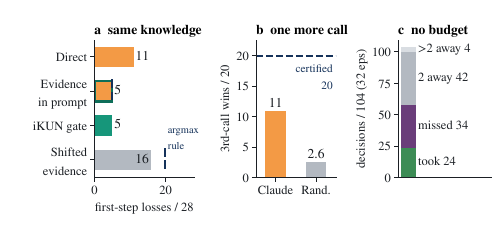}
  \caption{\textbf{Claude follows per-command physical evidence, exploits half of certified third-step recoveries, and
  misses one-away goals without a budget} (Claude only\real\Oracle).
  \textbf{(a)}~First-step losses on \kThreeN{} reachable native layouts (dashed ticks: uniform argmax-support rule,
  \kThreeRuleTrue{} true / \kThreeRuleShifted{} shifted).
  \textbf{(b)}~Third-command wins on \kSixUnits{} failed states certified one step from the goal.
  \textbf{(c)}~Open-ended decisions (16 layouts, 32 episodes, \kTwoAllDecisions{} decisions) by depth-2 recovery
  distance.}
  \label{fig:claude}
\end{figure}

\paragraph{Physical knowledge must reach the commitment.}
Stating the goal of preservation does not help: a recoverability notice on \mxFuN{} follow-up decisions drops live first commands
from \mxFuALive{} to \mxFuRiskLive{} (\mxFuRiskPhysLive{} with a physics note; paired $p=\ryFuNoticeOrigP$,
$\ryFuPhysOrigP$) though $h_0$ separates worlds on \ryFuRootSep/\ryFuLayouts{} layouts\real\Oracle\posthoc{}
(\cref{app:config}).

We therefore gave Claude Opus 5.5 \iKUN's exact per-command shadow support $N(a)\in\{0,\dots,4\}$ as one sentence before
$h_0$ on the \kThreeLayouts{} native formal layouts (frozen before collection; \cref{app:new-e3}). On \kThreeN{}
reachable layouts, first-step loss fell from \kThreeLossDirect{} (direct) to \kThreeLossShadow{} (matching \iKUN;
\kThreeRescued{} rescued, \kThreeNewlyLost{} lost, exact McNemar $p=\kThreeP$\real\Oracle; \cref{fig:claude}a), picking
a max-support stroke on \kThreeMaxN/\kThreeN{} layouts (uniform argmax rule: \kThreeRuleTrue{} losses; ties on
\kThreeTies/\kThreeN). With supports cyclically shifted by seven commands, Claude picked a max-shown stroke on
\kThreePlaceboMaxN/\kThreeN{} and lost \kThreeLossPlacebo{} ($p=\kThreePAp$ vs.\ direct; rule \kThreeRuleShifted; true
vs.\ shifted $p=\kThreeSPp$): its own physical judgement acts within the evidence, not against it. Information that
suffices for the world does not suffice for the action; the per-command dynamics must reach the commitment.

%% file: sections/04_theory.tex
\section{What Is a Late Look Worth, and What Buys It Back?}
\label{sec:theory}

When a reading arrives after the commitment, how much of what was attainable survives, and how does a larger budget
change that? We answer both exactly for a fixed menu, then build MuJoCo fixtures in which the answers can be checked.

\paragraph{The viability hypergraph and covering law.}
Fix a public history $h$ at decision $t$ with $N=\deadline-t$ commands left, posterior $\mu_h$, and support $\Omega_h$.
A \emph{blind $k$-prefix} $u$ is a sequence of $k$ commands without readings; its viability set is
$E_u=\{\world\in\Omega_h:\cert[t+k](F(x^{\world}_t,u))=1\}$. The alive worlds are $\Omega^{+}_h=E_{\varnothing}$ with
$\Pphys(h)=\mu_h(\Omega^{+}_h)$, and the success \emph{retained} when the world is revealed after $k$ blind commands is
\begin{equation}\label{eq:retained}
\W{k}=\max_{|u|=k}\,\mu_h(E_u).
\end{equation}
Here $\W{N}$ is the blind optimum $\Bblind$, and $\W{k}-\Bblind$ is the incremental value of information
\citep{howard1966voi}. The \emph{viability hypergraph} $H_k(h)$ has vertices $\Omega^{+}_h$ and one hyperedge $E_u$
per blind $k$-prefix, with integer cover number $\tau_k$ and fractional cover number $\tau^{*}_k$. The
\emph{information deadline} $D(h)=\max\{k:\tau_k=1\}$ is the longest blind prefix survived in every alive world.

\begin{theorem}[Covering law of delayed information]\label{thm:cover}
Assume S1--S4, $\Pphys(h)>0$ and $0\le k\le N$, and hold the hypergraph $H_k(h)$, its vertices and edges, fixed while
the prior $\mu$ ranges over distributions on its vertices $\Omega^{+}_h$.
\textbf{(i)}~\emph{Worst-prior retention.} For every such prior $\W{k}\ge\Pphys/\tau^{*}_k$, and
\begin{equation}\label{eq:cover}
\inf_{\mu}\;\frac{\W{k}}{\Pphys}\;=\;\frac{1}{\tau^{*}_k},
\end{equation}
attained by a prior that may give zero mass to some vertices (the covers stay those of $H_k(h)$).
\textbf{(ii)}~\emph{Deadline.} Under a prior with full support on $\Omega^{+}_h$, $\W{k}=\Pphys$ iff $\tau_k=1$ iff
$k\le D(h)$.
\textbf{(iii)}~\emph{Minimum early bits.} A reading with at most $c$ values delivered before the prefix, followed by
world revelation after it, makes the delay free under a full-support prior iff $c\ge\tau_k$; hence
$b_{\min}(k)=\lceil\log_2\tau_k\rceil$ bits (one shot, zero error).
\end{theorem}

\noindent\emph{Proof idea.} Give each prefix $u$ the weight $y_u$ of an optimal fractional cover, $\sum_u y_u=\tau^{*}_k$.
Every alive world lies in edges of total weight at least one, so $\sum_u y_u\,\mu(E_u)\ge\mu(\Omega^{+}_h)=\Pphys$ and the
heaviest edge carries at least $\Pphys/\tau^{*}_k$. By LP duality an optimal fractional packing $x$ of the worlds has
total mass $\tau^{*}_k$ and at most one in every edge; the prior $x/\tau^{*}_k$ leaves every edge at most $1/\tau^{*}_k$.
For (iii), a $c$-valued reading splits the worlds into $c$ cells, each followed by one prefix, so full retention needs a
cover by $c$ edges; labelling the edges of a minimum cover suffices (\cref{app:proof-cover}, where the monotonicity of
$\tau^{*}_k$ in $k$ is also proved).

\begin{corollary}[Integral--fractional cover separation]\label{cor:cover-sep}
For every $m\ge4$, two viability hypergraphs at identical public history can match in world count $m$, integer cover
$\tau_1$, maximum edge size $\max_a|E_a|$, uniform delayed retention $\W{1}^{\mathrm{unif}}/\Pphys$, and ideal early
bits $\lceil\log_2\tau_1\rceil$, yet strictly separate in fractional cover $\tau^{*}_1$, worst-prior infimum
$1/\tau^{*}_1$, and non-uniform retention $\W{1}(\mu)/\Pphys$.
\end{corollary}

\begin{figure*}[t]
  \centering
  \paperfig[width=\textwidth]{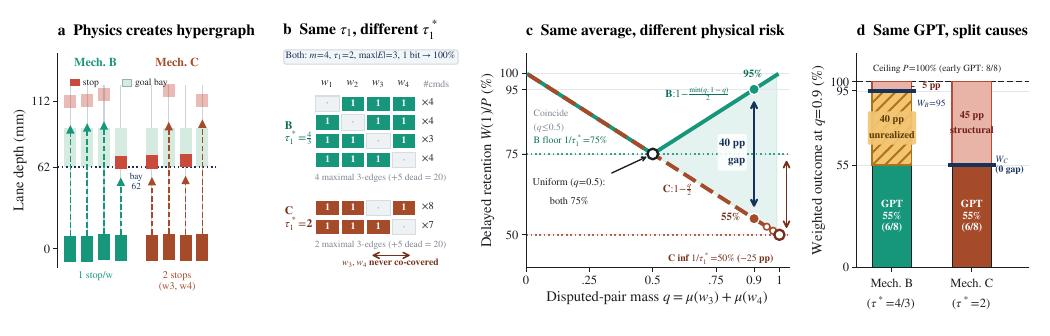}
  \caption{\textbf{Identical average retention conceals different physical limits; identical agent performance conceals
  opposite bottlenecks} (four-world Panda fixtures, \mwFormalLayouts{} formal layouts\Oracle, \mwGptCalls{} real GPT-6.2
  calls\real).
  \textbf{(a)}~MuJoCo 4-lane cutaways (World~3 of B-F1, C-F1): 1 stop/world in B vs.\ 2 complementary stops in $w_3,w_4$
  of C; arrows show measured 2-stroke puck travel toward the 62\,mm bay.
  \textbf{(b)}~De-duplicated maximal hyperedges with action multiplicities (full $20\times4$ matrices in
  \cref{app:multiworld-bc}): identical $m=4,\tau_1=2,\max|E|=3$, and ideal 1-bit reveal, yet $\tau^{*}_1=4/3$ vs.\ $2$.
  \textbf{(c)}~Exact analytical prior response of the audited matrices along
  $\mu(q)=(\tfrac{1-q}{2},\tfrac{1-q}{2},\tfrac{q}{2},\tfrac{q}{2})$: identical for $q\le0.5$ (\mwUnifPct\%), then
  \mwSkewGapPp\pp{} apart at $q=0.9$ (\mwBSkewPct\% vs.\ \mwCSkewPct\%) and \mwWorstGapPp\pp{} at the worst-prior floor
  (\mwBWorstPct\% vs.\ full-support infimum \mwCWorstPct\%, open circle; small circles: smoothed priors).
  \textbf{(d)}~At $q=0.9$, real GPT-6.2 wins \mwGptEarlyWins/\mwGptEarlyN{} early and scores \mwGptLatePct\%
  (\mwGptLateWins/\mwGptLateN) late on both B and C, decomposing via $P-V^\pi=[P-\W{1}]+[\W{1}-V^\pi]$ into
  \mwBStructPp\pp{} structural + \mwBOppPp\pp{} unrealized opportunity (B) vs.\ \mwCStructPp\pp{} + \mwCOppPp\pp{} (C).}
  \label{fig:cover-sep}
\end{figure*}

\noindent \emph{Reading the law.} Three quantities differ. $1/\tau^{*}_k$ is a property of the hypergraph: the
retention guaranteed under every prior, reached only by an adversarial one. $\W{k}$ under the actual prior is what a
controller that learns the world after $k$ strokes can still achieve. $\W{k}-\Bblind$ is the value of that reading
over blind play. The bound and its tightness are fractional-cover LP duality \citep{lovasz1975covers,yao1977probabilistic},
and (iii) is the combinatorial counterpart of precommitment information in KL \citep{saligrama2026commit}
(\cref{app:proof-cover}); new are the budgeted viability hypergraph, the exact reduction of delayed retention to
$(\tau^{*}_k,\tau_k)$, and its physical tests. On two-world held-out insertion layouts ($\tau_1=2$), best public play falls from
\nTimingInsEarly/\mxTimingWorlds{} to \nTimingInsLate/\mxTimingWorlds{} when the reading moves after the first stroke;
hinge ($\tau_1=1$) loses nothing\Oracle{} (\cref{fig:timing}).

\begin{figure*}[t]
  \centering
  \paperfig[width=\textwidth]{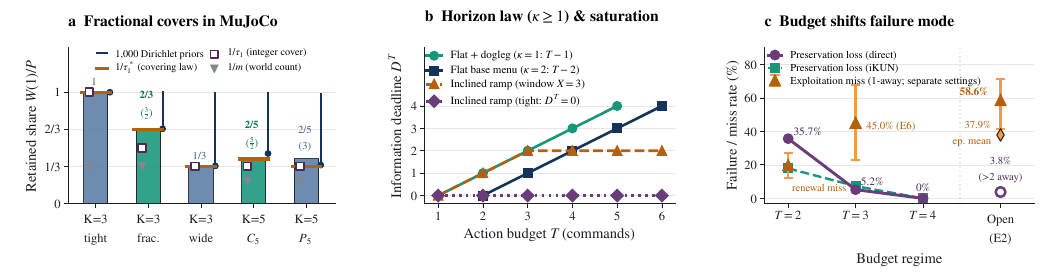}
  \caption{\textbf{Independent radial fractional covers, non-zero contingency depth, and the budget regime shift.}
  \textbf{(a)}~Exp.~A (MuJoCo radial hubs, unseen seeds, identical $h_0$\Oracle): five realized hypergraph classes
  ($K=3$ tight $10/12$, frac.\ $12/12$, wide $11/12$; $K=5$ $C_5$ $1/6$, $P_5$ $5/6$); 1,000 Dirichlet priors (whiskers)
  all $\ge 1/\tau^{*}_1$.
  \textbf{(b)}~Exp.~B (MuJoCo recessed-pit, \expBSeeds{} unseen seeds\Oracle): $D^T=T-\kappa$ for $\kappa\in\{2,1\}$ vs.\
  inclined-ramp saturation without neutrality.
  \textbf{(c)}~Exp.~C (real/replay/oracle\real\CF\Oracle): direct preservation loss drops
  \eOneDeadPctTwo\%$\to$\eOneDeadPctFour\% ($T=2\to4$), in replay; exploitation misses (triangles) come from three separate settings, the $T=2$ renewal, E6 and E2, and are not
  joined (95\% intervals).}
  \label{fig:physval}
\end{figure*}

\paragraph{Physical cover separation: equal averages, different limits.}
Two worlds force $\tau^{*}_1=\tau_1\in\{1,2\}$, so a common-command check would seem to suffice. Four-world MuJoCo
Panda fixtures show it does not (\cref{fig:cover-sep}; \cref{app:multiworld-bc}). Four guided pucks share a
20-command menu and hidden stops are revealed after the first stroke. In Mechanism~B each world blocks one distinct
lane, so all four three-world sets are maximal hyperedges; in Mechanism~C worlds $w_1,w_2$ are clear and $w_3,w_4$
block complementary lane pairs, leaving only $\{w_1,w_2,w_3\}$ and $\{w_1,w_2,w_4\}$. Both have $m=4$ worlds, $\tau_1=2$,
largest edge 3, uniform retention \mwUnifPct\%, and full retention under one ideal early bit; yet $\tau^{*}_1=4/3$
in B and $2$ in C. All \mwFormalLayouts{} formal layouts reproduce their pre-frozen $20\times4$ matrices exactly, as do
two perturbed layouts\Oracle. Along priors $\mu(q)=(\tfrac{1-q}{2},\tfrac{1-q}{2},\tfrac{q}{2},\tfrac{q}{2})$ the
audited matrices give $W_B/P=1-\min(q,1-q)/2$ and $W_C/P=1-q/2$: equal for $q\le0.5$, \mwSkewGapPp\pp{} apart at
$q=0.9$ (\mwBSkewPct\% vs.\ \mwCSkewPct\%), and \mwBWorstPct\% vs.\ \mwCWorstPct\% at the worst prior, the latter an
infimum. Radial-hub fixtures in a second geometry realise $\tau^{*}_1=3/2$ ($K_3$) on \expAKThreeFracOk/\expASeedsKThree{}
unseen seeds and $5/2$ ($C_5$) on \expAKFiveFracOk/\expASeedsKFive{} (hub rotation turns the others into $P_5$,
$\tau^{*}_1=3$), and \expAPriorViols{} of \expAPriorsTotal{} random priors violate \cref{eq:cover}\Oracle{}
(\cref{fig:physval}a).

\paragraph{Equal agent success, opposite bottlenecks.}
In \mwGptCalls{} closed-loop \texttt{gpt-6.2-sol} calls on two formal layouts per mechanism, GPT wins every episode with
the early reveal (\mwGptEarlyWins/\mwGptEarlyN) and \mwGptLateWins/\mwGptLateN{} with the late one, a weighted
\mwGptLatePct\% at $q=0.9$ on both mechanisms\real; every failure lost reachability at the blind first stroke. The
decomposition $P-V^\pi=[P-\W{1}]+[\W{1}-V^\pi]$ separates what the commitment cost from what the agent left unused: B
splits into \mwBStructPp\pp{} structural loss and \mwBOppPp\pp{} unrealised opportunity, C into \mwCStructPp\pp{} and
\mwCOppPp\pp. In C, GPT already attains the delayed physical optimum; better reasoning cannot pass \mwCSkewPct\% without
earlier sensing or a richer menu. The \mwSkewGapPp\pp{} gap between B and C is a property of the physical optima, not a
measured difference between GPT runs, and two layouts per mechanism test structural reproduction, not generalisation.

\paragraph{Horizon law and contingency depth.}
Write $W^{T}$, $D^{T}$ under budget $T$. For a blind prefix $u$ of any length, let $c_{\world}(u)\le\infty$ be the least
number of further commands reaching the goal in world $\world$ (the \emph{recovery horizon}). The \emph{tail profile}
$\omega_j(h)=\max_u\mu_h\{\world:c_{\world}(u)\le j\}$ is attained by a shortest prefix of length $\ell_j$;
$\omega_\infty(h)$ is the mass of worlds reachable under some budget, $J=\max_{\world\in\Omega^\infty}c_{\world}(\varnothing)$,
and the \emph{contingency depth} $\kappa(h)=\min\{j:\omega_j=\omega_\infty\}$ counts the final commands that must be
chosen with the world known. A command is \emph{neutral} at $h$ if prefixing it to any winning sequence preserves
legality and success.

\begin{theorem}[Horizon law]\label{thm:horizon}
Assume S1--S4 and $\omega_\infty(h)>0$, and let $T_1(h)=t+\max_{0\le j\le J}(j+\ell_j)$.
\textbf{(i)}~\emph{Information deadline.} If a neutral command exists at $h$, then for every $T\ge T_1(h)$
\begin{equation}\label{eq:horizon}
D^{T}(h)=T-t-\kappa(h):
\end{equation}
each added command moves the deadline by one, and a revealing reading is free iff at least $\kappa(h)$ commands follow it.
\textbf{(ii)}~\emph{Without a neutral command} the shift can fail: $D^{T}=0$ for every $T>t$ is possible with $\kappa=1$.
\end{theorem}

\noindent\emph{Proof idea.} A neutral command pads any plan: prefixing it to a winning sequence keeps it winning, so a
strategy with budget $T$ and reading after $k$ strokes lifts to budget $T+1$ with the reading after $k+1$, and
$W^{T+1}(k+1)\ge W^{T}(k)$. Padding a shortest prefix that attains $\omega_j$ gives $W^{T}(N-j)=\omega_j$ whenever
$N-j\ge\ell_j$, which holds for every $j$ once $T\ge T_1$; a reading after $N-j$ strokes is then free iff
$\omega_j=\omega_\infty$, i.e.\ $j\ge\kappa$, so $D^{T}=N-\kappa$ (\cref{app:proof-horizon}, which also characterises $\kappa=0$ as conformant solvability). Below $T_1$ the
deadline can move by more than one command per added command, and (ii) is an existence statement, not a property of
every system without a neutral command. A hold is neutral only if it leaves the physical state and the conditions of
later execution unchanged; on a tilted ramp gravity makes it drift.
\emph{Lineage and physical test (Experiment~B).} Conformant planning is $\kappa=0$
\citep{hoffmann2006conformant}; new are the tail profile, contingency depth, exact shift for $T\ge T_1$, and neutrality
boundary (\cref{app:proof-horizon}). Under latched success (S1), $\kappa\ge1$ requires physical dead ends—else blind
play solves worlds sequentially (why every original four-task layout has $\kappa=0$). In a MuJoCo Panda recessed-pit
insertion task where entering the wrong lane drops the puck into an inescapable gravity pit (\cref{app:exp-b}), across
\expBSeeds{} unseen seeds (\cref{fig:physval}b): (1)~flat deck, neutral \texttt{HOLD}, two-stroke entry gives $\kappa=2$
and $D^T=T-2$ for $T=2\dots6$ (\expBFlatBaseOk/\expBSeeds); (2)~adding compound doglegs lowers $\kappa:2\to1$ and
$D^T=T-1$ (\expBFlatDogOk/\expBSeeds); (3)~tilting the staging ramp removes neutrality via gravity drift, saturating
$D^T=0$ on the tight ramp (\expBRampTightOk/\expBSeeds, verifying (iv)) and $D^T\le\expBRampWinMax$ on a longer ramp
(\expBRampWinOk/\expBSeeds) for all $T\le6$.

\paragraph{Discovery IV: extra resources shift failure from preservation to exploitation (Experiment~C).}
On the \mxNativeLayouts{} native formal layouts, enumerated beyond $T=2$, the direct RUAs' first strokes lose the goal
in \eOneDeadPctTwo\% of cases at $T=2$, \eOneDeadPctThree\% at $T=3$ and \eOneDeadPctFour\% at $T=4$
(\cref{fig:physval}c; ERA replay of the recorded first commands\CF\Oracle): every losing native first stroke recovers
with one or two extra commands or a \mxDenseMenu-command menu (\capp{tab:c-budget}). Priced in commands, the gate is
worth less than one: the $T=2$ gate keeps \eOneBtwo{} of \eOneN{} goals, direct first strokes with one extra command
keep \eOneAthree.

Relaxing preservation exposes \emph{exploitation}. Given one extra decision on \kSixUnits{} failed Claude states
certified one step from the goal (E6), Claude won \kSixWins{} of \kSixUnits{} (95\% CI \kSixCiLo--\kSixCiHi\%; chance
\kSixChance\real; \cref{fig:claude}b). Without a budget (E2, 16 layouts, 32 episodes capped at six calls;
\cref{app:new-e2}), \kTwoAllDecisionsLive{} of \kTwoAllDecisions{} decisions began within two commands of the goal,
yet Claude missed \kTwoAllMissOne{} of \kTwoAllOne{} one-away goals (layout-cluster 95\% CI [\eTwoMissCi]\%\real\Oracle);
\eTwoFailedStuck{} of \eTwoFailedEps{} failed episodes stalled one command away. Starting from the gate's first command did not significantly change
open-ended success (held-out \kTwoHSuccG{} vs.\ \kTwoHSuccD{} of \kTwoN, $p=\kTwoHP$). Tight budgets are limited by
preservation, loose ones by exploitation.

%% file: sections/05_preserve.tex
\section{Preserving Reachability, and Its Price}
\label{sec:ikun}

\paragraph{When is preserving reachability optimal?}
Let the \emph{hindsight bias} of command $a$ at history $h$ be $\beta_t(h,a)=\E[\Pphys_{t+1}-\Vstar_{t+1}\mid h,a]\ge0$,
the fraction of kept reachability that future readings fail to convert. By the tower property,
\begin{equation}\label{eq:tower}
Q^{*}_t(h,a)=q_t(h,a)-\beta_t(h,a),
\end{equation}
with $\beta_{\deadline-1}\equiv0$ at the terminal decision. Since $Q^{*}_t\le q_t$, a preserving command
($a\in\arg\max q_t$) with $\beta_t(h,a)=0$ is optimal. The converse does not hold: preservation can also be optimal
with positive bias when the bias does not favour another command, and a command with zero bias need not preserve.

\begin{theorem}[Reachability preservation]\label{thm:preserve}
Assume S1--S4 and $\Pphys_t(h)>0$.
\textbf{(i)}~$\Vstar_t(h)=\Pphys_t(h)$ iff $h$ is \emph{certified}: some command keeps every alive world reachable and
leads almost surely to certified histories until $\deadline$; certification depends on the support $\Omega_h$ alone.
\textbf{(ii)}~If no reading arrives during the next $\ell$ commands and every history after them is certified, then
$\Vstar_t(h)=\Wt{\ell}$, attained by any blind $\ell$-prefix of maximal coverage.
\textbf{(iii)}~Outside (i)--(ii), preserving policies can be suboptimal by a constant factor, and pure preservation
is not monotone in information: a finer pre-commitment reading can lower every preserving policy while $\Vstar$ is
unchanged \citep{blackwell1953} (three constructions in \cref{app:proof-preserve}).
\end{theorem}

\noindent \emph{Physical meaning.} Under certified continuation, (ii) gives a model-agnostic principle: maximise the
mass of alive worlds kept reachable until the next reading. Part (iii) is where preservation and exploitation part:
keeping three worlds alive with no reading to separate them can win $\tfrac13$, while giving one up to probe wins
$\tfrac23$. Here $q_t$ is hindsight value
\citep{chong2000hindsight,yoon2008hindsight} and (i) is budgeted contingent planning
\citep{bonet2000belief,hoffmann2005contingent}; new are the support-only certificate, until-next-reading clause, and
failure constants. Every recorded formal history lies in (i).

\paragraph{\iKUN: a shadow-based approximation.}
Motivated by \cref{thm:preserve}, \iKUN{} (\emph{Intervene to Keep goals reachable Until the Next observation}) guards
stroke~1 while leaving every later decision to the RUA. Using $n$ nearest development \emph{shadows} in $h_0$
($n=\mxShadowsNative$ native, $\mxShadowsPublic$ public; \rxBankCpuMin{} CPU min once), let $u_j(a)\in\{0,1\}$ indicate
whether $a$ followed by frozen renewal wins on shadow $j$, with support $N(a)=\sum_j u_j(a)$ (approximating $Q^{*}_0$
rather than $q_0$; \cref{app:theory-gate}). \iKUN{} overrides proposal $p$ iff $\max_a N(a)-N(p)\ge2$ with
$\arg\max_a N(a)$—matching the frozen leave-one-out rule on \thIIRuleMatchValue/\thIIRuleDecisions{} decisions
(\cref{prop:nettwo}) in \msIkun\,ms CPU and zero model calls. If the test layout is exchangeable with its
shadows, the gate's harm probability is bounded for every $n\ge2$ (\cref{thm:shadow}); a distribution-free guarantee
of loss at most the lookahead planner's recorded \thIIPlannerFSeventyTwo{} would need at least \mxShadowsNeeded{}
shadows (\cref{prop:floor}), more than the banks hold, so deployment harm is bounded by exact replay instead
(\cref{prop:c-replay}).

\begin{figure*}[t]
  \centering
  \paperfig[width=\textwidth]{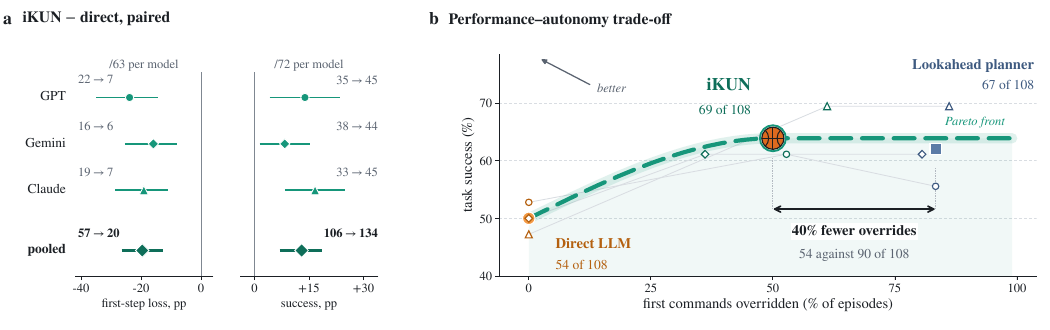}
  \caption{\textbf{\iKUN{} cuts first-step loss from \nPooledLossA{} to \nPooledLossB{} of \dPooledViable{} reachable
  decisions; on \mxBCn{} three-branch episodes it succeeds on \mxBCsuccB{} against \mxBCsuccC{} for a lookahead planner,
  with \mxBCfewerPct\% fewer overrides.}
  \textbf{(a)}~\iKUN{} minus direct, paired, per RUA and pooled (95\% bootstrap intervals)\real\Oracle.
  \textbf{(b)}~Task success against first commands overridden on the \dCLayouts{} layouts with all three branches
  (\mxBCn{} episodes; small markers: one RUA each; dashed: Pareto front)\real. Frontier and override classes:
  \cref{fig:ikun-acct}.}
  \label{fig:ikun}
\end{figure*}

\paragraph{Discovery V: preserving reachability shifts failures from preservation to exploitation.}
Three RUAs ran via vendor CLIs (\texttt{high} effort, no tools): \gptmodel, \geminimodel, and \claudemodel{}
(\cref{app:config}). Branch~A runs both RUA commands; B gates stroke~1 via \iKUN; C (\dCLayouts{} layouts) replaces it
with shadow lookahead; the RUA renews in every branch. Paired inference uses stratified bootstrap (\capp{app:c-stats}):
GPT/Gemini were pre-specified, Claude replicates under the same freeze, and all else is post hoc. First-step loss drops
from \nPooledLossA{} to \nPooledLossB{} of \dPooledViable{} reachable decisions\real\Oracle{} ($-19.6\pp$), raising
pooled success by \ppSuccDiffPooled\pp{} (\rxLvlBonfNominal\% CI \cibSuccDiffPooled; \rxSuccLayoutsUp{} layouts up vs.\
\rxSuccLayoutsDown{} down, sign-flip $p$\,\rxSuccFlipP\real). Per model, success moves from \nSuccAGpt, \nSuccAGemini,
\nSuccAClaude{} to \nSuccBGpt, \nSuccBGemini, \nSuccBClaude{} of \dLayouts{} (Holm $p=\rxHolmGpt$, $\rxGemHolmP$,
$\rxHolmClaude$; Gemini exact $p=\rxGemP$\real). Preserving reachability hands the baton to exploitation:
\nRescueConvPooled/\mxPooledRescued{} rescued episodes succeed (71.8\%), while renewal misses rise from \nHazardAPooled{}
to \nHazardBPooled{} at unchanged conditional hazard (\pctHazardAPooled\% vs.\ \pctHazardBPooled\%\real\Oracle)—flipping
the failure majority from preservation (68.7\% direct) to exploitation (63.6\% gated). Failure boundaries: on the hard
stratum (\mxHardViable{} reachable), losses are \mxHardDirect{} direct vs.\ \mxHardIkun{} gated, and
of \mxFired{} overrides among \dPooledLayoutModels{} recorded first decisions, \mxPooledHarmed{} replaced a live
proposal by a dead one\real\Oracle{} (\capp{tab:c-failures}).

Every override falls in one class: it rescues a dead proposal, harms a live one, or is needless (live for live),
futile (dead for dead) or idle (on an unreachable layout). An exact \emph{intervention--loss accounting}
(\cref{prop:accounting}) then gives first-step loss $=\Lzero-\mathrm{rescued}+\mathrm{harmed}$ for $\Lzero$ dead
proposals, and prices the \emph{override excess} of a gate over a privileged one at equal loss as
$\mathrm{needless}+\mathrm{futile}+\mathrm{idle}+2\cdot\mathrm{harmed}$.

\paragraph{Discovery VI: the price of autonomy.}
Beyond a privileged gate at equal loss, \iKUN{} spends \mxPriceGpt, \mxPriceGemini{} and \mxPriceClaude{} excess
overrides\real\Oracle\posthoc{} (\cref{fig:ikun-acct}). On \dCLayouts{} layouts with all three branches, direct wins
\mxBCsuccA{}, \iKUN{} \mxBCsuccB{} and a shadow lookahead planner \mxBCsuccC{} of \mxBCn{} episodes ($p=\ryThreePThreeP$;
no equivalence claimed), \iKUN{} with \mxBCfewerPct\% fewer overrides (\mxBCoverB{} vs.\ \mxBCoverC;
\cref{fig:ikun}b). Successes per
model call rise from \ryTpPerCallA{} to \ryTpPerCallB{} (+\ryTpCallPct\% \ryTpCallPctCi\real). Frozen for $T=2$, the
gate loses \ryDepGatedLossThree/\ryDepRootsThree{} at $T=3$ against \ryDepLossThree/\ryDepRootsThree{} direct\CF: a
gate must match the budget it was built for.

%% file: sections/06_related.tex
\section{Related Work}
\label{sec:related}

\paragraph{Robot-Use Agents.}
General-purpose models in an observe--reason--act loop were termed Robot-Use Agents \citep{isola2026rua}. Recent work
trains native RUAs via RL \citep{pear2026,neso2026}, accelerates inference \citep{fastrua2026,turborua2026,pyruacoder2026},
builds harnesses \citep{justrua2026,ruibench2026,emboharness2026,forceharness2026}, and benchmarks frontier models
\citep{robotworld2026,robocoliseum2026,llmlibero2026}; surveys flag anticipation and limited reversibility as open
\citep{papav2026}. We formalise commitment--reachability for tool-free RUAs \citep{turborua2026,motormind2026}, certify
reachability after every stroke, and prove and test the laws governing delayed looks and budgets.

\paragraph{Reachability, commitment, and delayed information.}
Dead-end MDPs \citep{kolobov2012deadends,steinmetz2016goalprob,moldovan2012safe}, viability theory
\citep{aubin1991viability}, and replanning limits \citep{little2007replanning} study survival; information economics
studies perfect-information bounds \citep{howard1966voi} and irreversibility
\citep{arrow1974irreversibility,henry1974irreversibility,kirk2026irreversible}. \citet{saligrama2026commit} bounds
precommitment information in KL divergence; our covering law gives exact combinatorial bounds ($\tau^{*}_k,\tau_k$) via
fractional-cover duality \citep{lovasz1975covers,yao1977probabilistic}, extending delayed-observation MDPs
\citep{katsikopoulos2003delays,walsh2009delay}, conformant planning \citep{kushmerick1995buridan}, and adaptivity gaps
\citep{dean2008adaptivity} to the full delay curve, deadline, contingency depth, and horizon shift.

\paragraph{Shields, monitors, and gates.}
Safety shields \citep{alshiekh2018shielding,jansen2020probshields,hsu2024safetyfilter}, KnowNo \citep{ren2023knowno},
Neyman--Pearson tool blocking \citep{ray2026enforced}, irreversible action-chunk monitors
\citep{liu2026checkvla,jiang2026gatearena}, and checkpoint-restoration monitors \citep{ahmedt2026rescue} target safety
or blocking. Ours targets goal reachability, replaces rather than blocks, separates preservation from exploitation, and
accounts for every override.

%% file: sections/07_conclusion.tex
\section{Discussion and Conclusion}
\label{sec:conclusion}

A physical commitment does not merely advance state; it restructures what future intelligence can still accomplish.
Framing this as the \emph{commitment--reachability problem} reveals a division of labour that does not depend on the
model: \emph{reachability preservation} keeps winning continuations alive through delayed looks and tight
budgets, while \emph{reachability exploitation} executes a winning stroke once reachability is in hand.

Stronger perception, reasoning, and physics priors will cut choice error $\delta_t$ and exploitation misses—closing the
\mwBOppPp\pp{} unrealized opportunity in Mechanism~B. Yet under any fixed action interface and budget, downstream
intelligence cannot exceed limits set before observation: the reachability $q_t(h,a)$ a commitment leaves, the
delayed-observation optimum $\W{k}$ (in Mechanism~C, \mwCSkewPct\% at $q=0.9$, whereas its worst-prior retention floor
$1/\tau^{*}_1$ is \mwCWorstPct\%), and the deadline $D^T=T-t-\kappa$.
Conversely, preserving reachability alone does not yield success: an agent that keeps the future open can still stall
one stroke from the goal. Advancing RUAs requires both halves together: sensing schedules and interfaces designed to
minimise $\tau^{*}_k$ and $\kappa$, paired with grounded policies that cash surviving reachability.

\paragraph{Scope and next tests.}
All experiments are deterministic MuJoCo simulations with discrete parameterised menus and text readings, not hardware,
vision or continuous control. Claude probes cover \kThreeLayouts, \kSixUnits{} and 16 layouts; budgets $T>2$ cover the
36 native layouts; the four-world, radial-hub and recessed-pit fixtures test structural reproduction of the laws on
few layouts, not generalisation. Next: continuous vision-action menus and hardware certificates.

%% file: appendix/appendix_condensed.tex
\section{Delayed information, deadlines and preservation}
\label{app:theory}

\emph{How much reachability does a late reading recover, how does the budget move the answer, and what should the
controller do until the reading arrives?} Assumptions S1--S4, the certificate $R_t$ and the values $P$, $V^*$, $V^\pi$, $q$, $W(k)$, $B$ are those of
\cref{sec:setting}.

\paragraph{Notation.}
Fix a public history $h$ at decision $t$ with posterior $\mu_h$ of support $\Omega_h$ and $N=T-t$ commands left. A
\emph{blind $k$-prefix} $u$ is a sequence of $k$ commands issued without readings; by S2 its legality depends on $h$
and $u$ alone. Its viability set is $E_u=\{w\in\Omega_h:R_{t+k}(F(x^w_t,u))=1\}$; $\Omega^+_h=E_\varnothing$ holds the
$m_+$ \emph{alive} worlds, so $P=\mu_h(\Omega^+_h)$, $W(k)=\max_{|u|=k}\mu_h(E_u)$ and $B=W(N)$. \emph{Tree
property:} $E_{ua}\subseteq E_u=\bigcup_aE_{ua}$ for $|u|<N$, because a suffix $s$ that wins after $ua$ gives the
suffix $(a,s)$ after $u$, and $R=\max\{d,\max_aR\circ F\}$ returns a command that keeps $R=1$ (every command, in a
latched state). The \emph{viability hypergraph} $\mathcal H_k(h)$ has the vertices $\Omega^+_h$ and the hyperedges
$E_u$, $|u|=k$; $\tau_k$ is its cover number and
$\tau^*_k=\min\{\sum_ux_u:\ x\ge0,\ \sum_{u:w\in E_u}x_u\ge1\ \forall w\in\Omega^+_h\}$ its fractional cover number.
The \emph{information deadline} is $D(h)=\max\{k\le N:\tau_k=1\}$, and a command $a$ is \emph{jointly live} if
$E_a=\Omega^+_h$. Recorded tables (two worlds per layout, uniform prior; quantities computed from a layout's own win
table carry \Oracle): the \dLayouts{} formal layouts, the timing catalogue (\thIHLayouts{} layouts) and the depth
panel (\thIHorDepthLayouts{} layouts with complete command trees).

\paragraph{Certificates and the first-loss decomposition.}
\begin{proposition}[\Cref{prop:certificates} of the main text: certificates]\label{app:proof-certificates}
Assume S1--S4; $f_{t+1}=\Pr_\pi(R_t=1,R_{t+1}=0)$ is the first-loss mass of a public policy $\pi$ at decision $t$.
\textbf{(i)}~\emph{Consumption.} $R_{t+1}(F_t(x,a))\le R_t(x)$ for every state and command; hence
$f_{t+1}=\E_\pi[R_t-R_{t+1}]$.
\textbf{(ii)}~\emph{Ceilings.} $P\ge V^*\ge V^\pi$ and $V^*\ge B$; after command $a$ at $h$ no policy, with any later
information, exceeds $q_t(h,a)$; and $V^\pi=\Pr_\pi(R_0=1)-\sum_{t\ge1}f_t$.
\textbf{(iii)}~\emph{First loss and preservation--exploitation split.} $W_t(1;h)=\max_aq_t(h,a)$, and with $\iota_t=P_t-W_t(1)\ge0$ and
$\delta_t(h,a)=W_t(1;h)-q_t(h,a)\ge0$,
$f_{t+1}=\E_\pi[\iota_t(H_t)]+\E_\pi[\delta_t(H_t,A_t)]$; hence
$P-V^\pi=\sum_t\E_\pi[\iota_t+\delta_t]=\E_\pi[R_0-R_{T-1}]+\E_\pi[R_{T-1}-R_T]$.
\end{proposition}
\begin{proof}
(i)~If a suffix $s$ attains $d=1$ from $F_t(x,a)$, then $(a,s)$ attains it from $x$. Hence $R$ is non-increasing along
every trajectory, $\mathbf 1\{R_t=1,R_{t+1}=0\}=R_t-R_{t+1}$ pathwise, and expectations give the identity.
(ii)~A chooser that observes the state simulates every public policy and succeeds from a state only if $R=1$ there,
so $V^*\le P$; $\pi$ and every open-loop plan are public policies. Success latches $d$, so $R_T=1$ on a successful
trajectory and, by (i), $R_{t+1}=1$ after the command $a$. Later information leaves the law of the state after $a$
unchanged, so success has probability at most $\Pr(R_{t+1}(F_t(X_t,a))=1\mid h)=q_t(h,a)$. On $\{R_0=1\}$ a trajectory
succeeds or has exactly one $1\to0$ transition, which gives the last identity.
(iii)~A blind one-prefix is one command, so $W_t(1;h)=\max_aq_t(h,a)$, and $P_t\ge W_t(1)\ge q_t(h,a)$ by (i). The
command of a public policy is independent of $w$ given $H_t$, so $\E_\pi[R_{t+1}\mid H_t,A_t]=q_t(H_t,A_t)$ and
$\E_\pi[R_t\mid H_t]=P_t(H_t)$; by (i), $f_{t+1}=\E_\pi[P_t(H_t)]-\E_\pi[q_t(H_t,A_t)]$, and adding and subtracting
$\E_\pi[W_t(1;H_t)]$ gives the split. The sum over $t$ telescopes to $\E[R_0]-\E[R_T]=P-V^\pi$; splitting the same
telescoping sum at $T-1$ yields $L_{\mathrm{pres}}(\pi)+L_{\mathrm{expl}}(\pi)=\E_\pi[R_0-R_{T-1}]+\E_\pi[R_{T-1}-R_T]$.
Note that only $\iota_0(H_0)$ is determined by physics, menu, and budget alone; for $t\ge1$, $\E_\pi[\iota_t(H_t)]$ depends
on $\pi$ through the distribution of reached histories (e.g.\ \emph{C-probe} in \cref{app:proof-preserve}), and
$L_{\mathrm{pres}}$ and $L_{\mathrm{expl}}$ are coupled through the state distribution at $T-1$.
\end{proof}
\emph{Lineage and check.} (i): viability kernels \citep{aubin1991viability} and dead ends
\citep{kolobov2012deadends}; (iii): Lemma~1 of \citet{mercier2007anticipatory} for reachability. The identity of
(ii) closes on every recorded formal run \real\posthoc.

\paragraph{The covering law of delayed information.}
\begin{theorem}[\Cref{thm:cover} of the main text: covering law]\label{app:proof-cover}
Assume S1--S4, $P_t(h)>0$ and $0\le k\le N$; a superscript $\nu$ marks a prior $\nu$ on $\Omega_h$ in place of
$\mu_h$.
\textbf{(i)}~$W^\nu(k)\ge P^\nu/\tau^*_k$ for every $\nu$, and some prior on the alive worlds attains equality, with
$W^\nu(k)=1/\tau^*_k$.
\textbf{(ii)}~$1=\tau^*_0\le\dots\le\tau^*_N$, $\tau^*_{k+1}\le|\Menu|\,\tau^*_k$, the same for $\tau_k$, and
$W(k)=P$ iff $\tau_k=1$ iff $k\le D(h)$.
\textbf{(iii)}~Over all readings with at most $c$ values delivered before the prefix (noisy or not), with the world revealed
after it, the best attainable success is the maximum $c$-coverage
$W^{(c)}(k)=\max_{u_1,\dots,u_c}\mu_h(E_{u_1}\cup\dots\cup E_{u_c})$, attained by a noise-free reading; it equals $P$
iff $c\ge\tau_k$. Hence $\tau_k$ values, that is $\lceil\log_2\tau_k\rceil$ bits, from a suitably chosen reading
before the commitment are necessary and sufficient for a free delay.
\end{theorem}
\begin{proof}
(i)~Let $x$ be an optimal fractional cover. Hyperedges lie in $\Omega^+_h$ and every alive world is covered with
weight at least one, so
$P^\nu\le\sum_w\nu(w)\sum_{u:w\in E_u}x_u=\sum_ux_u\,\nu(E_u)\le\tau^*_k\max_u\nu(E_u)=\tau^*_kW^\nu(k)$.
The dual programme is $\max\{\sum_wy_w:\ y\ge0,\ \sum_{w\in E_u}y_w\le1\ \forall u\}$. Both programmes are feasible
($y=0$; weight one on every prefix, since each alive world has a live $k$-prefix by the tree property), so strong
duality gives a dual optimum $y^*$ of total $\tau^*_k$. Under $\nu^*=y^*/\tau^*_k$ every prefix has
$\nu^*(E_u)\le1/\tau^*_k$, so $W^{\nu^*}(k)\le1/\tau^*_k=P^{\nu^*}/\tau^*_k$.
(ii)~$\mathcal H_0$ has the single hyperedge $\Omega^+_h$. A fractional cover $x$ at depth $k+1$ gives the cover
$y_u=\sum_ax_{ua}$ at depth $k$ with the same total ($E_{ua}\subseteq E_u$), and a cover $x$ at depth $k<N$ gives
$x'_{ua}=x_u$ at depth $k+1$ with total at most $|\Menu|\sum_ux_u$ ($E_u=\bigcup_aE_{ua}$); both maps send integral
covers to integral covers. If $W(k)=P$, some $E_u$ carries the whole alive mass; alive worlds have positive mass, so
$E_u=\Omega^+_h$ and $\tau_k=1$. The converse is immediate, and $\tau_k=1$ iff $k\le D(h)$ because $\tau_k$ is
non-decreasing.
(iii)~A deterministic policy maps each value $z$ to a prefix $u_z$. World $w$ stays reachable with probability
$\Pr(w\in E_{u_Z}\mid w)\le\mathbf 1\{w\in\bigcup_zE_{u_z}\}$, so the policy keeps at most
$\mu_h(\bigcup_zE_{u_z})\le W^{(c)}(k)$, and the later revelation converts at most what was kept; a randomised policy
is a mixture. Conversely, for maximising $u_1,\dots,u_c$ the reading that sends $w$ to an index $i$ with
$w\in E_{u_i}$, followed by $u_i$, keeps $\mu_h(\bigcup_iE_{u_i})$, and the revealed world is then won (S1).
$W^{(c)}(k)=P$ iff $c$ prefixes cover $\Omega^+_h$, i.e.\ iff $c\ge\tau_k$; $b$ bits have $2^b$ values.
\end{proof}

\begin{corollary}[Two alive worlds]\label{app:proof-twoworlds}\label{cor:twoworlds}
Assume S1--S4 and $P_t(h)>0$. With two alive worlds of normalised masses $p\ge1-p$, $\tau^*_k=\tau_k\in\{1,2\}$ and
$W(k)/P\in\{1,p\}$: a delay of $k$ commitments costs nothing while $k\le D(h)$ and the lighter world afterwards.
\end{corollary}
\begin{proof}
Either one $k$-prefix keeps both worlds, and $\tau^*_k=\tau_k=1$, $W(k)=P$; or every hyperedge holds at most one
alive world, the two covering constraints involve disjoint variables, $\tau^*_k=\tau_k=2$ and $W(k)$ is the heavier
mass $pP$. By \cref{app:proof-cover}(ii) the first case is $k\le D(h)$.
\end{proof}
\emph{Lineage and check.} The bound and its attainment are fractional-cover duality in its game-value form
\citep[Sec.~1.4]{scheinerman1997fractional,lovasz1975covers,yao1977probabilistic}; the message count is the
definition of $\tau_k$ read as a number of messages. New are the viability hypergraph of conformant prefixes and the
reduction of the delay of a reading to its cover numbers. Note on worst-prior support: the dual optimum $\nu^*$ in (i)
is a probability measure on $\Omega^+_h$ that may place zero mass on non-binding alive worlds (e.g.\ an alive world
contained in every hyperedge), so strict inequality can hold under strictly positive priors when some alive world is
slack in all dual optima; adding dead worlds outside $\Omega^+_h$ scales $W^\nu(k)$ and $P^\nu$ equally and leaves
$W^\nu(k)/P^\nu\ge1/\tau^*_k$ invariant. Timing-catalogue insertion \Oracle{} has $P=\nTimingInsEarly$ of \thIHInsWorlds{} worlds, $\tau_1=2$ on \thIHInsTauOneTwo{} of
\thIHTaskLayouts{} layouts and $W(1)=\nTimingInsEarly-\thIHInsTauOneTwo=\nTimingInsLate$; on two-world layouts
$\tau^*_k=\tau_k$, whereas \cref{app:physval} physically realises strictly fractional covers ($\tau^*_1=3/2<\tau_1=2$
and $\tau^*_1=5/2<\tau_1=3$) in MuJoCo.

\emph{Retention is not incremental value.} $W(k)/P$ is the share of reachability that a reading delayed by $k$
commitments retains, $(W(k)-B)/(P-B)$ its share of the value of the reading over the best blind plan. The law bounds
the first by $1/\tau^*_k$ and not the second: with one winning plan per world and no shared $k$-prefix, $W(k)=B$
while $\tau^*_k=m_+$. On timing-catalogue insertion ($B=\thIHInsB$) a reading after the first commitment retains
\thIRetHPct\% of the reachability and \thIIncHNum{} of the \thIIncHDen{} worlds at stake (\thIIncHPct\%) \Oracle; on
the formal layouts ($P=\nLadderPublic$, $W(1)=B=\nLadderBlind$ of \dWorlds{} worlds) \thIRetFPct\% and
\thIIncFNum{} of \thIIncFDen{} \Oracle\posthoc.

\paragraph{The information deadline: menu, granularity and budget.}
Superscripts mark the budget. A first command $a_0$ is \emph{reachability-neutral} at $(h,T)$ if every plan $s$ that
wins a world under $T$ makes $a_0s$ win it under $T+1$; a world is \emph{revived} by a change if it is alive after
it and dead before.

\begin{proposition}[What moves the deadline]\label{app:proof-exchange}\label{prop:exchange}
Assume S1--S4.
\textbf{(a)}~If a reachability-neutral first command exists, $W^{T+1}(k+1)\ge W^{T}(k)$ for $0\le k\le N$, and
$D^{T+1}\ge D^{T}+1$ when no world is revived.
\textbf{(b)}~Enlarging the menus, with every old command kept, without reviving a world never lowers $D$, and moves $D=0$ to
$D\ge1$ iff the enlarged menu contains a jointly live command; such a command is an added one or an old one made
jointly live by an added continuation.
\textbf{(c)}~Merging $g$ consecutive decisions into one macro-command gives $D^{\rm macro}=\lfloor D/g\rfloor$.
\end{proposition}
\begin{proof}
(a)~If $w\in E^T_u$, some completion $v$ makes $uv$ win under $T$, so $a_0uv$ wins under $T+1$ and
$w\in E^{T+1}_{a_0u}$; hence $\mu_h(E^{T+1}_{a_0u})\ge\mu_h(E^T_u)$ for every $k$-prefix $u$. If $u$ of length $D^T$
covers $\Omega^{+,T}=\Omega^{+,T+1}$, then $a_0u$ covers it under $T+1$.
(b)~Old plans stay legal with the same transitions, so every old $E_u$ can grow and cannot shrink, and added prefixes
add hyperedges. On the unchanged vertex set covers stay covers, so $\tau_k$ does not rise and $D$ does not fall. By
\cref{app:proof-cover}(ii), $D\ge1$ iff $\tau_1=1$ iff some $E_a$ equals $\Omega^+_h$.
\emph{C-continuation} shows the second source: $T=2$, menu $\{a,b\}$, world~1 won by $(a,a)$ alone and world~2 by
$(b,b)$ alone, so $D=0$; adding a command $c$ with $(a,c)$ winning world~2 gives $E_a=\Omega^+_h$ and $D=1$ although
$E_c=\varnothing$.
(c)~A blind macro $j$-prefix is a blind $gj$-prefix, so $\tau^{\rm macro}_j=\tau_{gj}$, and
$\max\{j:\tau_{gj}=1\}=\lfloor D/g\rfloor$ because $\tau$ is non-decreasing.
\end{proof}
\emph{Check.} Of \thIContMoved{} synthetic enlargements that move the deadline, \thIContNoAdded{} have no added
jointly live command \theorygrade; on the recorded doubled menus all \thIContDenseAdded{} jointly live commands are
added ones \Oracle.

\paragraph{Tail profile and contingency depth.}
Let the menus be defined, non-empty and independent of the budget at every decision $s\ge t$. For a blind prefix
$u$ of any finite length and $w\in\Omega_h$ let $c_w(u)\in\{0,1,\dots,\infty\}$ be the least number of further
commands after which the latch is set in $w$ ($0$ if $u$ sets it, $\infty$ if no continuation does). Since success
is latched, $E^T_u=\{w:c_w(u)\le N-|u|\}$, hence
$W^T(N-j)=\max_{|u|=N-j}\mu_h\{w:c_w(u)\le j\}$ for $0\le j\le N$~($\ast$). The \emph{tail profile} is $\omega_j=\max_u\mu_h\{w:c_w(u)\le j\}$ over prefixes of every finite length (attained: $\mu_h$ takes finitely many
values). $\Omega^\infty=\{w:c_w(\varnothing)<\infty\}$ holds the worlds alive under some
budget, $\omega_\infty=\mu_h(\Omega^\infty)$ is assumed positive, and $J=\max_{w\in\Omega^\infty}c_w(\varnothing)$.
Since $c_w(u)<\infty$ implies $w\in\Omega^\infty$, $\omega_j\le\omega_\infty$, with equality for $j\ge J$
($u=\varnothing$). The \emph{contingency depth} is $\kappa=\min\{j:\omega_j=\omega_\infty\}\le J$, the number of
final commands that must be chosen with the world known. The \emph{lead} $\ell_j$ is the least length of a prefix
that attains $\omega_j$ ($\ell_j=0$ for $j\ge J$), and $T_1=t+\max_{0\le j\le J}(j+\ell_j)$. A command $a_0$ is
\emph{neutral} at $h$ if for every world and every finite sequence $s$ that sets the latch in it, $a_0s$ is legal
and sets the latch in it. A hold that leaves the physical state and the conditions of later execution unchanged is
neutral; a hold under which the state drifts, as on the tilted ramp of \cref{app:exp-b}, is not.

\begin{theorem}[\Cref{thm:horizon} of the main text, full statement: horizon law]\label{app:proof-horizon}
Assume S1--S4 and $\omega_\infty>0$. For every budget, $W^T(N-j)\le\omega_j$, and for $N\ge J$, $P^T=\omega_\infty$
and $D^T\le N-\kappa$. If a neutral command exists at $h$:
\textbf{(i)}~\emph{Exchange.} $W^{T+1}(k+1)\ge W^{T}(k)$ for $0\le k\le N$.
\textbf{(ii)}~\emph{Law.} $W^T(N-j)=\omega_j$ iff $N-j\ge\ell_j$. Hence for every $T\ge T_1$ the curve read from the deadline
is the tail profile, $P^T=\omega_\infty$ and $D^T=N-\kappa$: each added command moves the deadline by exactly one,
and a reading that reveals the world is free iff at least $\kappa$ commands follow it. For $N\ge J$,
$N-D^T$ is non-increasing in $T$.
\textbf{(iii)}~\emph{Conformant case} (no neutral command needed). $\kappa=0$ iff one blind sequence sets the latch in every world of $\Omega^\infty$;
then $B^T=P^T=\omega_\infty$ for $N\ge\ell_0$, and no reading is needed.
\textbf{(iv)}~\emph{Necessity.} Without a neutral command, $D^T=0$ at every $T>t$ is possible with $\kappa=1$.
\end{theorem}
\begin{proof}
\emph{Ceiling.} The maximum in ($\ast$) runs over a subset of the prefixes that define $\omega_j$. For
$N\ge J$, ($\ast$) with $j=N$ gives $P^T=\mu_h\{c_w(\varnothing)\le N\}=\omega_\infty$; if $W^T(N-j)=P^T$
then $\omega_j\ge\omega_\infty$, so $j\ge\kappa$, and $D^T=\max\{N-j:W^T(N-j)=P^T\}\le N-\kappa$.
\emph{Padding.} Let $S_j(u)=\{w:c_w(u)\le j\}\neq\varnothing$ and $w\in S_j(u)$ with a shortest completion $v$.
Neutrality applied to $s=uv$ makes $a_0uv$ legal and latch-setting, so $a_0u$ is legal and $c_w(a_0u)\le|v|$: a
neutral command in front keeps the prefix legal and $S_j(a_0u)\supseteq S_j(u)$.
(i)~Let $u$ attain $W^T(k)=\mu_h(S_{N-k}(u))$; if this is $0$ there is nothing to prove, otherwise $a_0u$ is a
$(k+1)$-prefix with $\mu_h(S_{N-k}(a_0u))\ge W^T(k)$, and $N-k$ commands follow it under $T+1$.
(ii)~$\omega_0>0$, since a sequence that sets the latch of a world of $\Omega^\infty$ is a prefix with $c_w=0$. Let
$u_j$ of length $\ell_j$ attain $\omega_j$. If $N-j\ge\ell_j$, padding $u_j$ in front with $N-j-\ell_j$ neutral
commands gives an $(N-j)$-prefix of mass at least $\omega_j$, and the ceiling gives equality. If
$W^T(N-j)=\omega_j$, a maximiser of ($\ast$) attains $\omega_j$ with length $N-j$, so $N-j\ge\ell_j$. For
$T\ge T_1$ the condition holds for every $j\le J$ by the definition of $T_1$ and for $J<j\le N$ because $\ell_j=0$;
then $D^T=\max\{N-j:\omega_j=\omega_\infty\}=N-\kappa$, and by \cref{app:proof-cover}(ii) a reading after $k$ blind
commands is free iff $k\le N-\kappa$. For $N\ge J$, (i) with $P^{T+1}=P^T$ gives $W^{T+1}(D^T+1)\ge P^{T+1}$, so
$D^{T+1}\ge D^T+1$.
(iii)~$\kappa=0$ iff some prefix $u$ has $\mu_h\{c_w(u)=0\}=\mu_h(\Omega^\infty)$ iff $u$ sets the latch in every
world of $\Omega^\infty$ (positive masses). For $N\ge\ell_0$, $u_0$ followed by any legal commands is a blind plan
that wins $\Omega^\infty\supseteq\Omega^{+,T}$, so $B^T\ge\omega_\infty\ge P^T\ge B^T$.
(iv)~\emph{C-shift}: two equiprobable worlds and two commands; command $i$ sets the latch of world $i$ and jams the
other world for good. Then $c_w(\varnothing)=1$, $\omega_\infty=1$, and every non-empty prefix has set one latch and
lost the other world, so $\omega_0=\frac12$ and $\kappa=1$. Under every $T>t$ each first command keeps its own world
alone: $W^T(1)=\frac12<P^T$ and $D^T=0$. Command $i$ is neutral for world $i$ alone: one neutral command per world
does not suffice.
\end{proof}
\emph{Lineage and recorded instance.} Known: conformant plans ($\kappa=0$; \citealp{hoffmann2006conformant}),
delayed observations \citep{katsikopoulos2003delays,walsh2009delay}, adaptivity gaps \citep{dean2008adaptivity}
and horizon monotonicity of reachability \citep{aubin1991viability}. New: the tail profile, the contingency depth and
the exact shift with its thresholds $\ell_j$. (i) holds in all \thIHorDepthShiftChecks{} checks on the depth panel up to budget \thIHorDepthTmax{}, in
\cxDepthSevenChecks{} more at budget 7, where all \cxDepthSevenConf{} layouts are conformant, and in all \thIHorShiftChecks{} on the native formal layouts, where a first command that is reachability-neutral
between budgets two and three, the hypothesis of \cref{prop:exchange}(a), exists on \thIHorNeutralLayouts{} of
\thIHorNativeLayouts{} layouts \Oracle. On the \thIHorDepthInsLayouts{} insertion layouts of the panel the pooled curve read
from the deadline, $(W^T(T),W^T(T-1),W^T(T-2))$, is $(\thIHorDepthProfileEarly)$ worlds at every budget from two to
\thIHorDepthEarlyTmax{} and $(\thIHorDepthProfileLate)$ at budgets \thIHorDepthConformantAt{} and \thIHorDepthTmax, where one blind
plan wins both worlds on \thIHorDepthConformantIns{} of \thIHorDepthInsLayouts; $N-D$ moves from
\thIHorDepthTailEarly{} to \thIHorDepthTailLate. A curve constant over three budgets is thus a lower bound on the
tail profile, as (ii) allows below $T_1$. The tables test (i) and the conformant case (iii): one blind plan wins both worlds on
\thIHorKappaThreeZero{} of \thIHorInsLayouts{} native insertion layouts at three commands, on the other
\ryHfourConformant{} at four and on the
\thIHorDepthConformantIns{} insertion layouts of the panel from budget \thIHorDepthConformantAt, so $\kappa=0$ there;
no recorded layout has $\kappa\ge1$ \Oracle.
\emph{Constructed instance with $\kappa=1$} (C-late). Two equiprobable worlds carry counters modulo $2$ and $3$ that
start at $0$; the commands are hold, step (both counters advance) and go$_w$, which sets the latch of world $w$ if
its counter shows its modulus minus one and jams for good every world whose latch it does not set. Hold is neutral,
$\omega_0=\frac12$, $\omega_1=\omega_\infty=1$, $\kappa=1$, $\ell_1=5$ and $T_1-t=6$: the curve
$(W^T(N),W^T(N-1),W^T(N-2))$ is $(\frac12,\frac12,1)$ at $N=3,4,5$ and $(\frac12,1,1)$ from $N=6$ on, so
$N-D^T=2,2,2,1,1,\dots$ and the last command needs the world at every budget \theorygrade.

\paragraph{When preserving reachability is optimal.}
A command $g$ is \emph{preserving} at $h$ if $g\in\arg\max_aq_t(h,a)$. The \emph{hindsight bias} of a command is
$\beta_t(h,a)=\E[P_{t+1}(H_{t+1})-V^*_{t+1}(H_{t+1})\mid h,a]\ge0$. By the tower property
$q_t(h,a)=\E[P_{t+1}(H_{t+1})\mid h,a]$, so $Q^*_t=q_t-\beta_t$: a preserving command has regret
$\beta_t(h,g)-\rho_t(h)$ with $\rho_t=W_t(1)-V^*_t=\min_a[\beta_t(h,a)+W_t(1;h)-q_t(h,a)]$. These identities are
immediate; $q$ is the value used by hindsight optimisation \citep{chong2000hindsight,yoon2008hindsight}. A
history $h'$ at decision $s$ is \emph{certified} if $s=T$, or $P_s(h')=0$, or some command is jointly live at $h'$
and every history that follows it with positive probability is certified.

\begin{theorem}[\Cref{thm:preserve} of the main text: preservation]\label{app:proof-preserve}
Assume S1--S4 and $P_t(h)>0$.
\textbf{(i)}~$V^*_t(h)=P_t(h)$ iff $h$ is certified: some command keeps every alive world reachable and leads almost surely to
histories with the same property, until the deadline. The condition depends on the support of the belief alone.
\textbf{(ii)}~If no reading arrives in the next $\ell$ commands and every history after them is certified, then
$V^*_t(h)=W_t(\ell;h)$, attained by any blind $\ell$-prefix of maximal coverage: keeping the goal reachable until the
next reading is optimal.
\textbf{(iii)}~Outside (i)--(ii) preservation fails in three ways: with a bad tie-break \emph{some} preserving policy attains
$P/2$ where $V^*=P$; a unique preserving command causes \emph{every} preserving policy to attain $\frac13$ where
$V^*=\frac23$; and a finer reading lowers \emph{every} preserving policy from $\frac6{10}$ to $\frac5{10}$ while $V^*$
stays $\frac6{10}$, so preservation is not monotone in information.
\end{theorem}
\begin{proof}
(i)~Backward induction on the decision $s$ of a history $h'$. At $s=T$, $V^*=P=\E[d\mid h']$, and $P_s(h')=0$
forces $V^*=0$. Otherwise $Q^*_s(h',a)=q_s(h',a)-\beta_s(h',a)\le q_s(h',a)\le P_s(h')$ for every $a$, so $V^*=P$ iff
some $a$ has $q_s(h',a)=P_s(h')$ and $\beta_s(h',a)=0$. The first says $\mu_{h'}(E_a)=\mu_{h'}(\Omega^+_{h'})$, i.e.\
$a$ is jointly live (alive worlds have positive mass); the second says that the non-negative $P_{s+1}-V^*_{s+1}$
vanishes on every successor of positive probability, i.e.\ by induction that each is certified. The sets $E_a$
depend on the support; reading noise is independent of the world (S4), so a successor $(a,z)$ has positive
probability iff $\Pr(z\mid w,h',a)>0$ for a world of the support, and its support is the set of those worlds: the
recursion never uses the masses.
(ii)~Without readings the next $\ell$ commands of a deterministic policy form a blind prefix $u$, and success needs
$R_{t+\ell}=1$, so the value is at most $\mu_h(E_u)\le W_t(\ell;h)$; a randomised policy is a mixture. A prefix of
maximal coverage followed by optimal play attains
$\E[V^*_{t+\ell}\mid h,u]=\E[P_{t+\ell}\mid h,u]=\mu_h(E_u)=W_t(\ell;h)$ by (i) and the tower property.
(iii)~Three constructions with $T=2$. \emph{C-tie}: two equiprobable worlds, and the final command must equal the
world. The first commands probe and wait keep both worlds; a reading reveals the world after probe and none follows
wait. Both are preserving, $V^*=P=1$ through probe, and the preserving policy that plays wait guesses and attains
$\frac12$. \emph{C-probe}: three equiprobable worlds. Safe keeps all three, no reading follows and they need three
different final commands, so $Q^*(\text{safe})=\frac13$; probe keeps two worlds and a reading then separates them,
so $Q^*(\text{probe})=\frac23=V^*$. Safe is the unique preserving command. \emph{C-info}: worlds $w_0,\dots,w_3$ of
masses $.3,.2,.2,.3$, no reading after the first command; good keeps $\{w_0,w_3\}$, which share a winning final
command, and trap keeps $\{w_1,w_2\}$, which need different ones. Without a reading before the first command good is preserving
($q=.6$ against $.4$) and wins $.6=V^*$. With one that separates $w_3$ from the rest, trap is preserving
in the cell $\{w_0,w_1,w_2\}$ ($q=.4$ against $.3$) and converts $.2$; the cell $\{w_3\}$ wins $.3$. Every
preserving policy attains $.5$; good in both cells keeps $V^*=.6$.
\end{proof}
\emph{Lineage and check.} (i) is the support-level condition of contingent planning on belief supports
\citep{bonet2000belief,hoffmann2005contingent} stated for reachability under a budget. New are the equivalence with
its support-only certificate, the until-the-next-reading clause and the failure constants, among them the
non-monotonicity in information \citep{blackwell1953}. With the recorded packets
\thIPresOutsideLossless{} of \thIPresHistories{} recorded histories with an alive world (formal layouts and timing
catalogue) lie outside (i) \Oracle; (iii) is exercised with packets removed, where \thIPresOutsideNone{} histories
lie outside (i) and a preserving tie-break loses on
$\thIFNoneBiasedLayouts+\thIHNoneBiasedLayouts$ layouts \Oracle.

\providecommand{\appBtri}[2][thII]{\csname #1#2Gpt\endcsname/\csname #1#2Gemini\endcsname/\csname #1#2Claude\endcsname}
\section{The gate, what shadows certify, the frontier and the audit}
\label{app:theory-gate}

What does a gate that replaces a first command on the evidence of a few development layouts certify, and what do
the gate and an exact audit cost? Proofs are complete \theorygrade. Recorded numbers are triplets
\GPT/\Gemini/\Claude{} on the \dLayouts{} formal layouts and \posthoc; \emph{live} refers to the layout's own
world \Oracle; intervals are 95\% percentile intervals of a layout bootstrap stratified by task (\thIIBootDraws{} draws).

\subsection{The frozen rule is the net-two rule on shadow support}

The gate uses $n$ \emph{shadows}, one world of each development layout of the task ($n=4$ on hinge and insertion,
$n=3$ on door and nut). The \emph{shadow value} $u_j(a)\in\{0,1\}$ is the success of shadow $j$ after first command
$a$ followed by the second command with the largest mean success on the other shadows, fitted without shadow $j$.
Command $a$ is \emph{supported} on shadow $j$ if $u_j(a)=1$; $N(a)=\sum_ju_j(a)$ is its shadow support,
$g_j(a)=u_j(a)-u_j(p)$ its gain over the proposal $p$, and $S(a)=\sum_jg_j(a)=N(a)-N(p)$ its net count.
\emph{Shadow reachability} $r_j(a)\ge u_j(a)$ indicates that some second command wins on shadow $j$ after $a$. The
frozen code computes $\mathrm{lower}(a)=\big(\sum_jg_j(a)-\max_jg_j(a)\big)/(n-1)$, sorts the commands in decreasing
order of the key $(\mathrm{lower},\,S/n,\,\mathtt{fixed},\,-a)$, with $\mathtt{fixed}$ the open-loop shadow value, and
executes the first command $b$ if $\mathrm{lower}(b)>0.05$ and $p$ otherwise.

\begin{proposition}[Net-two rule]\label{prop:nettwo}\label{app:proof-nettwo}
For $3\le n\le20$ the frozen rule overrides iff some command is supported on at least two more shadows than the
proposal, $\max_aN(a)-N(p)\ge2$, and then executes a command of largest support (ties: larger $\mathtt{fixed}$, then
smaller index). Every margin in $[0,1/(n-1))$ gives the same rule.
\end{proposition}

\begin{proof}
Let $0\le\mu<1/(n-1)$; $\mu=0.05$ qualifies for $n\le20$. $(n-1)\,\mathrm{lower}(a)$ is an integer and
$0\le(n-1)\mu<1$, so $\mathrm{lower}(a)>\mu$ iff $\sum_jg_j-\max_jg_j\ge1$. If $\max_jg_j\le0$ the left side is a sum
of $n-1$ non-positive terms, so the inequality forces $\max_jg_j=1$ and $S(a)\ge2$; conversely $S(a)\ge2$ forces some
$g_j=1$. If $S(a)\ge1$ then $\mathrm{lower}(a)=(S(a)-1)/(n-1)$, increasing in $S(a)$; if $S(a)\le0$ then
$\mathrm{lower}(a)\le0$. Hence $\mathrm{lower}(b)>\mu$ iff $\max_aS(a)\ge2$, and then the first key ranks the commands
by $S$, equivalently by $N$; the second key is constant on the maximisers and the last two break ties.
\end{proof}

\noindent The acceptance rule $\mathbf 1\{S\ge2\}$ is the acceptance half of the difference-of-votes majority $M_1$
\citep{garcialapresta2001difference,llamazares2006forgotten}. \emph{Check.} The rule read with $u_j$ equals the
code on \thIIRuleMatchValue{} of \thIIRuleDecisions{} recorded decisions. Support is not reachability:
\thIIValGapCells{} of \thIIValGapCellsAll{} shadow cells (\thIIValGapPct\%) are reachable and not supported, and the
rule read with $r_j$ equals the code on \thIIRuleMatchReach{} decisions and fires \appBtri{ReachFires} times against
\appBtri[n]{Override} \CF.

\subsection{What $n$ shadows certify}
\label{app:proof-shadow}

Units are layouts: the test layout $0$ and its shadows $1,\dots,n$. Unit $j$ carries $U_j\in\{0,1\}^{\Menu}$, its
values in the gate's functional $u$. With $G$ the executed command, a \emph{live override} is
$\{G\ne p,\ U_0(p)=1\}$ and \emph{harmed} is $\{G\ne p,\ U_0(p)=1,\ U_0(G)=0\}$, both read in $u$.

\begin{theorem}[What $n$ shadows certify]\label{thm:shadow}
Let the test layout be exchangeable
with its $n\ge2$ shadows in the gate's value, i.e.\ $(U_0,\dots,U_n)$ exchangeable, and the proposal non-adaptive.
\textup{(i)}~For a pre-specified replacement $a$ and the rule ``override iff $N(a)-N(p)\ge c$'' with $1\le c\le n$,
$\sup\Pr(\mathrm{harmed})=\lfloor(n+2-c)/2\rfloor/(n+1)$ and $\sup\Pr(\mathrm{live\ override})=(n+1-c)/(n+1)$; for the
frozen $c=2$ the harm bound is $1/4$ at $n=3$ and $2/5$ at $n=4$. \textup{(ii)}~A rule that overrides only when
$N(p)\le k$ has live-override probability at most $(k+1)/(n+1)$. \textup{(iii)}~With the frozen argmax selection over
$m\ge n$ commands, $\sup\Pr(\mathrm{harmed})=(n-1)/(n+1)$. All suprema are attained; an adaptive proposer reaches $1$
in both.
\end{theorem}

\begin{proof}
\emph{Urn.} Let $(X_0,\dots,X_n)$ be exchangeable with values in a finite set and $M$ the multiset of its values.
Given $M$, $X_0$ is a uniform draw from $M$ and the shadows carry $M\setminus\{X_0\}$. Each event $E$ below depends on
$X_0$ and the shadow multiset, so $\Pr(E)=\E[q_E(M)]$ with $q_E(M)$ the fraction of elements of $M$ whose draw gives
$E$; hence $\sup\Pr(E)=\max_Mq_E(M)$, attained by the uniformly ordered urn $M$.

(i) Take $X_j=(U_j(p),U_j(a))$: type $(0,1)$ has gain $+1$ and type $(1,0)$ gain $-1$. Let $M$ hold $w$ units of gain
$+1$ and $l$ of gain $-1$. Harm needs a drawn unit of type $(1,0)$, which leaves net count $w-l+1$ on the shadows, so
$q=l/(n+1)$ if $w-l+1\ge c$ and $0$ otherwise. Maximising $l$ under $w\ge l+c-1$ and $w+l\le n+1$ gives
$l=\lfloor(n+2-c)/2\rfloor$, attained with $l$ units $(1,0)$, $l+c-1$ units $(0,1)$ and $(0,0)$ elsewhere. A firing
needs $c$ shadows of type $(0,1)$, so $M$ holds at most $n+1-c$ units with $U(p)=1$ and $q\le(n+1-c)/(n+1)$ for live
overrides; the urn with $c$ units $(0,1)$ and $n+1-c$ units $(1,1)$ attains it.

(ii) Take $X_j=U_j(p)$ and let $M$ hold $s$ ones. If $X_0=1$ then $N(p)=s-1$, so the event $\{X_0=1,\ N(p)\le k\}$,
which contains the live overrides of the rule, has conditional probability
$\frac s{n+1}\mathbf 1\{s\le k+1\}\le\frac{k+1}{n+1}$; the urn with $k+1$ ones attains it for the rule that fires
whenever $N(p)\le k$.

(iii) By \cref{prop:nettwo} the frozen rule fires only if $N(p)\le n-2$; (ii) with $k=n-2$ bounds live overrides,
hence harm, by $(n-1)/(n+1)$. \emph{Trap urn}: commands $p,t_1,\dots,t_{n-1}$; two units with $U(p)=0$ and every
$U(t_i)=1$; units $\ell_1,\dots,\ell_{n-1}$ with $U(p)=1$, $U(t_i)=0$ for $i$ the unit's own index and $1$ otherwise.
When $\ell_i$ is drawn, $N(p)=n-2$, $N(t_i)=n$ and $N(t_k)=n-1$ for $k\ne i$: the rule fires, selects $t_i$, and
$U_0(t_i)=0$ while $U_0(p)=1$. This is harm on $n-1$ of $n+1$ draws.

\emph{Adaptive proposer.} Take $n+1$ exchangeable layouts, a command $o_i$ supported on layout $i$ alone, a command
$t_i$ supported on every layout except $i$, and a proposer that proposes $o_i$ on layout $i$. Then $N(o_i)=0$ and
$N(t_i)=n$ on the shadows of layout $i$, the rule fires and selects $t_i$: a live override and a harm with
probability $1$.
\end{proof}

\paragraph{Marginal against conditional.} The bounds of \cref{thm:shadow} and the floor of \cref{prop:floor} are
\emph{marginal} over the joint draw of the test layout and its shadows, not \emph{conditional} on the bank, the
test layout or the gate's statistic: in the urn with one unit on which $p$ is supported,
$\Pr(U_0(p)=1,\ N(p)=0)=1/(n+1)$, the value of (ii), while $\Pr(U_0(p)=1\mid N(p)=0)=1$. The replay bound of
\cref{prop:c-replay} is conditional on the bank and the gate and marginal over layouts and sessions; the frontier of \cref{prop:accounting} is an identity on a given table.

\subsection{The like-for-like test and the exact replay bound}
\label{app:gate-partd}

\Cref{thm:shadow} bounds harm in the gate's value and recorded harm is measured in reachability; it applies to the formal
layouts if its exchangeability hypothesis holds there. That hypothesis is tested with the same functional on
both sides: test layout minus mean over its shadows, averaged over the 20 commands and the \dLayouts{} layouts. In
reachability the shift is \thIIShiftReach{} \thIIShiftReachCi{} \Oracle. In the gate's value it is \thIIShiftValue{}
\thIIShiftValueCi{} when the test-side value is built as $u_j$ is (second command fitted on $n-1$ shadows, averaged
over the shadow left out; \thIIShiftValueNThree{} \thIIShiftValueNThreeCi{} at $n=3$ and \thIIShiftValueNFour{}
\thIIShiftValueNFourCi{} at $n=4$) and \thIIShiftValueCpu{} \thIIShiftValueCpuCi{} with the frozen CPU continuation
\CF. Among the proposals of the three models, those of \Claude{} alone have a
value-against-value interval that excludes zero (\thIIShiftValueClaude{} \thIIShiftValueClaudeCi); no reachability
interval does. For (ii), the frequency of ``proposal live and $N(p)=k$'' lies under $(k+1)/(n+1)$ in \thIIStairBelow{}
of \thIIStairCells{} cells (model, $n$, $k$) when test reachability is paired with shadow support,
\thIIStairInformative{} of the cells having a bound below 1; the cell above is \Claude{} at $(n,k)=(3,0)$,
\thIIClaudeThreeLive{} against $1/4$, exact binomial tail \thIIStairTail. Like for like, \thIIStairValueBelow{} of
\thIIStairValueCells{} cells (value) and \thIIStairReachBelow{} of \thIIStairReachCells{} (reachability) lie under it
\posthoc.

\begin{proposition}[Exact bound from replay]\label{prop:c-replay}
Let $X_1,\dots,X_N$ be independent Bernoulli variables with rates $\theta_1,\dots,\theta_N$, $\bar\theta$ their mean,
$S=\sum_iX_i$, and $U_\alpha(s)$ the one-sided Clopper--Pearson bound \citep{clopper1934}: the rate $\theta$ with
$\Pr(\mathrm{Bin}(N,\theta)\le s)=\alpha$, and $U_\alpha(N)=1$. If
$\alpha\le\alpha_N=\min_{0\le s\le N-2}\Pr(\mathrm{Bin}(N,\tfrac{s+1}N)\le s)$ and $\bar\theta\le(1-\alpha)^{1/N}$,
then $\Pr(\bar\theta\le U_\alpha(S))\ge1-\alpha$.
\end{proposition}

\begin{proof}
$F_\theta(c)=\Pr(\mathrm{Bin}(N,\theta)\le c)$ decreases in $\theta$, so for $s<N$, $\theta>U_\alpha(s)$ iff
$F_\theta(s)<\alpha$. The bound therefore fails exactly on $\{F_{\bar\theta}(S)<\alpha\}=\{S\le c^\ast\}$ with
$c^\ast=\max\{c:F_{\bar\theta}(c)<\alpha\}$ (it never fails if no such $c$ exists). Since $F_{\bar\theta}(N-1)=1-\bar\theta^N\ge\alpha$, $c^\ast\le N-2$. If
$c^\ast+1>N\bar\theta$, then $F_{\bar\theta}(c^\ast)\ge F_{(c^\ast+1)/N}(c^\ast)\ge\alpha_N\ge\alpha$, a contradiction.
So $b=c^\ast+1\le N\bar\theta$, and the theorem of \citet[Theorem~5]{hoeffding1956} on the number of successes in
independent trials, $\Pr(S\ge b)\ge\Pr(\mathrm{Bin}(N,\bar\theta)\ge b)$ for integers $b\le N\bar\theta$, gives
$\Pr(S\le c^\ast)\le F_{\bar\theta}(c^\ast)<\alpha$.
\end{proof}

\noindent \emph{Sampling assumption}: for each model the \dLayouts{} harm indicators of the fixed gate with the fixed
bank are independent, one session per layout; it holds when the layouts of each of the eight strata (four tasks;
catalogue, enriched) are independent draws from the stratum's generator, and $\bar\theta$ is then the design-weighted
harm rate. With $N=\dLayouts$ and
$\alpha=0.05\le\alpha_N=\thIIAlphaCap$, the \appBtri[n]{Harm} recorded harms give exact one-sided 95\% upper bounds
for each model separately (beta quantile at $0.95$) of \appBtri{HarmUb} percent on the harm rate, and the
\appBtri{LiveOverride} live overrides give \appBtri{LiveOvUb} percent on the live-override rate (decisions \real,
labels \Oracle, \posthoc). Jointly for the three models, at level $0.05/3$ each, the bounds are
\appBtri[ry]{JointHarmUb} percent on harm and \appBtri[ry]{JointLiveUb} percent on live overrides. The bound needs
neither exchangeability with the shadows nor a non-adaptive proposer. \citet{mattner2015} give optimal one-sided bounds
for average success probabilities and show that the Clopper--Pearson bound is not valid for every sequence of
rates; the proposition is the range of validity used here.

\subsection{A floor for every rule that picks from shadows}

A \emph{shadow rule} maps the tables of $n$ shadows to a first command $\hat a$, randomised or not; its loss is the
probability that $\hat a$ is not live on the test layout.

\begin{proposition}[Floor for shadow rules; Bayes argument of \citealp{lecam1973,yao1977probabilistic}]
\label{prop:floor}\label{app:proof-floor}
For every $n\ge1$, every menu of $m\ge2$ commands and every shadow rule there is an i.i.d.\ law of shadows and test
layout under which one command is live on every layout and the loss is at least
\[
c(n,m)=\max_{p\in(0,1)}(1-p)\Big(1-\frac{1-(1-p^n)^{m}}{m\,p^n}\Big).
\]
On the family of the proof, empirical minimisation with uniform tie-breaking attains the inner expression for each
$p$, and $c(n,m)$ is non-increasing in $n$.
\end{proposition}

\begin{proof}
Draw a good command $a^\circ$ uniformly from the menu. Given $a^\circ$, on every layout $a^\circ$ is live and every
other command is live independently with probability $p$. The likelihood of the shadow tables given $a^\circ=a$ is
the same for every command $a$ that is live on all $n$ shadows and $0$ for the others, so the posterior of $a^\circ$
is uniform on the commands with a perfect shadow record. Their number is $1+K$ with $K\sim\mathrm{Bin}(m-1,p^n)$, and
every rule names $a^\circ$ with probability at most
$\E[1/(1+K)]=(1-(1-p^n)^m)/(m\,p^n)$, by $\frac1{j+1}\binom{m-1}j=\frac1m\binom m{j+1}$. Every other command loses
with probability $1-p$, so the loss averaged over $a^\circ$ is at least the inner expression, and some value of
$a^\circ$, which fixes an i.i.d.\ law, gives at least that. Empirical minimisation with uniform tie-breaking picks
uniformly among the perfect records, with equality. For fixed $p$ the expression falls as $n$ grows, because $p^n$
falls and $\E[1/(1+K)]$ rises.
\end{proof}

\noindent $c(4,20)=\thIIcFourTwenty$ \theorygrade. A distribution-free guarantee of loss at most the planner's
recorded \thIIPlannerFSeventyTwo, for 20 commands, needs at least \thIIShadowsNeededSixtyThree{} shadows \CF.

\subsection{Accounting and the intervention--loss frontier}
\label{app:proof-accounting}

On a reachable layout an override is \emph{rescued} (dead proposal, live replacement), \emph{futile} (dead, dead),
\emph{needless} (live, live) or \emph{harmed} (live, dead); on a layout dead at $h_0$ it is \emph{idle}. $\Lzero$ is the number of
dead proposals on reachable layouts and $k$ the number of overrides.

\begin{proposition}[Intervention--loss accounting and frontier]\label{prop:accounting}
For every first-step gate with $k$
overrides, $\mathrm{loss}=\Lzero-\mathrm{rescued}+\mathrm{harmed}\ge\Lzero-\min(k,\Lzero)$, and if its loss is at most
$\Lzero$, the overrides beyond those a privileged gate needs for the same loss equal
$\mathrm{needless}+\mathrm{futile}+\mathrm{idle}+2\cdot\mathrm{harmed}$. Among gates measurable in a public statistic
$s$, the minimum loss at a given override budget fills the levels of $s$ with positive conditional net gain
$\Delta(s)=\Pr(\mathrm{rescue}\mid s)-\Pr(\mathrm{harm}\mid s)$ in decreasing order, randomising on the boundary
level.
\end{proposition}

\begin{figure*}[t]
  \centering
  \paperfig[width=0.9\textwidth]{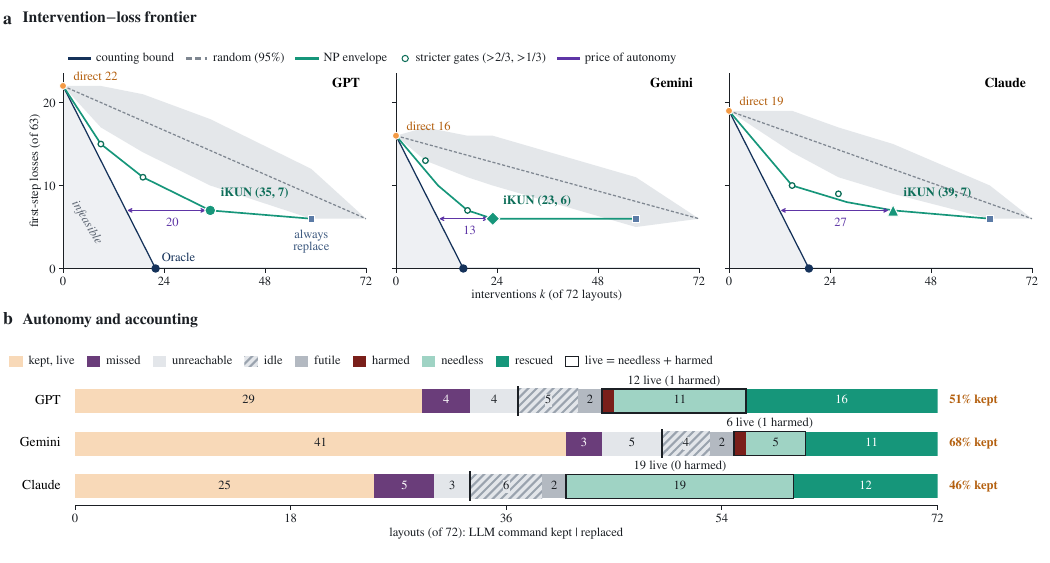}
  \caption{\textbf{Override excess and override classes of \iKUN.}
  \textbf{(a)}~Overrides against first-step loss per RUA, with the counting bound, random targeting in replay\CF{} and the
  in-sample statistic envelope; arrows: override excess over a privileged gate at equal loss\posthoc.
  \textbf{(b)}~First decisions per RUA by gate action and outcome class (\cref{prop:accounting})\real\Oracle\posthoc.}
  \label{fig:ikun-acct}
\end{figure*}
\noindent The frontier is the in-sample Neyman--Pearson optimum \citep{neyman1933,ray2026enforced}.

\begin{proof}
A reachable layout is lost after the gate iff its proposal was dead and not rescued, or live and harmed, which is the
identity. The classes partition the overrides, so
$\mathrm{rescued}=k-\mathrm{futile}-\mathrm{needless}-\mathrm{harmed}-\mathrm{idle}\le k$; a rescue is a dead proposal
on a reachable layout, so $\mathrm{rescued}\le\Lzero$; with $\mathrm{harmed}\ge0$ this gives the bound. A privileged gate that replaces $j\le\Lzero$ dead proposals by live commands
has loss $\Lzero-j$ and no gate with $j$ overrides has less; for the same loss it needs
$\Lzero-\mathrm{loss}=\mathrm{rescued}-\mathrm{harmed}$ overrides, and $k$ minus this number is the stated sum.
\emph{Frontier.} Let level $s$ have mass $\pi(s)$ among the decisions whose replacement differs from the proposal. A
gate is $\varphi:s\mapsto[0,1]$ with $k(\varphi)=\sum_s\pi\varphi$ and
$\mathrm{loss}(\varphi)=\Lzero-\sum_s\pi\varphi\Delta$. For $t\ge0$ and
$\varphi^\ast=\mathbf 1\{\Delta>t\}+\gamma\mathbf 1\{\Delta=t\}$, every $\varphi$ with $k(\varphi)\le k(\varphi^\ast)$
satisfies
$\sum_s\pi(\varphi^\ast-\varphi)\Delta=\sum_s\pi(\varphi^\ast-\varphi)(\Delta-t)+t\,(k(\varphi^\ast)-k(\varphi))\ge0$,
because $(\varphi^\ast-\varphi)(\Delta-t)\ge0$ pointwise. Every budget up to the mass of $\{\Delta>0\}$ is the budget
of such a gate; for a larger budget take $t=\gamma=0$, where no budget condition is needed.
\end{proof}

\noindent \emph{Check} (\Oracle, \posthoc). The counting bound is $0$ at the three frozen budgets ($k=$
\appBtri[n]{Override} against $\Lzero=$ \appBtri[n]{Lzero}) and constrains nothing there. The frozen gate has loss
\appBtri[n]{LossB} at \appBtri{PoA} overrides beyond the privileged gate, and its operating point lies on the lower
envelope of the in-sample frontier of its own statistic for every model.

\subsection{What the controller lacks: model or choice}
\label{app:t1-10}

Let layouts $\theta$ have a finitely supported law and write $V^\ast_\Theta$ for the mean over layouts of the optimal
public value when the layout is known, $V^\ast_{\rm lift}$ for the optimal public value when it is not, and $P$ for
the mean reachability at $h_0$. For every public policy $\pi$,
\[
1-V^\pi=(1-P)+(P-V^\ast_\Theta)+(V^\ast_\Theta-V^\ast_{\rm lift})+(V^\ast_{\rm lift}-V^\pi),
\]
the dead-start, world-information, model-information and choice terms, each non-negative: a controller that knows the
layout can ignore it, so $V^\pi\le V^\ast_{\rm lift}\le V^\ast_\Theta\le P$. For every public policy $\rho$ that does
not know the layout, $V^\rho\le V^\ast_{\rm lift}$, so the model term is at most $V^\ast_\Theta-V^\rho$ and the choice
term of $\pi$ at least $V^\rho-V^\pi$. On the formal layouts $P=V^\ast_\Theta=\nViableRoots$ \Oracle; the shadow
planner, which has no model of the test layout, reaches \nPlannerCpu{} with the CPU renewal \CF, so the model term is
at most \thIIModelTermBound{} of \dLayouts{} layouts and the choice term at least \appBtri{ChoiceErrRealA} layouts for
the direct models and \appBtri{ChoiceErrRealB} for the gated ones \real\CF. One constant first command chosen on
development layouts keeps \thIIConstDev{} of \nViableRoots{} reachable layouts \CF; the direct models keep
\appBtri{DirectKeeps} \real.

\begin{table*}[t]
\centering\footnotesize
\caption{The four tasks. Command: duration of the first and the renewal decision (native: simulated time; public:
ticks at \cxControlHz\,Hz). Layouts per split.}
\label{tab:c-tasks}
\setlength{\tabcolsep}{4pt}
\begin{tabularx}{\textwidth}{@{}lll>{\raggedright\arraybackslash}Xrrrr@{}}
\toprule
task & hidden & command & menu & dev. & formal & held-out & 40-cmd \\
\midrule
\csname @@input\endcsname generated/tables_condensed/setup_tasks.tex
\bottomrule
\end{tabularx}
\end{table*}
\subsection{The exact audit: algorithm, correctness, complexity}
\label{app:audit}

\emph{Algorithm.} For a layout-world: from the checkpoint at $h_0$ execute each first command $a$ and store a checkpoint;
from it execute each second command $b$ and record $\mathrm{win}[a,b]$ (\axSTreeStrokes{} commands for 20 by 20
menus). Then $R_0=1$ iff some entry wins, $R_1(a)=1$ iff row $a$ has a win,
and the decisive commitment of a failed episode is the first decision after which $R=0$. \emph{Correctness.} Under
S1--S3 the simulator is deterministic given the world and menus and deadline are finite, so the table lists every
continuation and each $R_t$ is exact; $R_t$ is non-increasing along the episode, so the decisive index
$\tau=\min\{t:R_t=0\}$ is unique. \emph{Complexity.} Take $T$ decisions with $m$ commands each; a \emph{leaf} is a
complete command sequence, a \emph{query} executes one leaf, and a leaf \emph{leaves the path at depth $d$} if it
shares exactly $d$ commands with the recorded episode.

\begin{proposition}[Cost of locating the decisive commitment]\label{prop:c-audit}
Under S1--S3 and for $\tau\ge1$: \textup{(i)} every certificate of the index $\tau$ contains one succeeding leaf that
leaves the path at depth $\tau-1$ and the failure of all $m^{T-\tau}-1$ other leaves below the recorded prefix of
length $\tau$, and these suffice; \textup{(ii)} every deterministic audit that is correct on all instances makes at
least $m^{T-\tau+1}-1$ queries on some instance of index $\tau$, and the scan in decreasing order of leaving depth,
stopped at the first success, never makes more; \textup{(iii)} with $K$ uniform leaves drawn below each prefix, the
located index $\hat\tau$ satisfies $\hat\tau\le\tau$ always and $\Pr(\hat\tau<\tau)=(1-c_{\tau-1})^K\ge m^{-K}$, with
$c_{\tau-1}$ the fraction of succeeding leaves below prefix $\tau-1$.
\end{proposition}

\begin{proof}
(i) The success gives $R_{\tau-1}=1$ and the failures give $R_\tau=0$. Answers without such a success are consistent
with $R_{\tau-1}=0$, since every success below prefix $\tau-1$ leaves at depth $\tau-1$; answers that omit one of the
failures are consistent with $R_\tau=1$. (ii) The scan queries the $m^{T-\tau}-1$ leaves leaving at depth at least
$\tau$, all failing, then at most $(m-1)m^{T-\tau}$ leaves at depth $\tau-1$. For the lower bound answer every query
with failure: the audit must query every leaf, since an unqueried leaf could succeed. Let $\ell$ be the last leaf of
depth $\tau-1$ it queries and $I$ the instance in which $\ell$ alone succeeds, of index $\tau$. On $I$ the audit sees
failures until it queries $\ell$, after all other leaves of that depth, and it queries every leaf leaving at depth at
least $\tau$, since flipping a skipped one gives a larger index with the same transcript. (iii) A sampled success is a
success and counts for every shorter prefix, so $\hat R_t\le R_t$ and $\hat R_t$ is non-increasing; $\hat\tau<\tau$ iff the $K$ draws below prefix $\tau-1$ all fail; and the
$m^{T-\tau}$ leaves below the recorded command $\tau$ fail, a fraction $1/m$ of those below prefix $\tau-1$.
\end{proof}

\noindent Finding costs $m$ times certifying; sampling certifies recoverability, never its absence, and errs by
blaming an earlier commitment or the task. With 16 samples per prefix
\thIIMislocLowSixteen{} to \thIIMislocHighSixteen{} of the recorded decisive commitments are mis-located\real\Oracle.

\section{Testbed, Models and Protocol}
\label{app:testbed}

\subsection{Tasks, episodes and splits}
\label{app:c-tasks}

\emph{What differs between the two worlds of a layout?} A layout fixes geometry and goal; its two hidden worlds share
every public quantity, and the twin of the executed world enters \Oracle{} quantities alone (\cref{tab:c-tasks}). A layout is \emph{reachable} if its executed world has a live first command; \dViable{} of the \dLayouts{} layouts
are\Oracle. The packet $h_0$ is identical in both worlds up to the reading
of the fixed opening command; which commands are live depends on the hidden world (\cref{fig:c-atlas}). A command is a fixed parameter vector run to completion (native: MuJoCo
\axSMujocoNative, \axSTimestepMs\,ms step; public: stock robosuite \axSRobosuite). The budget is a first command, its
packet and one renewal. The packet holds task text, goal, remaining budget, public history and menu, never seed,
world, forces or the scorer's flag.

\emph{Execution counts.}\label{app:c-why-two} At two commands the audit is exhaustive: one tree executes the \mxMenu{}
first commands and the \mxEnumPairs{} command pairs of a layout-world, \axSTreeStrokes{} executions in
\axSTreeSecIns--\axSTreeSecHinge\,s (insertion, hinge) and \axSTreeSecDoor--\axSTreeSecNut\,CPU-s (door, nut, medians),
for both worlds of every formal layout. Longer budgets are enumerated where the horizon law predicts a change
(\cref{app:abl-budget}): three commands on the \mxNativeLayouts{} native formal layouts (\mxHthreeStrokes{} executions),
four on the \ryHfourConformant{} insertion layouts that three commands leave contingent.

\emph{Which layouts were drawn?} Per task \cxStrCatPer{} catalogue layouts, fixed in advance or the smallest salted
seed hashes, with no screen on any outcome, and \cxStrSecondPer{} of a second stratum: \emph{hard} on insertion and
hinge (tight geometry or target), \emph{geometry-enriched} on door and nut (smallest hashes among pose offsets above the
upper quartile of a geometry-only screen); \cxStrCat, \cxStrHard{} and \cxStrEnr{} layouts in all. The \emph{pilot
cohort}, collected with \GPT{} before the protocol, holds \cxPilotEpisodes{} episodes on \cxPilotLayouts{} insertion and
hinge layouts (\cxPilotMenuIns- and \cxPilotMenuHng-command menus); the opening motion solves \axSPilotRootSolved{} of them and the other \cxPilotEnum{} are enumerated; its packets were not kept, so it enters \Oracle{} enumerations only.
\emph{Can a formal layout inform the gate?} No: splits are disjoint (audit \texttt{split.*},
\texttt{bank.dev\_only}) and development layouts alone supply the shadows; on hinge \axSDupRootHinge{} of
\axSDupRootOf{} formal packets $h_0$ equal a development packet byte for byte.

\begin{table*}[t]
\centering\footnotesize\setlength{\tabcolsep}{3.2pt}
\caption{\textbf{The gate removes first-step loss on hinge and door, not on the hard stratum; the late reading is
needed in \ryCenCellsNeeded{} of \ryCenLiveCells{} live cells.} Triples \GPT/\Gemini/\Claude; C: registered
layouts; $\Bblind{=}\Pphys$: layouts; renewal misses: reach.$-$loss$-$success.}
\label{tab:c-outcomes}
\input{generated/tables_condensed/core_outcomes}
\end{table*}
\begin{figure*}[t]
\centering
\paperfig[width=\textwidth]{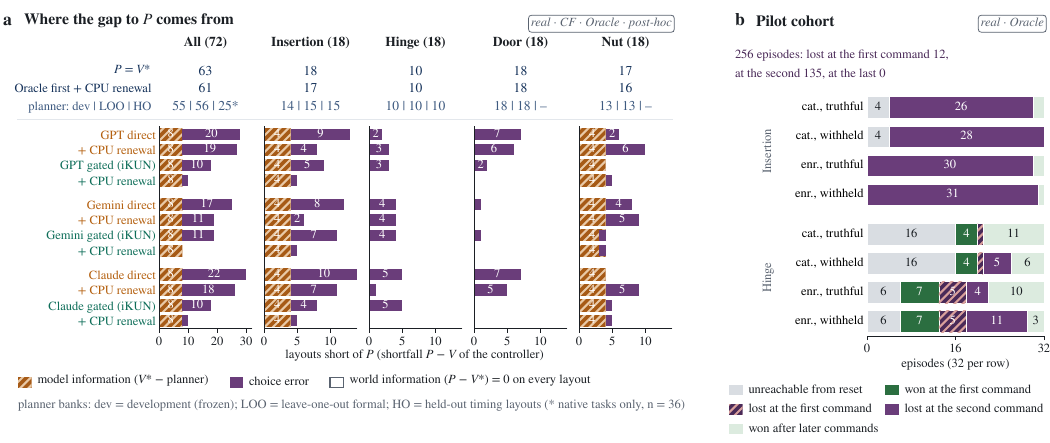}
\caption{\textbf{The shortfall is choice, not information: the public optimum equals the physical ceiling on every
layout, and not knowing the test layout's dynamics costs at most \axRmodelInfo{} layouts.} (a)~Ceilings per task; bars: each controller's
shortfall below $\Pphys$, recorded or with CPU renewal, split into model information (hatched) and choice error.
(b)~Pilot cohort, \axREarlierEpisodes{} episodes by stratum and reading arm: unreachable from reset, won at the first
command, lost at the first or the second command, won after later commands.}
\label{fig:c-ceilings}
\end{figure*}
\begin{figure*}[t]
\centering
\paperfig[width=\textwidth]{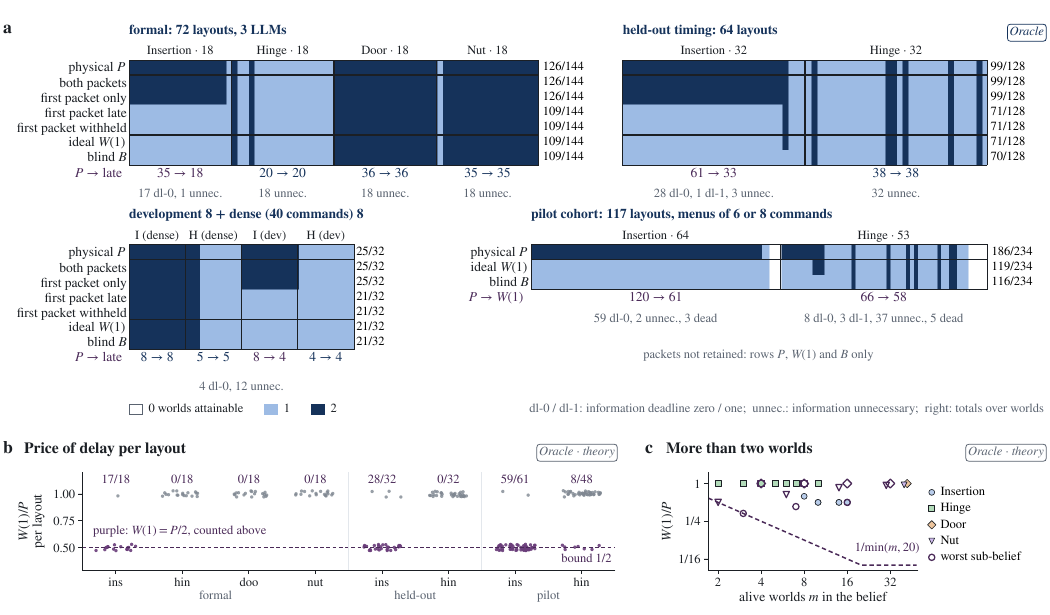}
\caption{\textbf{A packet one command late retains half the insertion ceiling, the half a blind plan already
secures, and leaves hinge unchanged.} (a)~Worlds attainable per layout, cohort and packet schedule; the pilot cohort
has the rows $\Pphys$, $\W{1}$, $\Bblind$ only (packets not retained). (b)~$\W{1}/\Pphys$ per layout against $1/2$. (c)~With $m$ alive worlds, $\W{1}/\Pphys$ against
$1/\min(m,|\Menu|)$.}
\label{fig:c-timing}
\end{figure*}
\subsection{Models and collection}
\label{app:config}

\emph{Who controlled the arm?} Three RUAs: \gptmodel{} (codex-cli), \geminimodel{} (agy) and \claudemodel{} (Claude
Code), each at reasoning effort \emph{high}, with tool, file, network and memory access off, in one fresh isolated
call per decision that returns one answer. The prompt is the base instruction below plus the packet as JSON; any
answer other than one legal command identifier is a failure. Completed formal calls: 189, 183 and 193; one \Gemini{}
transport failure was re-sent once. Asked twice on two formal layouts, a RUA returned first commands of the same liveness in
\rxRepFormalLiveAgree{} of \rxRepFormalLiveN{} comparisons\real\Oracle. Branch A is direct, B gated (\iKUN) and C, on
\dCLayouts{} registered layouts, the lookahead on the same shadows; the RUA renews in every branch. The frozen gate
reproduces \cxGateReplayAgree{} recorded branch-B first commands\real. Client versions, call spans and freeze times are
in the archive.

\emph{What did the follow-up prompts add?} They placed a recoverability notice, alone or with a task physics note, between the
base instruction and the packet (\cref{app:abl-prompt}). The other three physics notes and the full templates are in the archive.\par
{\footnotesize\leftskip=1em\parindent=0pt
\emph{Base instruction:} \cxPromptInstruction\par
\emph{Notice:} \cxPromptNotice\par
\emph{Physics note, insertion:} \cxPromptPhysIns\par}

\subsection{Freezes, pre-specification and grades}
\label{app:c-freezes}

\emph{How is each number graded?} The main text names sources in words; here every number is tagged.
\real{} recorded closed loop: a RUA issued the commands in the simulator. \CF{} replay: fixed recorded commands
re-executed from saved checkpoints. \Oracle{} scored with the hidden world by exhaustive enumeration
(live, dead, reachable, ceilings). \posthoc{} designed after the outcomes; everything not listed
below as pre-specified is. \theory{} a proved bound. The claim index of the archive (\texttt{index/claims.json})
gives each main-text claim with its grade, evidence file and figure or table.

\emph{What was fixed before the outcomes?} Each model's formal run starts from a freeze record, written before its
first formal call, that pins by SHA-256 the gate, episode, packet, scoring and statistics
sources, rosters and development banks. The frozen protocol names \GPT{} and \Gemini{} and defers \Claude. It
pre-specifies P1 success B$-$A (\dLayouts{} layouts), P2 first-step loss B$-$A (\dViable{} reachable layouts) and P3
success B$-$C (\dCLayouts{} layouts), pooled over the available models with the intervals of \cref{app:c-stats}, and
per-model exact sign tests; it fixes no pooled test and no Holm adjustment. On the two named models the \cxBonf\%
intervals are P1 \ryTwoPOne{} pp \ryTwoPOneCi\real, P2 \ryTwoPTwo{} pp \ryTwoPTwoCi\real\Oracle{} and P3
\ryTwoPThree{} pp \ryTwoPThreeCi\real. \Claude{} ran later under the same frozen gate, protocol and estimator, after
the two-model results existed, and is a replication: success B$-$A \ryClaudeSucc{} pp, \ryClaudeGain{} layouts gained,
\ryClaudeLoss{} lost, exact $p=\ryClaudeP$\real; with \Claude, P3 is \ryThreePThree{} pp (exact $p=\ryThreePThreeP$; coverage in \cref{tab:c-endpoints})\real. Holm adjustment, mid-$p$, the pooled sign-flip tests and every analysis marked
\posthoc{} are additions. The follow-up freeze (\cxFuFreezeUTC, first call \cxFuFirstCallUTC)
calls its contrasts exploratory, with ``no multiplicity claims''\posthoc.

A recorded decision scored with the hidden world (first-step loss, live counts, harms, accounting classes) carries
\real\Oracle.

\begin{figure*}[t]
\centering
\paperfig[width=\textwidth]{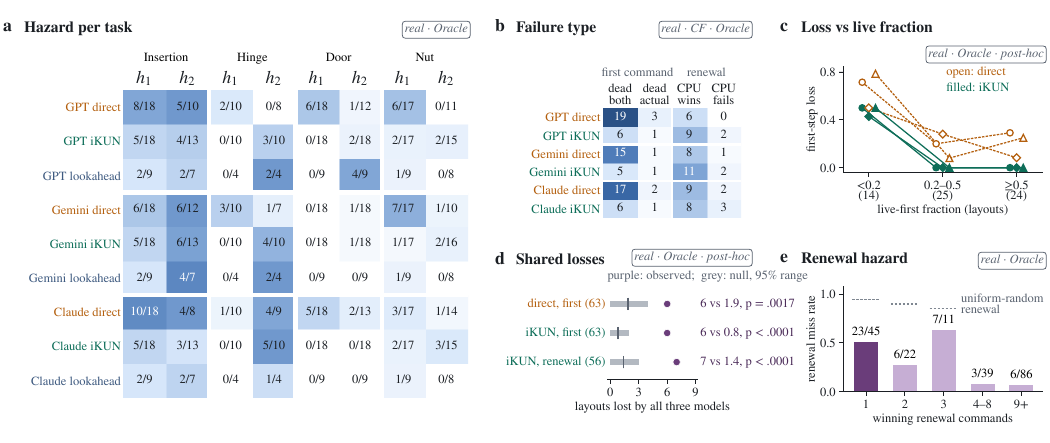}
\caption{\textbf{Losses sit at first commands dead in both worlds, \rxAllThreeObs{} layouts are lost by all three
RUAs (\rxAllThreeNull{} expected), and renewals miss where few commands win.} (a)~Hazards $h_1$, $h_2$ per task,
model and branch. (b)~Failure type of every loss on the \dViable{} reachable layouts. (c)~First-step loss by the
layout's live first-command fraction. (d)~Shared losses against the within-stratum permutation null. (e)~Renewal miss
rate by winning renewal commands.}
\label{fig:c-loss}
\end{figure*}
\begin{figure*}[t]
\centering
\paperfig[width=\textwidth]{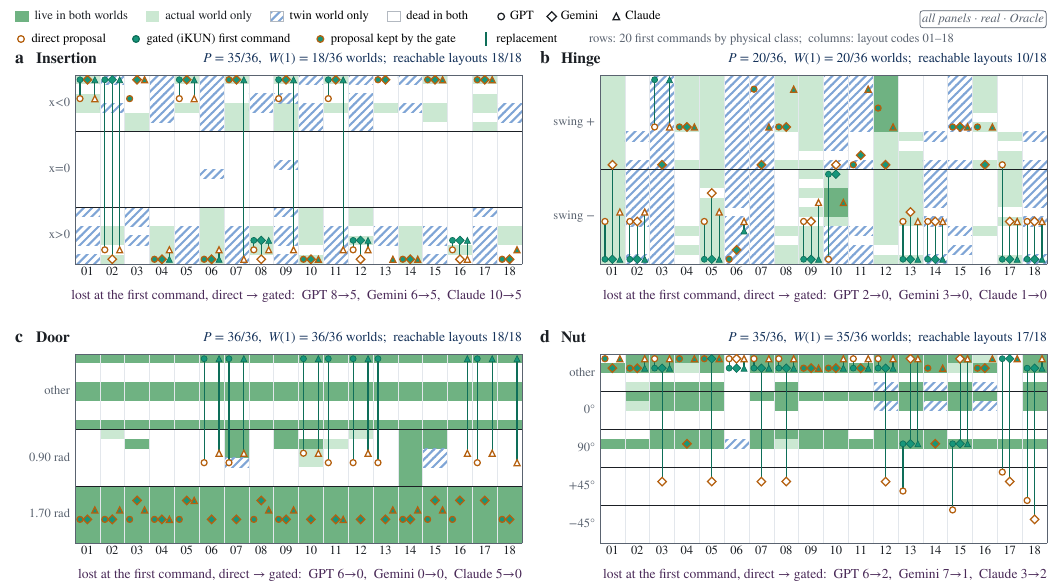}
\caption{\textbf{The hidden world decides which first commands are live; on insertion none is live in both worlds,
and \iKUN{} moves dead proposals onto live rows.} (a--d)~One task each; columns: \mxPerTask{} layouts in roster order; rows: commands
by class.}
\label{fig:c-atlas}
\end{figure*}
\begin{table*}[!t]
\centering\footnotesize
\caption{The gate matches always-replace and the planner on loss with fewer overrides; random targeting loses more. Loss of A, B \real\Oracle, others \CF\Oracle; CPU-renewal success \CF; \posthoc.}
\label{tab:c-baselines}\label{tab:c-gate}
\setlength{\tabcolsep}{4pt}
\input{generated/tables_condensed/abl_baselines}

\medskip
\input{generated/tables_condensed/abl_gate}
\end{table*}
\section{Core Results and Mechanism}
\label{app:results}

\emph{Where do the RUA controllers lose goals reachable within the two-command budget, and what remains under
\iKUN?} At the first command, by choice under complete public information (\cref{fig:c-ceilings,fig:c-timing}); under the
gate, in the renewal. Live,
loss and miss refer to the layout's own world and budget\Oracle. Per-layout outcomes and win matrices are in the archive (\cref{app:repro}).

\subsection{Outcomes by model, task, stratum and branch}
\label{app:results-task}

\emph{Which tasks and strata carry the gate's effect?} With all three RUAs the pooled B$-$A differences (RUAs averaged per layout; \cref{tab:c-outcomes}; the protocol's two-model values are in \cref{app:c-freezes}) are \ppSuccDiffPooled\pp{} for success (layout bootstrap 95\% \ciSuccDiffPooled; Bonferroni
\cxBonf\% \cibSuccDiffPooled)\real{} and \ppLossDiffPooled\pp{} for first-step loss (95\% \ciLossDiffPooled; \cxBonf\%
\cibLossDiffPooled)\real\Oracle; their sign-flip tests are \posthoc. Strata of 9 to 18 layouts get layouts up/down, the exact
sign-flip $p$ and the exact $|\mathrm{RD}|$ bound (\cref{app:statistics})\posthoc.
Door carries the largest success gain (\cxCoreDSuccDoor\pp; \cxCoreDSuccDoorUp/\cxCoreDSuccDoorDown,
$p=\cxCoreDSuccDoorP$, $|\mathrm{RD}|\le\cxCoreDSuccDoorBound$\pp), insertion the next (\cxCoreDSuccInsertion\pp;
\cxCoreDSuccInsertionUp/\cxCoreDSuccInsertionDown, $p=\cxCoreDSuccInsertionP$, ${\le}\cxCoreDSuccInsertionBound$\pp);
hinge does not move (\cxCoreDSuccHinge\pp; \cxCoreDSuccHingeUp/\cxCoreDSuccHingeDown, $p=\cxCoreDSuccHingeP$,
${\le}\cxCoreDSuccHingeBound$\pp)\real. On the hard stratum
(\cxCoreNHard{} layouts, \cxCoreViaHard{} reachable) loss goes from \cxCoreLossAHard{} to \cxCoreLossBHard{} of
\cxCorePairsViaHard{} (\cxCoreDLossHard\pp; \cxCoreDLossHardUp/\cxCoreDLossHardDown, $p=\cxCoreDLossHardP$,
${\le}\cxCoreDLossHardBound$\pp)\real\Oracle{} and success changes by \cxCoreDSuccHard\pp{}
(\cxCoreDSuccHardUp/\cxCoreDSuccHardDown, $p=\cxCoreDSuccHardP$, ${\le}\cxCoreDSuccHardBound$\pp)\real, against
\cxCoreDLossCatalogue\pp{} \cxCoreDLossCatalogueCI{} loss on the \cxCoreNCatalogue{} catalogue
layouts\real\Oracle\posthoc.

\subsection{Ceilings: the shortfall is choice}
\label{app:results-ladder}

\emph{How far is each controller from what physics and public information allow?} Exact enumeration over
\dWorlds{} layout-worlds\Oracle, with the frozen CPU renewal after every first command\CF{}
(\cref{fig:c-ceilings}); the recorded packets suffice. The packet $h_0$ separates the worlds on \nRootSeparates{} of \dLayouts{} layouts and adds
\cxCoreFormalInsRoom{} layout-worlds over a blind plan on insertion\Oracle. At the first command the direct RUAs lose
\nLossAGpt/\nLossAGemini/\nLossAClaude{} of the \dViable{} reachable layouts\real\Oracle, against
\ryRandLoss{} expected for a uniformly random first command\Oracle.

\subsection{Information timing}
\label{app:results-timing}

\emph{Which reading matters on the formal layouts?} The census columns of \cref{tab:c-outcomes} count where the
reading after the first command is needed for the renewal: on hinge only\Oracle\posthoc. The reading
that matters is the packet before the first command, on insertion: the RUA record measures first-command choice
under complete information; the enumerated ceilings test the delay law (\cref{fig:c-timing}).
On insertion the \emph{retention} $\W{1}/\Pphys$, the success a reading one command late retains, is
\cxCoreFormalInsW/\cxCoreFormalInsP{} (formal), \cxCoreHoldoutInsW/\cxCoreHoldoutInsP{} (held-out) and
\cxCoreEarlierInsW/\cxCoreEarlierInsP{} (pilot cohort), the lighter-world mass $1/2$ of \cref{cor:twoworlds} on \axRBoundInsFormal/\cxCoreFormalInsAlive, \axRBoundInsHoldout/\cxCoreHoldoutInsAlive{} and
\axRBoundInsEarlier/\cxCoreEarlierInsAlive{} layouts with $\Pphys>0$, and 1 on every formal hinge, door and nut
layout\Oracle. The \emph{value} of the reading in Howard's sense, its increment over the best blind plan, is
\cxCoreHoldoutInsRoom{} layout-worlds before the first command and \cxCoreHoldoutInsGain{} after on the held-out layouts (formal \cxCoreFormalInsRoom$\to$\cxCoreFormalInsGain, pilot \cxCoreEarlierInsRoom$\to$\cxCoreEarlierInsGain)\Oracle:
a late reading retains the half a blind plan already secures. The covering law bounds retention ($\W{1}\ge\Pphys/\tau^{*}_1$), not the increment.

\subsection{Where reachability is lost, and what remains after the gate}
\label{app:results-loss}

\emph{At which decision is the goal lost, and what sets the renewal hazard?} $h_1$: first-step losses of
\dViable{} reachable layouts; $h_2$: renewal misses of episodes with a live first command (\cref{fig:c-loss});
both\real\Oracle. Direct, $h_1$ is \nLossAGpt/\nLossAGemini/\nLossAClaude{} (Clopper--Pearson 95\%:
\axRHOneAGptCI, \axRHOneAGeminiCI, \axRHOneAClaudeCI\,\%) and the first command carries
\axRShareAGpt/\axRShareAGemini/\axRShareAClaude{} of all losses (\iKUN:
\axRShareBGpt/\axRShareBGemini/\axRShareBClaude); \cxCoreDeadBothAGpt/\cxCoreDeadBothAGemini/\cxCoreDeadBothAClaude{}
of the losing commands are dead in both worlds, beyond rescue by any reading. The pooled $h_2$ is \pctHazardAPooled\% \ciHazardAPooled{} direct
and \pctHazardBPooled\% \ciHazardBPooled{} gated (layout-cluster bootstrap 95\%)\posthoc; misses rise because
\dHazardBPooled{} rather than \dHazardAPooled{} first commands are live. After the gate, the remaining risk is a renewal hazard set by the reached state.

\begin{table*}[!t]
\centering\footnotesize
\caption{Rescues outnumber harms, and the added renewal misses fall on rescued and needless layouts. Classes of
\cref{prop:accounting}\real\Oracle; renewal misses A $\to$ B\real; guard \CF; \posthoc.}
\label{tab:c-accounting}
\input{generated/tables_condensed/abl_accounting}
\end{table*}
\begin{figure*}[!tp]
\centering
\paperfig[width=\textwidth]{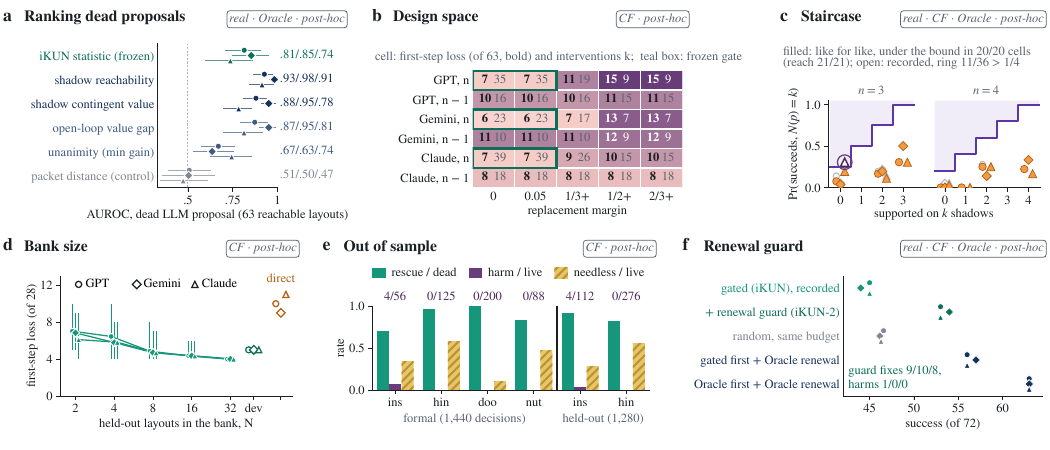}
\caption{\textbf{The gate statistic separates dead from live proposals, the frozen design is the low-loss end of
its sweep, and like for like the staircase bound holds in every support cell.} (a)~AUROC for a dead proposal, layout
bootstrap 95\%. (b)~Shadow count $\times$ margin. (c)~Frequency of ``proposal succeeds and
$N(p)=k$'' per support cell against $(k+1)/(n+1)$ of \cref{thm:shadow}(ii), $n=3,4$; filled: like for like, under the
bound in \thIIStairValueBelow{} of \thIIStairValueCells{} cells; open: recorded pairing, one cell above (ringed,
\thIIClaudeThreeLive{} against $1/4$). (d)~Held-out bank size. (e)~Stand-in proposals. (f)~Renewal guard (iKUN-2).}
\label{fig:c-gate}
\end{figure*}
\subsection{The reachability atlas}
\label{app:results-atlas}

\emph{How is reachability laid out over commands, worlds and layouts?} Of
\cxCoreAtlasCells{} cells per task, \cxCoreAtlasInsBoth{} (insertion), \cxCoreAtlasHngBoth{} (hinge),
\cxCoreAtlasNutBoth{} (nut) and \cxCoreAtlasDorBoth{} (door) are live in both worlds (\cref{fig:c-atlas})\Oracle; on door all but
\cxCoreAtlasDorActual{}+\cxCoreAtlasDorTwin{} live cells are shared, and \iKUN{} replaces every dead door
proposal\real\Oracle.

\section{Ablations, Robustness and the Action Budget}
\label{app:ablations}

All analyses were designed after the formal outcomes were known\posthoc; triplets are \GPT/\Gemini/\Claude.

\subsection{Baselines on the same shadows and information}
\label{app:abl-baselines}

\emph{Does the gate beat arms with the same shadows, more information or the same budget?} In the real branch C (\cref{tab:c-baselines}), B $-$ C is
\ppLossBCDiffPooled\pp{} in loss (discordant pairs \gainLossBCDiffPooled{} against \lossLossBCDiffPooled, sign-flip $p$
\pLossBCDiffPooled, $|\mathrm{RD}| \le \boundLossBCDiffPooled$\pp) with \ppOverrideBCDiffPooled\pp{} changed first
commands (\lossOverrideBCDiffPooled{} against \gainOverrideBCDiffPooled, $p$ \pOverrideBCDiffPooled)\real\Oracle. On
\rxSelCells{} degraded bank $\times$ model cells the gate loses more than always-replace in \rxSelWorse{} and less in
\rxSelBetter, none Holm-significant. \emph{Mechanism:} the gain follows where the gate overrides, not how often; selectivity buys autonomy at comparable reachability.

\subsection{Gate accounting at the first decision and the renewal}
\label{app:abl-accounting}

\emph{Which decisions does the gate change, and where do rescued failures go?} The added renewal misses fall on rescued layouts and
needless overrides (\cref{tab:c-accounting}); after a live first command the RUA renewal misses \ryRenKeptMiss{} of \ryRenKeptN{} when the
gate kept the command and \ryRenReplMiss{} of \ryRenReplN{} when it replaced it (difference \ryRenDiff\pp{}
\ryRenDiffCi, layout-cluster bootstrap)\real\Oracle; the CPU renewal misses \ryRenCpuKeptMiss{} and
\ryRenCpuReplMiss{} on the same states\CF\Oracle. The renewal guard, displayed as iKUN-2, applies the gate's shadow rule to the renewal command; its rule was
selected on development layouts after the formal B results\CF\posthoc. 

\begin{figure*}[!t]
\centering
\paperfig[width=\textwidth]{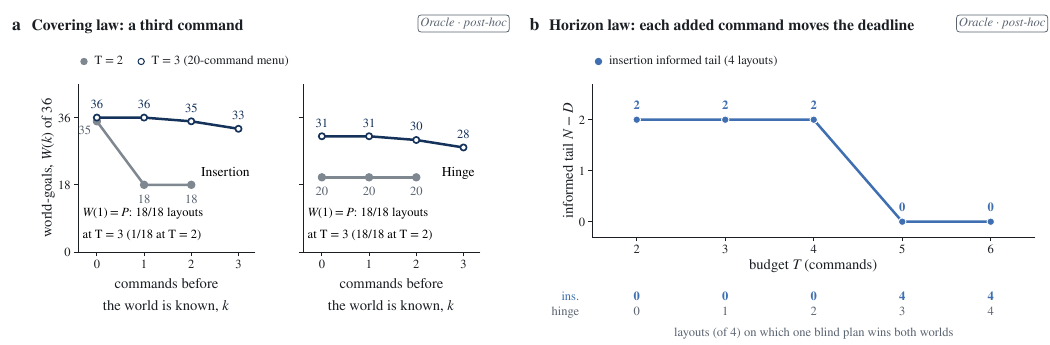}
\caption{\textbf{Slack lowers the price the two theorems name.} (a)~Covering law: with a third command the insertion
revelation curve stays at the ceiling, $\tau^{*}_{1}=1$ (X06); (b)~horizon law: informed tail $N-D$ on the depth panel
to budget $T=\thIHorDepthTmax$, with the layouts on which one blind plan wins both worlds (X15A).}
\label{fig:c-budget}
\end{figure*}
\subsection{Gate design: threshold, shadows, support and statistic}
\label{app:abl-design}

\emph{Is the frozen design a lucky point, and does the gate need near shadows?} Every variant except a larger bank raises the loss, and the farthest shadows reach the direct level
(\cref{tab:c-gate,fig:c-gate}). A support threshold selected for loss overrides almost every proposal, as \cref{prop:accounting}
predicts for a loss-only criterion. The proposal's own shadow reachability ranks dead proposals better than the frozen statistic (paired Holm
$p$ \axRAucDiffAnyTailHolmGpt, \axRAucDiffAnyTailHolmGemini, \axRAucDiffAnyTailHolmClaude). \emph{Mechanism:} the gain rests on matched physics: with the farthest shadows the loss returns to the direct level.

\subsection{Physics mismatch, the integrator step and observation noise}
\label{app:abl-physics}\label{app:abl-noise}\label{app:c-physics}

\emph{Does the advantage survive physics and readings the bank was not built for?} With the nominal bank, the commands chosen on the nominal packet replayed and labels from trees grown at the nominal reset, the gate has the lower loss in \cxPertBetter{} of
\cxPertCells{} setting $\times$ model cells\CF\Oracle{} (\cref{tab:c-robust}).
The \emph{re-run} takes packet and labels from the perturbed reset: the frozen gate on the perturbed packet $h_0$,
with the recorded proposal fixed, gives a first-step loss of \ryRerunConsNomLoss{} of \ryRerunConsViable{} over the ten
settings with the nominal bank and \ryRerunConsMatchLoss{} with a bank rebuilt in the perturbed world, against
\ryRerunConsDirect{} direct; the re-run gate is below direct in \ryRerunConsNomBelow{} (nominal bank; above in
\ryRerunConsNomAbove, all Gemini) and in all \ryRerunConsMatchBelow{} (rebuilt bank) of \ryRerunConsNomCells{}
cells\CF\Oracle.
Packet noise raises the gated loss (\cref{tab:c-robust}(b)) on the decisions whose matched shadow set changes,
\axRNoiseOneChgShare\% of them at sensor scale (\GPT)\CF\Oracle.

\begin{table}[!t]
\centering\footnotesize
\caption{The gate keeps the lower loss under mismatch except three \Gemini{} cells (bold);
neither the RUA nor the gate saw a perturbed packet.
Loss of \axRpertViable{} (a), \dViable{} (b); planner: matched/nominal bank. \CF\Oracle; \posthoc.}
\label{tab:c-robust}
\setlength{\tabcolsep}{3.5pt}
\input{generated/tables_condensed/abl_robust}
\end{table}

\subsection{Recoverability--resource trade-offs}
\label{app:abl-budget}

\emph{Which resource buys reachability back, and at what price} (\cref{tab:c-budget})? A third call adds an
insertion first command live in both worlds: $\tau^{*}_{1}=1$ and $W(1)=P$ on every insertion layout (Holm $p$
\axRhzInsWoneHolm; \cref{fig:c-budget}a)\Oracle, and the recorded first
commands are dead on \ryDepLossThree{} of \ryDepRootsThree{} pairs, not \ryDepLossTwo{} of \ryDepRootsTwo\CF\Oracle. A
\mxDenseMenu-command menu adds such a command within two calls (\cref{prop:exchange}(b))\Oracle; the planner gains one layout
(Holm $p$ \axRgnPlanHolm)\CF. The gate halves the dead first commands for CPU milliseconds and no call
(\cref{app:abl-throughput}). Budget and menu lower the cover number the covering law prices; the gate reaches it. By
the horizon law each added command moves the deadline by one; one blind plan wins every insertion layout of the depth
panel at budget \thIHorDepthConformantAt{} (\cref{fig:c-budget}b). Frozen for two commands, the gate leaves
\ryDepGatedLossThree{} of \ryDepRootsThree{} dead with a third, against \ryDepLossThree{} direct\CF\Oracle. Per-task
rows: extended appendix of the archive (X06, X09).

\begin{table*}[!t]
\centering\footnotesize
\caption{Recoverability under alternative resource allocations: each route buys reachability back with its own
resource; only the gate keeps two calls and ran in closed loop. $W(1)$: best blind first command, world-goals of 36
on native insertion layouts\Oracle; dead first commands: recorded, of the reachable layout-model pairs at that budget
(36 native layouts $\times$ 3 RUAs)\CF\Oracle; cost: ledger median per call\real, gate CPU\CF; closed loop: 72
formal layouts $\times$ 3 RUAs\real; \posthoc.}
\label{tab:c-budget}
\setlength{\tabcolsep}{4pt}
\input{generated/tables_condensed/abl_budget}
\end{table*}

\subsection{What a model call returns}
\label{app:abl-throughput}

\emph{Does a better first command make the expensive decisions more productive?} Over episodes with $S$ successes and $K$ calls of mean latency $\bar c_{\mathrm{call}}$ and execution time $\bar c_{\mathrm{act}}$, successes per unit time factor as
\begin{equation}\label{eq:throughput}\Theta=\frac{S}{K}\cdot\frac{1}{\bar c_{\mathrm{call}}+\bar c_{\mathrm{act}}},\end{equation}
so the
controller's share of throughput is its yield of successes per model call. Calls and wall time are counted from the
ledger per recorded episode, plus the gate's median CPU time; execution time enters as a parameter; intervals are
layout-cluster bootstrap (task $\times$ stratum)\posthoc.

With \ryTpCallsB{} calls against \ryTpCallsA, successes per call rise for every RUA with an interval above zero
(\cref{tab:c-throughput}); per hour of model time they rise for GPT and Claude, and for Gemini, whose changed renewals
took longer, the interval includes zero. With 0 to 300\,s of execution per command the per-hour gains range over
\ryTpSensLoGpt--\ryTpSensHiGpt, \ryTpSensLoGemini--\ryTpSensHiGemini{} and \ryTpSensLoClaude--\ryTpSensHiClaude\%;
charging Gemini's failed attempt leaves \ryTpRetryPctGemini\%. Gemini has the most direct successes,
\nSuccAGemini{} of \dLayouts, and the fewest per hour, \ryTpHourAGemini{} against \ryTpHourAGpt{} and
\ryTpHourAClaude\real. In the three-model formal protocol, no RUA ran a full three-command schedule (\cref{app:new-e6}
separately tests one additional real Claude decision on \kSixUnits{} failed states certified one command from the goal).
Even converting every first command that stays live with three
commands, it lowers successes per hour above the break-even latency, which every recorded median undercuts. To match
the gate's successes per call it must reach \ryTpNeedGpt, \ryTpNeedGemini{} and \ryTpNeedClaude{} native successes
(\ryTpNeedPctGpt, \ryTpNeedPctGemini{} and \ryTpNeedPctClaude\% of its Oracle ceiling), against \ryTpNatTwoGpt,
\ryTpNatTwoGemini{} and \ryTpNatTwoClaude{} with two\real\Oracle; at the full ceiling it matches the gate per hour up to
\ryTpBreakIkunGpt, \ryTpBreakIkunGemini{} and \ryTpBreakIkunClaude\,s per call. The share a RUA converts settles the
trade.

\begin{table}[!tb]
\centering\footnotesize
\caption{The gate raises successes per model call at the same number of calls. \dLayouts{} formal layouts per RUA,
gated (B) over direct (A), 95\% layout-cluster bootstrap intervals; per hour: ledger model time plus gate CPU. Third
call: break-even latency at the Oracle ceiling, and the native successes of the ceiling it needs to match the gate per
call. Successes and ledger time \real, gate CPU \CF, third call \real\Oracle; all \posthoc.}
\label{tab:c-throughput}
\setlength{\tabcolsep}{3pt}
\input{generated/tables_condensed/abl_throughput}
\end{table}

\subsection{Prompting, feedback and deliberation}
\label{app:abl-prompt}

\emph{Can a recoverability notice, the feedback packet or longer deliberation replace the gate?} The follow-up adds
one generic recoverability notice to the formal prompt, alone or with a task physics note (\cref{app:config}), for
\ryFuModels{} on \ryFuLayouts{} layouts (\cref{tab:c-followup}). The notice lowers live first commands
(layouts \ryFuNoticeOrigDown{} down, \ryFuNoticeOrigUp{} up, exact $p$ \ryFuNoticeOrigP) and raises commands dead in
both worlds, most on door; against the gate it is \ryFuNoticeGatedDiff\pp{}
(\ryFuNoticeGatedDown{} layouts down, \ryFuNoticeGatedUp{} up, $p$ \ryFuNoticeGatedP)\real\Oracle.
Median first-decision latency is \secLatFirstGpt, \secLatFirstGemini{} and \secLatFirstClaude\,s against
\msIkun\,ms for the gate, and neither latency nor reasoning tokens rank the lost first commands (wall-time AUROC
\axRAucWallGpt, \axRAucWallGemini, \axRAucWallClaude; tokens \axRAucTokGpt/\axRAucTokGemini/\axRAucTokClaude)\real\Oracle\posthoc.
With a generic notice, the feedback packet or longer deliberation, first-step loss stays above the gate's.

\begin{table}[!t]
\centering\footnotesize
\caption{A recoverability notice lowers live first commands and raises commands dead in both worlds. Counts of 12 per task; packet: layouts whose first packet separates the worlds.
\real\Oracle; \posthoc.}
\label{tab:c-followup}
\setlength{\tabcolsep}{3.5pt}
\input{generated/tables_condensed/abl_followup}
\end{table}

\begin{table*}[!t]
\centering\footnotesize
\caption{No recorded loss is physically irreversible within the searched sets. (b)~Harms and gate-attributable losses,
(c)~residual first-step losses, (d)~recovery; panel (a), the hash-selected case list, is in the archive. \posthoc.}
\label{tab:c-failures}
\setlength{\tabcolsep}{3pt}
\begin{minipage}[t]{0.585\textwidth}
\centering
\input{generated/tables_condensed/abl_failures_recover}
\end{minipage}\hfill
\begin{minipage}[t]{0.405\textwidth}
\centering
\input{generated/tables_condensed/abl_failures_harms}
\end{minipage}
\end{table*}
\begin{figure*}[!t]
\centering
\paperfig[width=\textwidth]{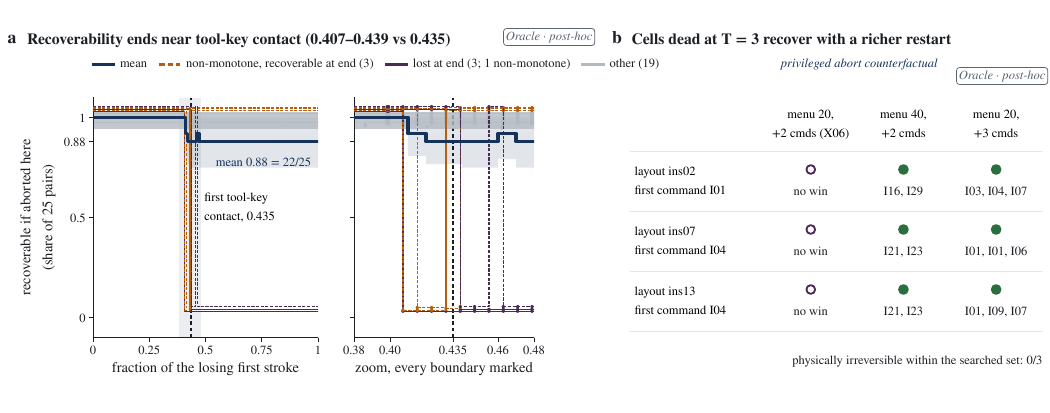}
\caption{\textbf{Recoverability ends within \cxPnrGap{} of tool--key contact, and nothing in the searched sets is
physically irreversible.} (a)~Survival of the \axReApairs{} losing (layout, first command) pairs under a privileged
abort, by stroke fraction; (b)~restarts of the \axReBn{} commands dead with one more command, rows by layout code and
first command.}
\label{fig:c-pnr}
\end{figure*}
\begin{table*}[t]
\centering\footnotesize
\caption{Endpoints (P1--P3, per model: success, first-step loss); coverage in \% (simulated: \posthoc). Replication:
three-model rows and \Claude, run after the two-model results.}
\label{tab:c-endpoints}
\setlength{\tabcolsep}{2.5pt}
\begin{tabularx}{\textwidth}{@{}>{\raggedright\arraybackslash}Xllll>{\raggedright\arraybackslash}p{0.11\textwidth}l@{}}
\toprule
endpoint & interval & nominal & simulated & test & family & status \\
\midrule
\csname @@input\endcsname generated/tables_condensed/setup_endpoints.tex
\bottomrule
\end{tabularx}
\end{table*}
\section{Failure Cases and Counterfactuals}
\label{app:failures}

\paragraph{Harms and gate-attributable losses.} Apart from the harms of \cref{tab:c-failures}(b)\real\Oracle,
every episode that A wins and B loses follows a needless override whose RUA renewal then misses\real, and the renewal guard
adds one harm\CF.
\paragraph{Residual first-step losses.} \axRresN{} layouts (\axRresTasks) keep a first-step loss under the gate for at
least one model. The residual losses sit on narrow targets that the shadows do not
mark\Oracle{} (\cref{tab:c-failures}(c)).

\paragraph{Where recoverability ends.} Under a privileged abort inside the stroke followed by an exhaustive restart search,
\cxPnrInside{} of the \axReApairs{} losing (layout, first command) pairs become unrecoverable inside the stroke and
\axReAunrec{} of them stay lost, each from within \cxPnrGap{} of first tool--key contact (loss/contact fractions
\cxPnrPairs; \cxPnrBefore{} before contact); the other \cxPnrRegain{} recover later in the stroke\Oracle{}
(\cref{fig:c-pnr}). The point of no return lies at contact, not at an elapsed time; \axReAnonMono{} of the
\axReApairs{} survival curves are non-monotone. With more commands or a denser menu every recorded losing first command recovers\Oracle{}
(\cref{tab:c-failures}(d)): the recorded losses are losses within the two-command budget.
\emph{Finding:} on the 36 native layouts where multi-step recovery was enumerated, reachability ends at contact within
the stroke, all 25 recorded losing first commands recover with additional commands or a denser menu (losses are
budget- and menu-relative rather than physically irreversible; door and nut were not enumerated beyond $T=2$), and each
harm of the gate is shown case by case. True physical dead ends ($\kappa\ge1$) are separately instantiated in
\cref{app:physval}.

\section{Statistics and Reproduction Material}
\label{app:statistics}

\subsection{Units, intervals and tests}
\label{app:c-stats}

\emph{What is a unit, and which interval and test does each statement use?} The unit is the layout: outcomes use
the executed world, \Oracle{} timing averages the two worlds of a layout, an episode is one outcome, contrasts are paired within layout, and pooled contrasts resample
layouts with their three model rows. B's kept proposals share A's episode.

Intervals are 95\% percentile intervals of the layout bootstrap stratified by task $\times$ stratum (\axSBootDraws{}
draws), with Bonferroni \cxBonf\% intervals added for the three pooled protocol endpoints. The
bound on the absolute risk difference is one-sided 97.5\% (upper end of a two-sided 95\% Clopper--Pearson interval on
the discordance rate); shares have two-sided 95\% and the gate's harm bounds one-sided 95\% Clopper--Pearson
intervals; the theory's calibration-shift intervals use 10{,}000 draws stratified by task. Tests and Holm families are
listed per endpoint in \cref{tab:c-endpoints}.

\emph{Do the intervals hold their level here?} Resampled from the recorded per-layout values\posthoc,
the 95\% percentile intervals cover \rxLvlBootSingle\% per model on the \dLayouts{} layouts and as little as
\cxSmallCovNine\% on 9 layouts, so on branch~C, the follow-up and the strata the exact sign test and the exact
$|\mathrm{RD}|$ bound carry the statements; coverage per
endpoint is in \cref{tab:c-endpoints}.

\subsection{Reproduction material}
\label{app:repro}

The archive at \url{https://github.com/mikamikasuki/One-More-Look-and-It-ll-Explode} ships the recorded calls,
packets, freezes, win tables, scripts, the extended appendix, the experiment roster and the claim-to-evidence index;
\texttt{sh refresh.sh -{}-strict -{}-fallback} regenerates every macro and table without a model call or simulation
(\cxArchiveDiffs{} differences on the unpacked archive).\label{app:claims}

\section{Additional Results per Model, Score and Setting}
\label{app:extended}

This section summarises per-model, per-task, and stand-in breakdowns underlying \cref{app:results,app:ablations}
(full layout-level tables are archived in the companion repository).

\subsection{Performance against autonomy per model}
\label{app:ext-tradeoff}
\Cref{tab:c-tradeoff} disaggregates \cref{fig:ikun}b. On the \dCLayouts{} three-branch layouts, the gate never overrides
a command the lookahead keeps and completes every episode the lookahead completes (equal for \cxExtTrSameModels{} models,
higher by \mxBCBonly{} for the third\real), with \mxBCoverB{} vs.\ \mxBCoverC{} overrides and \cxExtTrLossB{} vs.\
\cxExtTrLossC{} dead first strokes (direct \cxExtTrLossA\real\Oracle).

\begin{table}[t]
\centering\footnotesize
\caption{Direct RUA, gate and lookahead on the \dCLayouts{} layouts where all three ran in closed loop: goals reached,
first commands differing from the RUA's proposal, and dead first commands on reachable layouts\real\Oracle{}
(\dCLayouts{} layouts/model, \cxExtTrViableEach{} reachable; pooled \mxBCn{}, \cxExtTrViable); changed-command counts
are \posthoc.}
\label{tab:c-tradeoff}
\setlength{\tabcolsep}{3.2pt}
\input{generated/tables_condensed/ext_tradeoff}
\end{table}

\subsection{Step survival and transitions per model and task}
\label{app:ext-survival}
Direct first strokes lose at least as many reachable layouts as renewals in \cxExtDirectFirstGe/\cxExtSurvCells{}
model--task cells; gated renewals lose at least as many as first strokes in \cxExtGatedRenewalGe\real\Oracle\posthoc.
Gated success exceeds direct in \cxExtSurvAbove{} cells, ties in \cxExtSurvLevel{}, and trails in \cxExtSurvBelow{}
(\GPT{} hinge \cxExtSurvGptHingeGated{} vs.\ \cxExtSurvGptHingeDirect; \Claude{} nut \cxExtSurvClaudeNutGated{} vs.\
\cxExtSurvClaudeNutDirect\real). Net layout flips: \cxExtGoalGainedGpt/\cxExtGoalGainedGemini/\cxExtGoalGainedClaude{}
gains vs.\ \cxExtGoalLostGpt/\cxExtGoalLostGemini/\cxExtGoalLostClaude{} losses
(\cxExtGoalLostFirstGpt/\cxExtGoalLostFirstGemini/\cxExtGoalLostFirstClaude{} at replaced stroke~1); rescued episodes
convert at \nRescueGoalGpt/\dRescueGpt, \nRescueGoalGemini/\dRescueGemini, \nRescueGoalClaude/\dRescueClaude\real\Oracle.

\subsection{The gate statistic and stand-in proposals}
\label{app:ext-anatomy}
The leave-one-shadow-out statistic separates dead from live proposals with AUROC \aucGateGpt{} \ciAucGateGpt,
\aucGateGemini{} \ciAucGateGemini, and \aucGateClaude{} \ciAucGateClaude\real\Oracle\posthoc{} (live replacements:
\axRReplLiveGpt/\axRReplNGpt, \axRReplLiveGemini/\axRReplNGemini, \axRReplLiveClaude/\axRReplNClaude;
\cref{tab:c-accounting}). Over all menu commands as stand-in proposals (\cref{tab:c-standin}\CF\Oracle\posthoc), the gate
rescues \axRSiFormalResc/\axRSiFormalRescN{} formal dead proposals and harms \axRSiFormalHarm/\axRSiFormalHarmN{} live
ones (insertion \axRsiHarmLayouts); on \ryStdLayouts{} unseen held-out layouts (\ryStdDecisions{} decisions), it rescues
\axRSiHoldoutResc/\axRSiHoldoutRescN{} and harms \axRSiHoldoutHarm/\axRSiHoldoutHarmN{} (\axRSiHoldoutHarmLayouts{}
layout; needless overrides cluster on hinge, \axRsiHoldoutHngNeed/\axRsiHoldoutHngNeedN).

\begin{table}[t]
\centering\footnotesize
\caption{Frozen gate on every menu command as a stand-in proposal (\ryStdProposals/layout, dev bank)\CF\Oracle\posthoc.}
\label{tab:c-standin}
\setlength{\tabcolsep}{2.8pt}
\input{generated/tables_condensed/ext_standin}
\end{table}

\subsection{Gate frontier, elapsed time, and bank physics}
\label{app:ext-frontier}
\label{app:ext-time}
At the gate's override budget, random targeting leaves \nRandTargetGpt/\nRandTargetGemini/\nRandTargetClaude{} losses
($p$ \axRRandPGpt, \axRRandPGemini, \axRRandPClaude) vs.\ \nLossBGpt/\nLossBGemini/\nLossBClaude\CF\posthoc; the gate is
Pareto-optimal for \GPT{} and \Claude, while for \Gemini{} shadow reachability hits loss \axRVgLossGemini{} (CPU renewal
\axRVgCpuGemini) in \axRVgKGemini{} vs.\ \nOverrideGemini{} overrides. Equal-budget alternative statistics match the
gate in \cxExtEqSameLoss/\cxExtEqSameLossCells{} cells (\cxExtEqExclude/\cxExtEqContrasts{} CIs exclude zero): shadows
carry the targeting. On the 36 native layouts, reading before stroke~1 keeps \axRreadFirst{} (\axRreadFirstHold{} after a
30\,s hold); committing first keeps \axRcommitFirst{} (\axRcommitFirstMin--\axRcommitFirstMax; \axRcommitFirstHold{} with
hold), so commitment costs \axRcommitEffect{} layouts vs.\ \axRtimeEffect{} for 30\,s waiting (at most
\axRholdMaxPairFlips{} pair flips and \axRholdFirstFlips/\axRholdFirstFlipsN{} liveness flips over 0.5--30\,s;
\nDelayRecordedFlips/\dDelayRecorded{} recorded-latency flips up to \axRrecHoldMaxGemini\,s\CF\posthoc). Across
bank--world physics pairs (X07), the matched bank is uniquely best in \axRmatchBest/\axRmatchBestN{} perturbed settings
and ties in \cxExtMatchTies{} more\CF\posthoc.

%% file: generated/tables_condensed/core_outcomes.tex
\begin{tabular}{@{}l rr rrr rrr r rrrr@{}}
\toprule
& & & \multicolumn{3}{c}{terminal success \real} & \multicolumn{3}{c}{first-step loss \real\Oracle} & overr. & \multicolumn{4}{c}{late reading needed \Oracle} \\
\cmidrule(lr){4-6}\cmidrule(lr){7-9}\cmidrule(l){11-14}
stratum & $n$ (C) & reach.\ (C) & A & B & C & A & B & C & \real & $\Bblind{=}\Pphys$ & cells & A & B \\
\midrule
insertion & 18 (9) & 18 (9) & 5/6/4 & 9/7/10 & 5/3/5 & 8/6/10 & 5/5/5 & 2/2/2 & 8/4/11 & 1 & 0/56 & 0/30 & 0/39 \\
hinge & 18 (9) & 10 (4) & 8/6/5 & 7/6/5 & 2/2/3 & 2/3/1 & 0/0/0 & 0/0/0 & 10/9/10 & 18 & 6/125 & 3/24 & 3/30 \\
door & 18 (9) & 18 (9) & 11/17/11 & 16/17/18 & 5/9/9 & 6/0/5 & 0/0/0 & 0/0/0 & 7/0/7 & 18 & 0/200 & 0/43 & 0/54 \\
nut & 18 (9) & 17 (9) & 11/9/13 & 13/14/12 & 8/8/8 & 6/7/3 & 2/1/2 & 1/1/1 & 10/10/11 & 18 & 0/88 & 0/35 & 0/46 \\
\midrule
catalogue & 48 (24) & 42 (21) & 23/24/19 & 30/30/30 & 13/15/17 & 14/11/12 & 3/2/3 & 1/1/1 & 24/14/28 & 36 & 6/331 & 3/89 & 3/118 \\
hard & 12 (6) & 9 (4) & 6/4/6 & 5/4/5 & 3/2/3 & 2/3/3 & 3/3/3 & 1/1/1 & 5/5/5 & 7 & 0/41 & 0/19 & 0/18 \\
geom.-enriched & 12 (6) & 12 (6) & 6/10/8 & 10/10/10 & 4/5/5 & 6/2/4 & 1/1/1 & 1/1/1 & 6/4/6 & 12 & 0/97 & 0/24 & 0/33 \\
\midrule
\textbf{all} & 72 (36) & 63 (31) & 35/38/33 & 45/44/45 & 20/22/25 & 22/16/19 & 7/6/7 & 3/3/3 & 35/23/39 & 55 & 6/469 & 3/132 & 3/169 \\
\bottomrule
\end{tabular}

%% file: generated/tables_condensed/abl_baselines.tex
\begin{tabular}{@{}l l c c c c@{}}
\toprule
 & & & first-step loss & \multicolumn{2}{c}{success (of \dLayouts{})} \\
arm & evidence & $k$ & (of \dViable{}) & recorded \real & CPU renewal \CF \\
\midrule
\multicolumn{6}{@{}l}{(a) Arms on the same shadows and information} \\
\midrule
direct LLM (A) & proposal & 0/0/0 & 22/16/19 & \nSuccAGpt{}/\nSuccAGemini{}/\nSuccAClaude{} & 36/44/37 \\
gated LLM (B) & shadow support & \nOverrideGpt{}/\nOverrideGemini{}/\nOverrideClaude{} & \nLossBGpt{}/\nLossBGemini{}/\nLossBClaude{} & \nSuccBGpt{}/\nSuccBGemini{}/\nSuccBClaude{} & \thIICpuFrozenGpt{}/\thIICpuFrozenGemini{}/\thIICpuFrozenClaude{} \\
always-replace (gate's top) & shadow support & 59/57/62 & 6/6/6 & -- & 54/54/54 \\
shadow planner & dev.\ dynamics & 59/57/62 & 6/6/6 & -- & 55/55/55 \\
same rule, shadow reach. & shadow reach. & 30/21/27 & 8/6/8 & -- & 51/55/48 \\
random targeting & none & \nOverrideGpt{}/\nOverrideGemini{}/\nOverrideClaude{} & \nRandTargetGpt{}/\nRandTargetGemini{}/\nRandTargetClaude{} & -- & \axRRandCpuGpt{}/\axRRandCpuGemini{}/\axRRandCpuClaude{} \\
privileged targeting & Oracle labels & \nOverrideGpt{}/\nOverrideGemini{}/\nOverrideClaude{} & \nOracleTargetGpt{}/\nOracleTargetGemini{}/\nOracleTargetClaude{} & -- & -- \\
\midrule
\multicolumn{6}{@{}l}{(b) Frozen gate vs always-replace on degraded banks} \\
\midrule
nominal bank & shadows & \rxSelNomFrozenK{} vs \rxSelNomAlwaysK{} & \rxSelNomFrozen{} vs \rxSelNomAlways{} & -- & -- \\
farthest shadows & shadows & \rxSelFarFrozenK{} vs \rxSelFarAlwaysK{} & \rxSelFarFrozen{} vs \rxSelFarAlways{} & -- & -- \\
12 degraded conditions, sum & shadows & -- & \rxSelTotFrozen{} vs \rxSelTotAlways{} & -- & -- \\
\bottomrule
\end{tabular}

%% file: generated/tables_condensed/abl_gate.tex
\begin{tabular}{@{}l l c c c@{}}
\toprule
\multicolumn{5}{@{}l}{(c) One design choice at a time} \\
\midrule
family & variant & interventions $k$ & first-step loss & harmed \\
\midrule
frozen gate (reference) & margin 0.05 & 35/23/39 & 7/6/7 & 1/1/0 \\
shadow count & one shadow fewer, frozen margin & \axRSwFewerKGpt{}/\axRSwFewerKGemini{}/\axRSwFewerKClaude{} & \axRSwFewerLossGpt{}/\axRSwFewerLossGemini{}/\axRSwFewerLossClaude{} & -- \\
shadow selection & random development shadows (mean) & -- & 11.7/10.7/12.5 & 3.5/4.1/3.5 \\
 & farthest development shadows & -- & \axRFarLossGpt{}/\axRFarLossGemini{}/\axRFarLossClaude{} & \axRFarHarmGpt{}/\axRFarHarmGemini{}/\axRFarHarmClaude{} \\
 & leave one bank layout out (\axRlooBanks{} banks), range & -- & 7--11/6--12/7--8 & 0--1/1--1/0--0 \\
support gate & selected on development ($t = 1$) & \axREsKGpt{}/\axREsKGemini{}/\axREsKClaude{} & \axREsLossGpt{}/\axREsLossGemini{}/\axREsLossClaude{} & 1/2/0 \\
 & zero-support gate ($t = 0$; \posthoc) & 26/23/34 & \axREsZeroLossGpt{}/\axREsZeroLossGemini{}/\axREsZeroLossClaude{} & 0/1/0 \\
\bottomrule
\end{tabular}

%% file: generated/tables_condensed/abl_accounting.tex
\begin{tabular}{@{}l l c c c c@{}}
\toprule
class & proposal $\to$ executed first command & \GPT & \Gemini & \Claude & renewal misses A $\to$ B \\
\midrule
kept & live, kept & \axRClsKeptGpt{} & \axRClsKeptGemini{} & \axRClsKeptClaude{} & \axRMigKeptAGpt{}$\to$\axRMigKeptBGpt{}/\axRMigKeptAGemini{}$\to$\axRMigKeptBGemini{}/\axRMigKeptAClaude{}$\to$\axRMigKeptBClaude{} \\
rescued & dead $\to$ live & \axRClsRescuedGpt{} & \axRClsRescuedGemini{} & \axRClsRescuedClaude{} & \axRMigRescuedAGpt{}$\to$\axRMigRescuedBGpt{}/\axRMigRescuedAGemini{}$\to$\axRMigRescuedBGemini{}/\axRMigRescuedAClaude{}$\to$\axRMigRescuedBClaude{} \\
needless & live $\to$ live & \axRClsNeedlessGpt{} & \axRClsNeedlessGemini{} & \axRClsNeedlessClaude{} & \axRMigNeedlessAGpt{}$\to$\axRMigNeedlessBGpt{}/\axRMigNeedlessAGemini{}$\to$\axRMigNeedlessBGemini{}/\axRMigNeedlessAClaude{}$\to$\axRMigNeedlessBClaude{} \\
harmed & live $\to$ dead & \axRClsHarmedGpt{} & \axRClsHarmedGemini{} & \axRClsHarmedClaude{} & \axRMigHarmedAGpt{}$\to$\axRMigHarmedBGpt{}/\axRMigHarmedAGemini{}$\to$\axRMigHarmedBGemini{}/\axRMigHarmedAClaude{}$\to$\axRMigHarmedBClaude{} \\
futile & dead $\to$ dead & \axRClsFutileGpt{} & \axRClsFutileGemini{} & \axRClsFutileClaude{} & -- \\
missed & dead, kept & \axRClsMissedGpt{} & \axRClsMissedGemini{} & \axRClsMissedClaude{} & -- \\
idle & override, layout unreachable & \axRClsIdleGpt{} & \axRClsIdleGemini{} & \axRClsIdleClaude{} & -- \\
\midrule
live overrides & needless $+$ harmed & \axRClsLiveOvGpt{} & \axRClsLiveOvGemini{} & \axRClsLiveOvClaude{} & -- \\
interventions $k$ & all overrides & \nOverrideGpt{} & \nOverrideGemini{} & \nOverrideClaude{} & -- \\
all renewal misses & & & & & 6$\to$11/9$\to$13/11$\to$11 \\
privileged-gate $k$ & same loss / zero loss & \axROrcKSameLossGpt{}/\axROrcKGpt{} & \axROrcKSameLossGemini{}/\axROrcKGemini{} & \axROrcKSameLossClaude{}/\axROrcKClaude{} & -- \\
price of autonomy & overrides beyond it at equal loss & \mxPriceGpt{} & \mxPriceGemini{} & \mxPriceClaude{} & -- \\
renewal guard \CF & misses fixed / harms & \axRGuardFixedGpt{}/\nGuardHarmGpt{} & \axRGuardFixedGemini{}/\nGuardHarmGemini{} & \axRGuardFixedClaude{}/\nGuardHarmClaude{} & -- \\
\bottomrule
\end{tabular}

%% file: generated/tables_condensed/abl_robust.tex
\begin{tabular}{@{}l c c c@{}}
\toprule
\multicolumn{4}{@{}l}{(a) Physics mismatch, fixed recorded actions} \\
\midrule
setting & direct & gated & planner \\
\midrule
nominal & 10/9/11 & 5/5/5 & 24 \\
friction $\times 0.65$ & 12/10/15 & 6/8/7 & 22 / 21 \\
friction $\times 1.35$ & 9/9/12 & 4/4/5 & 23 / 24 \\
mass $\times 0.7$ & 11/8/10 & 9/\textbf{10}/8 & 21 / 18 \\
mass $\times 1.3$ & 11/8/11 & 6/6/6 & 21 / 16 \\
damping $\times 0.5$ (of 29) & 11/4/13 & 9/\textbf{8}/9 & 22 / 15 \\
damping $\times 2$ & 10/3/9 & 5/\textbf{5}/5 & 25 / 16 \\
all \axRmatchSettings{} settings & -- & -- & \axRmatchTotMatched{} / \axRmatchTotNominal{} \\
1\,ms integrator & \axRDtLossAGpt{}/\axRDtLossAGemini{}/\axRDtLossAClaude{} & \axRDtLossBGpt{}/\axRDtLossBGemini{}/\axRDtLossBClaude{} & -- \\
\midrule
\multicolumn{4}{@{}l}{(b) Packet noise} \\
\midrule
noise & direct & gated & guarded \\
\midrule
none (recorded) & \nLossAGpt{}/\nLossAGemini{}/\nLossAClaude{} & \nLossBGpt{}/\nLossBGemini{}/\nLossBClaude{} & \nGuardBGpt{}/\nGuardBGemini{}/\nGuardBClaude{} \\
renewal, 1$\times$ & -- & \axRNoiseRenLossGpt{}/\axRNoiseRenLossGemini{}/\axRNoiseRenLossClaude{} & -- \\
both, 1$\times$ & -- & \axRNoiseOneLossGpt{}/\axRNoiseOneLossGemini{}/\axRNoiseOneLossClaude{} & \axRNoiseOneGuardGpt{}/\axRNoiseOneGuardGemini{}/\axRNoiseOneGuardClaude{} \\
both, 2$\times$ & -- & \axRNoiseTwoLossGpt{}/\axRNoiseTwoLossGemini{}/\axRNoiseTwoLossClaude{} & \axRNoiseTwoGuardGpt{}/\axRNoiseTwoGuardGemini{}/\axRNoiseTwoGuardClaude{} \\
\bottomrule
\end{tabular}

%% file: generated/tables_condensed/abl_budget.tex
\begin{tabular}{@{}l c c l c c l@{}}
\toprule
 & calls per & commands & added cost & insertion & dead first & closed loop \\
allocation & episode & (sequences) & per episode & $W(1)$ of 36 & commands & \real \\
\midrule
\multicolumn{7}{@{}l}{\emph{Within two calls}} \\
direct LLM & 2 & 20 (400) & -- & 18 & 30/84 & 0.25 succ./call \\
+ \iKUN{} gate & 2 & 20 (400) & 2.8\,ms CPU & 18 & 15/84 & 0.31 succ./call \\
+ 40-command menu & 2 & 40 (1{,}600) & menu $\times$2 per packet & 34 & not run & not run \\
\midrule
\multicolumn{7}{@{}l}{\emph{With a third call}} \\
direct LLM & 3 & 20 (8{,}000) & 1 call, 9.7--293.6\,s & 36 & 5/96 & not run \\
+ \iKUN{} (frozen at 2) & 3 & 20 (8{,}000) & 1 call $+$ 2.8\,ms CPU & 36 & 7/96 & not run \\
\bottomrule
\end{tabular}

%% file: generated/tables_condensed/abl_throughput.tex
\begin{tabular}{@{}l c c c r r@{}}
\toprule
 & calls & \multicolumn{2}{c}{gain in successes, \% (95\%)} & \multicolumn{2}{c}{third call} \\
\cmidrule(lr){3-4}\cmidrule(l){5-6}
LLM & A/B & per call & per hour & b.-e.\ (s) & need \\
\midrule
\GPT & 142/144 & +27 [6, 55] & +27 [5, 56] & 37 & 24/31 \\
\Gemini & 143/143 & +16 [2, 34] & +12 [\ensuremath{-}2, 29] & 914 & 20/31 \\
\Claude & 144/144 & +36 [16, 64] & +38 [17, 68] & 69 & 23/29 \\
\midrule
pooled & 429/431 & +26 [13, 41] & -- & -- & -- \\
\bottomrule
\end{tabular}

%% file: generated/tables_condensed/abl_followup.tex
\begin{tabular}{@{}l c c c c c c@{}}
\toprule
 & \multicolumn{4}{c}{live first commands} & dead in & packet \\
task & orig. & notice & $+$phys. & gate & both & separates \\
\midrule
insertion & \ryFuOrigLiveInsertion{} & \ryFuNoticeLiveInsertion{} & \ryFuPhysLiveInsertion{} & \ryFuGatedLiveInsertion{} & \ryFuNoticeDeadBothInsertion{} & \ryFuRootSepInsertion{} \\
hinge & \ryFuOrigLiveHinge{} & \ryFuNoticeLiveHinge{} & \ryFuPhysLiveHinge{} & \ryFuGatedLiveHinge{} & \ryFuNoticeDeadBothHinge{} & \ryFuRootSepHinge{} \\
door & \ryFuOrigLiveDoor{} & \ryFuNoticeLiveDoor{} & \ryFuPhysLiveDoor{} & \ryFuGatedLiveDoor{} & \ryFuNoticeDeadBothDoor{} & \ryFuRootSepDoor{} \\
nut & \ryFuOrigLiveNut{} & \ryFuNoticeLiveNut{} & \ryFuPhysLiveNut{} & \ryFuGatedLiveNut{} & \ryFuNoticeDeadBothNut{} & \ryFuRootSepNut{} \\
\midrule
all & \ryFuOrigLive{} & \ryFuNoticeLive{} & \ryFuPhysLive{} & \ryFuGatedLive{} & \ryFuNoticeDeadBoth{} & \ryFuRootSep{} \\
dead in both & \ryFuOrigDeadBoth{} & \ryFuNoticeDeadBoth{} & \ryFuPhysDeadBoth{} & \ryFuGatedDeadBoth{} & & \\
\bottomrule
\end{tabular}

%% file: generated/tables_condensed/abl_failures_recover.tex
\begin{tabular}{@{}l c c@{}}
\toprule
\multicolumn{3}{@{}l}{(d) Recovery of the \axRhzRecLosingN{} losing first commands \Oracle} \\
\midrule
commands after the first & searched & recovered \\
\midrule
2, 20-command menu (X06) & $20^2$ & \axRhzRecLosing{} of \axRhzRecLosingN{} \\
\quad insertion, hinge & & \axReAinsRec{}/\axReAinsN{}, \axReAhinge{}/\axReAhinge{} \\
2, 40-command menu (X14) & $40^2$ & \axReBrecForty{} of \axReBn{} \\
3, 20-command menu (X14) & $20^3$ & \axReBrecFour{} of \axReBn{} \\
physically irreversible & both & \axReBirrev{} of \axReBn{} \\
\bottomrule
\end{tabular}

%% file: generated/tables_condensed/abl_failures_harms.tex
\begin{tabular}[t]{@{}l l l l@{}}
\toprule
\multicolumn{4}{@{}l}{(b) Every harm and gate-attributable loss} \\
\midrule
model & harm & needless, lost & guard \\
 & \real\Oracle & \real & \CF \\
\midrule
\GPT & ins16 & hng01, hng05 & nut04 \\
\Gemini & ins02 & nut15 & -- \\
\Claude & -- & hng17, nut15 & -- \\
\midrule
\multicolumn{4}{@{}l}{(c) Residual first-step losses \Oracle} \\
\midrule
layout & live & class per model & lookahead \\
\midrule
ins02 & 3 & futile/harmed/futile & no \\
ins03 & 2 & missed/missed/missed & yes \\
ins13 & 1 & missed/missed/missed & no \\
ins16 & 1 & harmed/futile/futile & no \\
ins18 & 2 & missed/missed/missed & no \\
nut01 & 2 & missed/--/missed & no \\
nut17 & 1 & futile/futile/missed & no \\
\bottomrule
\end{tabular}

%% file: generated/tables_condensed/ext_tradeoff.tex
\begin{tabular}{@{}l ccc cc ccc@{}}
\toprule
 & \multicolumn{3}{c}{success} & \multicolumn{2}{c}{changed} & \multicolumn{3}{c}{first-step loss} \\
\cmidrule(lr){2-4}\cmidrule(lr){5-6}\cmidrule(l){7-9}
model & direct & gated & look. & gated & look. & direct & gated & look. \\
\midrule
\GPT & 19 & 22 & 20 & 19 & 30 & 10 & 4 & 3 \\
\Gemini & 18 & 22 & 22 & 13 & 29 & 9 & 4 & 3 \\
\Claude & 17 & 25 & 25 & 22 & 31 & 9 & 4 & 3 \\
\midrule
pooled & 54 & 69 & 67 & 54 & 90 & 28 & 12 & 9 \\
\bottomrule
\end{tabular}

%% file: generated/tables_condensed/ext_standin.tex
\begin{tabular}{@{}l r rrr@{}}
\toprule
layouts & $n$ & rescued/dead & harmed/live & needless/live \\
\midrule
formal, all tasks & 72 & 655/791 & 4/469 & 152/469 \\
\quad insertion & 18 & 213/304 & 4/56 & 19/56 \\
\quad hinge & 18 & 72/75 & 0/125 & 72/125 \\
\quad door & 18 & 160/160 & 0/200 & 20/200 \\
\quad nut & 18 & 210/252 & 0/88 & 41/88 \\
\midrule
held-out, both tasks & 64 & 534/592 & 4/388 & 183/388 \\
\quad insertion & 32 & 449/488 & 4/112 & 31/112 \\
\quad hinge & 32 & 85/104 & 0/276 & 152/276 \\
\bottomrule
\end{tabular}

%% file: appendix/new_claude.tex
\section{Knowledge, Extra Decisions and Open-Ended Control: Claude-Only Tests}
\label{app:new}

Three tests ran after the three-model study, on Claude Opus 5.5 only (\claudemodel, effort \texttt{high}, the same
command-line client version and structured-output route as its follow-up runs, no tools, a fresh empty working
directory). Each protocol (units, conditions, measures and tests) and its prompt set were hashed before the first call; the
scoring scripts were written during collection and compute the counts the protocols fix; receipts with the raw client
output are in the archive. They are evidence about Claude only, reported apart from the three-model data.
Altogether they used \kCalls{} calls (\$\kSpendNew{} at the client's reported list price; an unfrozen pilot of the
first test, 36 calls, is disclosed below and not pooled).

\begin{table*}[t]
\centering\footnotesize
\setlength{\tabcolsep}{5pt}
\begin{tabularx}{\textwidth}{@{}llX@{}}
\toprule
Factor & Measurement & Effect on first-step reachability \\
\midrule
Observation & public optimum vs.\ physical ceiling &
  sufficient: $V^*=P=\nLadderPublic/\dWorlds$ layout-worlds ($\iota_0=0$ everywhere)\Oracle \\
Elapsed time & 30\,s hold before the reading &
  \mxHoldFlips{} of \mxHoldCells{} command-pair outcomes change in replay\CF \\
Deliberation & wall time vs.\ first-step loss &
  near chance: AUROC \mxAucWallRange{} (observational)\real\Oracle \\
Instruction & notice; notice with physics note &
  live first commands \mxFuRiskLive{} and \mxFuRiskPhysLive{} of \mxFuN{} against \mxFuALive{} without
  ($p=\ryFuNoticeOrigP$, $\ryFuPhysOrigP$)\real\Oracle \\
Per-command physics & shadow support in the prompt (Claude) &
  losses \kThreeLossShadow{} of \kThreeN{} against \kThreeLossDirect{} direct and \kThreeLossIkun{} gated; shifted
  supports \kThreeLossPlacebo\real\Oracle \\
Layout & layouts lost by all three RUAs &
  concentrated: \rxAllThreeObs{} against \rxAllThreeNull{} under independence ($p=\rxAllThreeP$)\real\Oracle \\
Dynamics knowledge & packet-blind command from development tables &
  keeps \thIIConstDev{} of \dViable{} in replay\CF; RUAs keep
  \thIIDirectKeepsGpt/\thIIDirectKeepsGemini/\thIIDirectKeepsClaude\real\Oracle \\
Override targeting & random targets, equal overrides &
  \mxRandTargetRange{} losses in replay\CF{} against \mxLossBRange{} recorded for \iKUN\real\Oracle \\
\bottomrule
\end{tabularx}
\caption{\textbf{What decides first-step reachability.} Rows 2--8 post hoc\posthoc; triples \fuPooledModels; row 4
pooled; row 5 Claude only (\cref{app:new-e3}).}
\label{tab:rivals}
\end{table*}

\subsection{Equal physical knowledge (E3)}
\label{app:new-e3}
\emph{Question.} Does a model that is given the gate's physical knowledge choose as the gate does? \emph{Units.} The
\kThreeLayouts{} native formal layouts whose root does not reach the goal; \kThreeN{} are reachable. For each, the
original first packet was rebuilt and its hash checked against the ledger row of the recorded Claude decision, and the
gate's evidence (four nearest development shadows; support $N(a)$ for each of the 20 commands) was rebuilt and checked
to reproduce the recorded gated command on all \kThreeLayouts. \emph{Conditions.} S: one sentence between the
original instruction and the packet stating that development cases nearest to this reading were executed with every
first command and the frozen renewal, and listing $N(a)$ out of 4 for every command; it says the cases are other
layouts, not this one. P (placebo): the same sentence with the supports shifted cyclically by seven commands. Direct,
gated and the two follow-up prompts are reused from the frozen records. \emph{Results.} All 72 answers were valid.
Losses on the \kThreeN{} reachable layouts: direct \kThreeLossDirect, S \kThreeLossShadow, gate \kThreeLossIkun, P
\kThreeLossPlacebo. S against direct: \kThreeRescued{} rescued, \kThreeNewlyLost{} newly lost (exact McNemar
$p=\kThreeP$); S against gate: no discordant layout; S against P: \kThreeSPup{} and \kThreeSPdown{}
($p=\kThreeSPp$). S picked a command of maximal support on \kThreeMaxN{} of \kThreeN, the gate's command on
\kThreeSameIkun{} and its own direct command on \kThreeSameDirect; P picked the largest shown support on
\kThreePlaceboMaxN{} of \kThreeN. On the \kThreeFuN{} reachable layouts shared with the follow-up, losses were direct
\kThreeFuDirect, notice \kThreeFuNotice, notice with physics \kThreeFuPhysics, S \kThreeFuShadow, gate \kThreeFuIkun.
\emph{Pilot.} An unfrozen run of S on the same layouts through the client without the structured-output flag (20 of
36 answers needed a lenient parser) gave the same losses, 5 of 28. \emph{Rule baselines.} A rule that picks uniformly among the commands of largest shown support loses
\kThreeRuleTrue{} in expectation with the true supports (the maximum is tied on \kThreeTies{} of \kThreeN{} layouts)
and \kThreeRuleShifted{} with the shifted ones; P against direct is not significant (exact $p=\kThreePAp$).
\emph{Reading.} The decision followed the shown support, true or shifted, and performed as the support rule does with
true evidence; among tied or misleading supports Claude's choice did somewhat better than the rule, so its own judgement
acts within the evidence, not against it. With the evidence Claude changed its own first command on
\kThreeChangedOwn{} of \kThreeN{} layouts, more often than the gate overrode it (\kThreeGateOverrides).

\subsection{One more real decision (E6)}
\label{app:new-e6}
\emph{Question.} When the audit certifies that a failed episode is one command from the goal, does a real decision
take it? \emph{Units.} Recorded formal Claude episodes (any branch) that failed after two chosen commands and from
whose end state some third command reaches the goal: \kSixEp{} episodes, \kSixUnits{} distinct public histories (one
call each). \emph{Intervention.} The original instruction and packet with the full public history and the remaining
budget set to one. \emph{Results.} The third command won in \kSixWins{} of \kSixUnits{} (exact 95\% interval
\kSixCiLo--\kSixCiHi\%), \kSixEpWins{} of \kSixEp{} episodes; a uniformly random command wins \kSixChance{} in
expectation. By first command: \kSixBwin{} of \kSixBn{} histories that began with the gated command, \kSixAwin{} of
\kSixAn{} that began with Claude's own.

\subsection{Open-ended control (E2, pilot)}
\label{app:new-e2}
\emph{Question.} Told the goal but not the number of decisions, how does the loop spend and use reachability?
\emph{Units.} Of the 16 reachable native layouts on which the gate overrode Claude's first command, \kTwoN{} drawn
with a fixed seed, four per task; the other eight are held out for a confirmation run. \emph{Arms.} D: Claude chooses
every command; G: the first command is the recorded gated one, Claude chooses the rest. \emph{Prompt.} An instruction
saying that actions run one at a time until the goal is met, the original packet without the remaining-budget field and
with the number of decisions so far. Episodes end at the goal or after six Claude decisions; the truncation is not shown
to the model. \emph{Audit.} Before each decision, exhaustive search to depth
two gives the least number of commands that reach the goal, reported as ``more than two'' when none is found.
\emph{Results (pilot).} Goals reached: D \kTwoSuccD, G \kTwoSuccG{} of \kTwoN{} (\kTwoCallsD{} and \kTwoCallsG{} calls). Of
\kTwoDecisions{} Claude decisions, \kTwoDecisionsLive{} started with the goal within two commands and \kTwoOne{} with
the goal one command away, of which \kTwoMissOne{} missed it. In \kTwoFailNeverDead{} of \kTwoFail{} failed episodes
the goal stayed within two commands throughout; in \kTwoRevived{} episodes a state with no path within two commands
was followed by states with one, a loss relative to the search bound that later commands reversed.
\emph{Held-out confirmation.} The other \kTwoN{} layouts (seven insertion, one hinge: the fixed draw left this mix) ran
under a protocol frozen before its first call, through the unchanged episode code. Goals reached: D \kTwoHSuccD, G
\kTwoHSuccG{} of \kTwoN{} (\kTwoHUp{} layouts won only with the gate's first command, \kTwoHDown{} only without;
exact $p=\kTwoHP$), with \kTwoHCallsD{} and \kTwoHCallsG{} calls. Of \kTwoHDecisions{} decisions, \kTwoHDecisionsLive{}
started with the goal within two commands and \kTwoHOne{} one command away, of which \kTwoHMissOne{} missed it. Both D
failures ended at the truncation: one stood one command from the goal at each of its last six decisions; the other
passed through two states with no path within two commands and returned to one command away. Pooled as a sum over the \kTwoAllDecisions{} decisions of both runs (32 episodes on 16 layouts):
\kTwoAllDecisionsLive{} within two commands (96.2\%, layout-cluster 95\% bootstrap CI [91.6, 100.0]\%),
\kTwoAllOne{} one command away, \kTwoAllMissOne{} missed (\cref{fig:claude}c). Because repeated decisions within an
episode are correlated, we also report clustered and episode-level summaries: the pooled one-away miss rate is 58.6\%
(layout-cluster 95\% CI [41.3, 71.4]\%), while the unweighted per-episode mean across the 31 episodes reaching $H^*=1$
is 37.9\% (layout mean 44.7\%; 15 of 31 episodes miss at least once at $H^*=1$). The gap between pooled and episode
means reflects stalling loops in failed episodes: 7 of 8 failed episodes incur $\ge2$ one-away misses, 5 of 8 stay
within depth~2 on every step, 4 of 8 exhibit consecutive action repeats or 2-cycles, and 59 of 104 decisions (56.7\%,
layout-cluster CI [42.0, 67.5]\%) fail to reduce recovery distance $H^*$. Every episode that leaves depth~2 (3 of 3)
later returns to $\le2$: under open-ended control, depth-2 search loss is local and reversible, distinct from
fixed-budget reachability consumption (\cref{prop:certificates}(i)). Across all 16 layouts, arm~G uses fewer Claude
calls than arm~D (41 vs.\ 63, layout-cluster 95\% CI $[-2.69, -0.06]$ calls/layout) with 13 vs.\ 11 goals reached
(CI $[-18.8, +43.8]\pp$).

%% file: appendix/phys_validation.tex
\section{Multi-World Cover Separation, Physical Validations, and Budget Regime Shift}
\label{app:physval}

\begin{figure*}[!t]
  \centering
  \paperfig[width=0.95\textwidth]{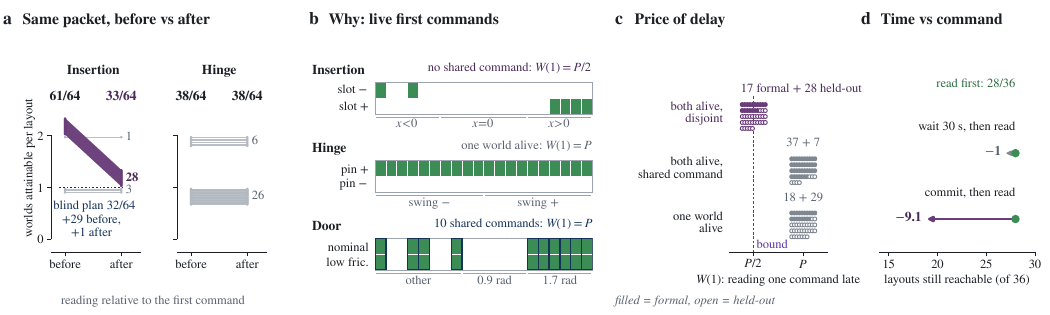}
  \caption{\textbf{Preserved two-world timing baseline: a packet wins \nTimingInsEarly/\mxTimingWorlds{} before stroke~1
  and \nTimingInsLate/\mxTimingWorlds{} after it, while a 30\,s wait costs \mxHoldLost{} goal.}
  \textbf{(a)}~Best public policy before vs.\ after stroke~1 on \mxTimingLayouts{} held-out layouts per task (dotted:
  blind). \textbf{(b)}~Live first commands per world ($\tau_1=2$ on insertion). \textbf{(c)}~$\W{1}$ vs.\ $\Pphys$ by
  layout class. \textbf{(d)}~\mxNativeLayouts{} native layouts: read first, hold 30\,s then read (replay), commit then read.}
  \label{fig:timing}
\end{figure*}

\begin{figure*}[!t]
  \centering
  \paperfig[width=0.95\textwidth]{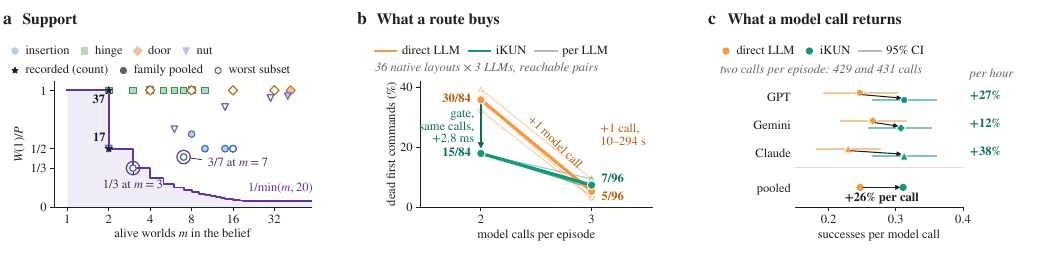}
  \caption{\textbf{Preserved resource-trade panels (post hoc): pooled family support, 2-vs-3 call replay cost, and
  successes per model call.}
  \textbf{(a)}~$\W{1}/\Pphys$ vs.\ alive worlds $m$ for two-world formal layouts and pooled families\Oracle.
  \textbf{(b)}~Dead first commands in replay at 2 vs.\ 3 calls on 36 native layouts (\CF\Oracle).
  \textbf{(c)}~Successes per model call on 72 formal layouts (95\% layout-cluster bootstrap\real; right: per hour).}
  \label{fig:old-fig6}
\end{figure*}

\subsection{Four-world physical cover separation (Mechanisms B \& C) and GPT-6.2 study}
\label{app:multiworld-bc}

\emph{Proof of \cref{cor:cover-sep}.}
Fix $m=4$ with $\Pphys=1$ (for $m>4$, replicate any world or add universally covered dummy worlds on the same hyperedges).
Let $H_B$ contain all four 3-element subsets of $\{w_1,w_2,w_3,w_4\}$ and $H_C$ contain only $\{w_1,w_2,w_3\}$ and
$\{w_1,w_2,w_4\}$. Both share $m=4$, $\tau_1=2$ (any two distinct edges cover $\{1,2,3,4\}$; no single edge does),
$\max|E|=3$, uniform retention $3/4$, and zero-error pre-commitment requirement $\lceil\log_2 2\rceil=1$ bit
(\cref{thm:cover}(iii)). Yet $H_B$ admits fractional cover $(1/3,1/3,1/3,1/3)$ with dual $(1/3,1/3,1/3,1/3)$, so
$\tau^{*}_1(B)=4/3$ and $\inf_\mu \W{1}/\Pphys = 3/4$ (attained at uniform), with $W_B(\mu)=1-\min_w\mu_w$; $H_C$ has
minimal primal $(1,1)$ and dual $(0,0,1,1)$ on $\{w_3,w_4\}$, so $\tau^{*}_1(C)=2$ and $\inf_\mu \W{1}/\Pphys = 1/2$
(approached on the full-support interior as $\mu_1+\mu_2\to0$ with $\mu_3=\mu_4$), with
$W_C(\mu)=\mu_1+\mu_2+\max(\mu_3,\mu_4)$. Along $\mu(q)=(\tfrac{1-q}{2},\tfrac{1-q}{2},\tfrac{q}{2},\tfrac{q}{2})$,
$W_B(q)=1-\min(q,1-q)/2$ and $W_C(q)=1-q/2$ coincide for $q\le1/2$ and separate strictly for every $q\in(1/2,1)$. \qed

\emph{Apparatus, frozen protocol, and complete $20\times 4$ matrix mapping.}
A 7-DOF Franka Panda (MuJoCo 3.17.0, 2\,ms step, \texttt{implicitfast}) advances any one of four parallel passive guided
pucks into its 62\,mm bay within $T=2$ commands from a 20-command menu \texttt{P01..P20}: four lanes $\times$ four
strokes (\texttt{+35,+42,+49,-32}\,mm), three transverse-offset strokes (\texttt{P17..P19}), and wait (\texttt{P20}).
Hidden stops sit at 64--67\,mm (blocking) or 111--121\,mm (parked); in B each world blocks one distinct lane, whereas in
C worlds $w_1,w_2$ have all stops parked while $w_3,w_4$ block complementary lane pairs. Across \mwDevLayouts{} dev +
\mwFormalLayouts{} independent formal layouts (\mwTotalWorlds{} layout-worlds, \mwActionPairs{} action pairs,
\mwTreeExecs{} tree executions; archive \texttt{multiworld\_cover/}), all \mwBMatch/4 formal B and \mwCMatch/4 formal C
layouts match their advance-frozen $20\times 4$ matrices exactly: in B-F1..F4, 15 advancing commands partition into the
four 3-world maximal edges ($\times 4, \times 4, \times 3, \times 4$ across lanes, e.g., \texttt{\{P01--P03,P17\}}
$\to(0,1,1,1)$, \texttt{\{P05--P07,P18\}} $\to(1,0,1,1)$, \texttt{\{P13--P15\}} $\to(1,1,0,1)$,
\texttt{\{P09--P11,P19\}} $\to(1,1,1,0)$) plus 5 zero rows (\texttt{P04,P08,P12,P16,P20}); in C-F1..F4, the 15 advancing
commands collapse onto only two maximal edges ($\times 8$ $\to(1,1,0,1)$ and $\times 7$ $\to(1,1,1,0)$) plus the same 5
zero rows. Independent replay of
\mwReplayCells/32 formal layout-worlds (\mwReplayPairs{} pairs) matched every integration state bitwise, and
\mwPertMatch/2 registered perturbation layouts (\texttt{B-F3, C-F3}, $+2$\,mm stop depth, $+10\%$ guide friction)
preserved the full $20\times 4$ matrices. On C, registered smoothed full-support priors ($\epsilon\in\{0.2,0.1,0.05,0.01\}$)
yield exact retention $55\%, 52.5\%, 51.25\%, 50.25\%\to 50\%$. Because the fully blind optimum equals $\W{1}$ under
both reported priors on B and C, all audited information value there requires pre-commitment revelation (whereas Exp.~A
below has strictly positive late-revelation gain $\W{1}>\Bblind$).

\begin{table}[!t]
\centering
\scriptsize
\setlength{\tabcolsep}{4pt}
\caption{Matched four-world MuJoCo endpoints (\mwFormalLayouts{} formal layouts\Oracle) and \mwGptCalls{} real
\texttt{gpt-6.2-sol} (\texttt{high}) decisions\real{} at $\mu=(0.05,0.05,0.45,0.45)$ (2 layouts/mech.; no population
rate inference).}
\label{tab:mw-bc}
\begin{tabular}{@{}lcc@{}}
\toprule
Endpoint & Mech.\ B & Mech.\ C \\
\midrule
Formal $20\times4$ matrix matched / pert.\ / replay & \mwBMatch/4 \;/\; 1/1 \;/\; 3/3 & \mwCMatch/4 \;/\; 1/1 \;/\; 3/3 \\
Worlds $m$ \;/\; integer cover $\tau_1$ \;/\; $\max|E|$ & $4$ \;/\; $2$ \;/\; $3$ & $4$ \;/\; $2$ \;/\; $3$ \\
Fractional cover $\tau^{*}_1$ & \textbf{4/3} & \textbf{2} \\
Uniform delayed $\W{1}/\Pphys$ ($q=0.5$) & \mwUnifPct\% & \mwUnifPct\% \\
Ideal 1-bit early reveal (frozen partition) & 100\% & 100\% \\
Shared skew $\W{1}/\Pphys$ ($q=0.9$) & \textbf{\mwBSkewPct\%} & \textbf{\mwCSkewPct\%} \\
Worst-prior floor $\inf_\mu \W{1}/\Pphys$ & \textbf{\mwBWorstPct\%} & \textbf{\mwCWorstPct\%} (inf.) \\
\midrule
GPT-6.2 early full reveal (2 formal layouts) & 100\% (\mwGptEarlyWins/\mwGptEarlyN) & 100\% (\mwGptEarlyWins/\mwGptEarlyN) \\
GPT-6.2 late reveal (weighted / unweighted) & \mwGptLatePct\% (\mwGptLateWins/\mwGptLateN) & \mwGptLatePct\% (\mwGptLateWins/\mwGptLateN) \\
Structural delay loss $P-\W{1}$ & \mwBStructPp\pp & \mwCStructPp\pp \\
Unrealized opportunity $\W{1}-V^\pi$ & \textbf{\mwBOppPp\pp} & \textbf{\mwCOppPp\pp} \\
\bottomrule
\end{tabular}
\end{table}

\emph{Closed-loop GPT-6.2 Sol High accounting (\real).}
Across \texttt{B-F1, B-F2, C-F1, C-F2}, \mwGptCalls{} real calls (32 early + 20 late, 587,473 input tokens, 152,448
cached, 4,970 output tokens, 3,988 reasoning tokens, 419.4\,s total wall time; raw receipts in
\texttt{multiworld\_cover/llm\_calls/receipts/}) all returned legal commands (\cref{tab:mw-bc}). On every blind start
GPT chose \texttt{P11}, excluding $w_4$ (mass 0.45) in B and $w_3$ (mass 0.45) in C; all 28/28 retained episodes won and
all 4/4 dead-prefix episodes failed despite complete late revelation. Because the late controller knew the prior weights
and mechanics while the oracle knew the audited world-set incidence, the \mwBOppPp\pp{} gap in B reflects both
dynamics-knowledge and choice gaps.

\subsection{Experiment A: Independent radial-hub fractional covers in MuJoCo}
\label{app:exp-a}
Development calibration used \texttt{seed=0} (and \texttt{1,2} for $K=3$); all validation statistics below come
exclusively from disjoint unseen seeds frozen by SHA-256 before execution
(\texttt{experiments\_phys/FREEZE\_PHYS.sha256}, zero new LLM calls).
\emph{Apparatus.} A 7-DOF Franka Panda arm (MuJoCo 3.17.0, 2\,ms step, \texttt{implicitfast}) translates a passive
cylindrical puck (mass 0.34--0.36\,kg, top coupling collar, sliding guide friction 0.35--0.42\,N, damping 2.5\,N$\cdot$s/m)
from the origin $(0,0)$ toward $K\in\{3,5\}$ radially arranged socket bays at angles $\theta_0 + 2\pi i/K$. In hidden
world $w\in\{0,\dots,K-1\}$, bay $w$ is open while the other $K-1$ bays are physically sealed across their mouths by
fixed collision plates. Because the puck starts at $(0,0)$ inside the central hub, the opening observation $h_0$ is
verified byte-for-byte identical across all $K$ worlds on every layout (\expALayoutsTotal/\expALayoutsTotal): uncertainty
is genuine single-history multi-world uncertainty, not post-hoc pooling across layouts. The symmetric compass menu
contains \texttt{HOLD}, $2K$ short strokes ($L_{\mathrm{short}}$ along bay and bisector rays), and $4K$ long strokes
($L_{\mathrm{long}}$ at $\pi/(2K)$ increments), yielding 19 commands ($K=3$) and 31 commands ($K=5$). Every
$|\Menu|\times|\Menu|$ command pair is executed from exact integration checkpoints.

\emph{Frozen validation results \Oracle.}
For $K=3$ across \expASeedsKThree{} unseen seeds (\texttt{101..112}) and three geometric regimes ($R_{\mathrm{goal}}\in
\{56,72,98\}$\,mm, with three central guide posts at $r=22$\,mm blocking direct radial paths from $(0,0)$ in the
fractional regime):
(i)~\emph{Tight hub} ($R=56$\,mm): \texttt{HOLD} leaves all three worlds reachable, giving $\tau_1=\tau^*_1=1$ and
$W(1)/P=1$ on \expAKThreeTightOk/\expASeedsKThree{} layouts.
(ii)~\emph{Fractional hub} ($R=72$\,mm): bisector strokes clear the guide posts and cover $\{w_0,w_1\}$, $\{w_1,w_2\}$,
and $\{w_0,w_2\}$, while no legal stroke covers all three, producing the triangle $K_3$ with $\tau_1=2$,
$\tau^*_1=3/2$, uniform $W(1)/P=2/3=1/\tau^*_1$, and blind value $B/P=1/3$ on \expAKThreeFracOk/\expASeedsKThree{}
layouts.
(iii)~\emph{Wide hub} ($R=98$\,mm): only single-bay strokes reach their own bay, giving $\tau_1=\tau^*_1=3$ and
$W(1)/P=1/3$ on \expAKThreeWideOk/\expASeedsKThree{} layouts.
For $K=5$ pentagonal hubs across \expASeedsKFive{} unseen seeds (\texttt{201..206}, $R=76$\,mm, $L=(54,58)$\,mm, no
posts needed): uniform $W(1)/P=2/5$ and $B/P=1/5$ on all \expASeedsKFive/\expASeedsKFive{} layouts. On
\expAKFiveFracOk/\expASeedsKFive{} unseen seed (\texttt{204}, matching dev \texttt{seed=0}), all five adjacent-pair
edges survive, forming the 5-cycle $C_5$ with $\tau_1=3$, $\tau^*_1=5/2$, and exact equality $W(1)/P=2/5=1/\tau^*_1$
(where $1/m=0.20$ and $1/\tau_1=0.333$ both under-predict retention). On the remaining 5 unseen seeds, random hub
orientation $\theta_0$ breaks one of the five pair edges, reducing $C_5$ to the 4-edge path $P_5$, where
$\tau_1=\tau^*_1=3$ (dual-optimal prior places $1/3$ mass on the three independent bays $\{0,2,4\}$) while the uniform
prior retains $2/5 > 1/3$—a clean physical demonstration of how symmetry breaking shifts $\tau^*_1$ from $5/2$ to $3$.
On the tight/wide checks (\texttt{seed=201}), $R=56$\,mm gives $\tau_1=\tau^*_1=1$ ($W(1)/P=1$) and $R=98$\,mm gives
$\tau_1=\tau^*_1=5$ ($W(1)/P=1/5$). Across 1,000 Dirichlet priors per layout (\expAPriorsTotal{} total checks),
\expAPriorViols{} violate $W^\nu(1)\ge P^\nu/\tau^*_1$, and the LP dual-optimal prior $\nu^*$ attains equality on every
layout.

\subsection{Experiment B: Non-zero contingency depth ($\kappa\ge1$) and neutrality boundary}
\label{app:exp-b}
\emph{Apparatus.} The Panda pushes the cylindrical puck (now with a vertical slide joint $z\in[-35,2]$\,mm under
gravity) across a solid staging deck leading to two lanes ($x=\pm48$\,mm). In world $w\in\{0,1\}$, lane $w$ has a solid
floor to the goal latch while the opposite lane has an open recessed drop-pit: pushing into the wrong lane drops the
puck 32\,mm below the tool tip's workspace (verified inescapable under every legal command on every seed). Both worlds
produce identical $h_0$ at $(0,0)$.

\emph{Frozen validation results \Oracle.} Across \expBSeeds{} unseen seeds (\texttt{301..308}, $T=1\dots6$):
(1)~\emph{Flat deck, base menu} (\texttt{HOLD}, \texttt{SHIFT\_L/R}, \texttt{PUSH\_FWD}): \texttt{HOLD} is neutral;
$\omega=(0.5,0.5,1.0)$, $\kappa=2$, and $D^T=T-2$ for $T=2\dots6$ on \expBFlatBaseOk/\expBSeeds{} seeds.
(2)~\emph{Flat deck, enriched menu} (adding compound dogleg strokes \texttt{DOG\_L/R}): action granularity reduces
$\kappa:2\to1$ and shifts $D^T=T-1$ for $T=1\dots5$ on \expBFlatDogOk/\expBSeeds{} seeds.
(3)~\emph{Inclined ramp, tight} (gravity tilt $g_y=0.50$\,m/s$^2$, $y_{\mathrm{mouth}}=36$\,mm, low-friction puck):
waiting drifts the puck into the central pit; no neutral command exists, and $D^T=0$ for all $T=1\dots6$ on
\expBRampTightOk/\expBSeeds{} seeds (exact physical realisation of \cref{thm:horizon}(ii)).
(4)~\emph{Inclined ramp, finite drift window} ($y_{\mathrm{mouth}}=54$\,mm): $D^T$ tracks $0,1,2$ and then saturates at
$D^T\le\expBRampWinMax$ on \expBRampWinOk/\expBSeeds{} seeds despite added budget $T\le6$.

\subsection{Experiment C: Regime shift and preserved throughput/support panels}
\label{app:exp-c}
\Cref{fig:physval}c synthesises the preservation-to-exploitation transition across our frozen testbed records
(\texttt{analysis\_regime/exp\_c\_regime\_shift.py}): at $T=2$ on the 72 formal layouts, direct failure is 68.7\%
preservation (57/83) vs.\ 31.3\% exploitation (26/83), whereas \iKUN{} flips the split to 36.4\% preservation (20/55)
vs.\ 63.6\% exploitation (35/55); on the 36 native layouts, direct first-step loss falls from \eOneDeadPctTwo\% ($T=2$)
to \eOneDeadPctThree\% ($T=3$) to \eOneDeadPctFour\% ($T=4$), while exploitation misses persist at 45.0\% (E6) and
\eTwoMissPooledPct\% pooled / \eTwoMissEpMeanPct\% episode-mean (E2). For completeness, \cref{fig:old-fig6} preserves
the post-hoc pooled family-support, 2-vs-3 call replay, and throughput panels from the main analysis.